\documentclass[10pt,letterpaper]{article}
\usepackage[utf8]{inputenc}
\usepackage[T1]{fontenc}
\usepackage{geometry}
\usepackage{amsmath,amssymb}
\usepackage{graphicx}
\usepackage[american]{circuitikz}
\usepackage{tikz}
\usetikzlibrary{arrows.meta,shapes,positioning,calc,fit,backgrounds,matrix,chains,decorations.pathreplacing,circuits.logic.US}
\usepackage{listings}
\usepackage{xcolor}
\usepackage{tcolorbox}
\usepackage[hidelinks]{hyperref}
\usepackage{booktabs}
\usepackage{tabularx}
\usepackage{adjustbox}
\usepackage{makecell}
\usepackage{caption}
\usepackage{subcaption}
\usepackage{parskip}
\usepackage{enumitem}
\usepackage{longtable}
\usepackage{array}
\usepackage{calc}
\usepackage{microtype}
\usepackage{upquote}
\usepackage{fvextra}
\usepackage{fancyvrb}
\usepackage{bookmark}
\usepackage{url}

\definecolor{nilesCell}{HTML}{4C78A8}
\definecolor{nilesNet}{HTML}{F28E2B}
\definecolor{nilesNetlist}{HTML}{59A14F}
\definecolor{nilesVariant}{HTML}{8F63B8}
\definecolor{nilesPhysics}{HTML}{D9534F}
\definecolor{nilesChar}{HTML}{E6B84A}
\definecolor{nilesNeutral}{HTML}{6F7782}
\tikzset{
 nilesbox/.style={draw=nilesNeutral!80, rounded corners=2pt, thick, align=center, font=\scriptsize, inner sep=4pt},
 cellbox/.style={nilesbox, fill=nilesCell!13, draw=nilesCell!85},
 netbox/.style={nilesbox, fill=nilesNet!16, draw=nilesNet!90},
 nlbox/.style={nilesbox, fill=nilesNetlist!15, draw=nilesNetlist!90},
 varbox/.style={nilesbox, fill=nilesVariant!14, draw=nilesVariant!90},
 physbox/.style={nilesbox, fill=nilesPhysics!11, draw=nilesPhysics!85},
 neutralbox/.style={nilesbox, fill=nilesNeutral!9},
 charbox/.style={nilesbox, fill=nilesChar!18, draw=nilesChar!90},
 flow/.style={-{Stealth[length=2mm]}, thick, draw=nilesNeutral!90},
 cellflow/.style={flow, draw=nilesCell},
 netflow/.style={flow, draw=nilesNet},
 nlflow/.style={flow, draw=nilesNetlist!90!black},
 guidance/.style={-{Stealth[length=2mm]}, thick, dashed, draw=nilesPhysics},
 token/.style={draw=nilesNeutral!70, minimum width=6.5mm, minimum height=5mm, font=\tiny, inner sep=1pt},
 pintoken/.style={token, fill=nilesCell!13},
 arctoken/.style={token, fill=nilesNetlist!13},
 cellarctoken/.style={token, fill=nilesCell!13, draw=nilesCell!70},
 netarctoken/.style={token, fill=nilesNet!16, draw=nilesNet!75},
 nettoken/.style={token, fill=nilesNet!16},
 vartoken/.style={token, fill=nilesVariant!15},
 structureflow/.style={-{Stealth[length=2mm]}, line width=0.6pt, draw=nilesNeutral!85},
 nilesboxsmall/.style={minimum width=2.8cm, minimum height=0.72cm},
 nilesboxmedium/.style={minimum width=3.6cm, minimum height=0.88cm},
 nilesboxwide/.style={minimum width=5.0cm, minimum height=0.88cm},
 nilesboxstage/.style={minimum width=6.8cm, minimum height=0.82cm},
 tracklabel/.style={font=\tiny\bfseries, anchor=east},
 panel/.style={font=\bfseries\footnotesize, anchor=north west}
}
\newcommand{\nilestok}[1]{\texttt{\textless#1\textgreater}}
\newcommand{\cellarc}{\ensuremath{\rightarrow}}
\newcommand{\cellarcrev}{\ensuremath{\leftarrow}}
\newcommand{\netarc}{\ensuremath{\Rightarrow}}
\newcommand{\netarcrev}{\ensuremath{\Leftarrow}}
\newcommand{\ccellarc}{\textcolor{nilesCell}{\cellarc}}
\newcommand{\ccellarcrev}{\textcolor{nilesCell}{\cellarcrev}}
\newcommand{\cnetarc}{\textcolor{nilesNet}{\netarc}}
\newcommand{\cnetarcrev}{\textcolor{nilesNet}{\netarcrev}}

\newcommand{\pin}[1]{\texttt{#1}}

\lstdefinestyle{mystyle}{
  language=Python,
  basicstyle=\ttfamily\small,
  keywordstyle=\color{blue},
  commentstyle=\color{green!60!black},
  stringstyle=\color{orange},
  showstringspaces=false,
  breaklines=true,
  frame=single,
  backgroundcolor=\color{gray!10},
  numbers=left,
  numberstyle=\tiny\color{gray}
}

\newcommand{\ovP}[1]{\node[on chain, pinchip] {\nilestok{#1}};}
\newcommand{\ovF}{\node[on chain, arcchip] {\ccellarc};}
\newcommand{\ovB}{\node[on chain, arcchip] {\ccellarcrev};}
\newcommand{\ovH}{\node[on chain, delchip] {\texttt{\#}};}
\newcommand{\ovO}{\node[on chain, delchip] {\texttt{(}};}
\newcommand{\ovC}{\node[on chain, delchip] {\texttt{)}};}
\newcommand{\ovN}[1]{\node[on chain, netchip] {\textcolor{nilesNet!72!black}{\nilestok{#1}}};}
\newcommand{\ovA}{\node[on chain, narcchip] {\cnetarc};}
\newcommand{\ovV}[1]{\node[on chain, varchip] {\textcolor{nilesVariant!80!black}{\nilestok{#1}}};}
\newcommand{\ovSub}[1]{{\mdseries #1}}

\newcommand{\ovXnor}[2]{%
  \begin{scope}[shift={#1}, scale=0.9]
    \path[fill=nilesCell!13]
      (0,-0.5) .. controls (0.32,-0.28) and (0.32,0.28) .. (0,0.5)
      .. controls (0.64,0.5) and (0.84,0.42) .. (1.26,0)
      .. controls (0.84,-0.42) and (0.64,-0.5) .. (0,-0.5) -- cycle;
    \draw[line width=0.45pt, nilesCell!85]
      (0,-0.5) .. controls (0.32,-0.28) and (0.32,0.28) .. (0,0.5)
      .. controls (0.64,0.5) and (0.84,0.42) .. (1.26,0)
      .. controls (0.84,-0.42) and (0.64,-0.5) .. (0,-0.5);
    \draw[line width=0.40pt, nilesCell!85]
      (-0.14,-0.5) .. controls (0.18,-0.28) and (0.18,0.28) .. (-0.14,0.5);
    \draw[line width=0.42pt, draw=nilesCell!85, fill=white] (1.34,0) circle (0.08);
    \coordinate (#2in1) at (0.10,0.25);
    \coordinate (#2in2) at (0.10,-0.25);
    \coordinate (#2out) at (1.42,0);
    \coordinate (#2top) at (0.55,0.5);
    \draw[line width=0.42pt] (#2in1) -- (0.15,0.25);
    \draw[line width=0.42pt] (#2in2) -- (0.15,-0.25);
  \end{scope}%
}
\newcommand{\ovNand}[2]{%
  \begin{scope}[shift={#1}, scale=0.9]
    \path[fill=nilesCell!13]
      (0,-0.52) -- (0,0.52) -- (0.67,0.52) arc[start angle=90, end angle=-90, radius=0.52] -- cycle;
    \draw[line width=0.45pt, nilesCell!85]
      (0,-0.52) -- (0,0.52) -- (0.67,0.52) arc[start angle=90, end angle=-90, radius=0.52] -- (0,-0.52);
    \draw[line width=0.42pt, draw=nilesCell!85, fill=white] (1.27,0) circle (0.08);
    \coordinate (#2in1) at (0,0.38);
    \coordinate (#2in2) at (0,0);
    \coordinate (#2in3) at (0,-0.38);
    \coordinate (#2out) at (1.35,0);
    \coordinate (#2top) at (0.62,0.52);
  \end{scope}%
}

\newcommand{\ovPanelA}{%
  \fill[nilesNetlist!7, rounded corners=4pt] (0.22,-0.74) rectangle (7.53,-5.20);
  \draw[nilesNetlist!90, line width=0.6pt, rounded corners=4pt] (0.22,-0.74) rectangle (7.53,-5.20);
  \node[anchor=north west, inner sep=1.5pt, text=nilesNetlist!80!black] at (0.30,-0.80) {Netlist subgraph};
  \node[draw=nilesCell!85, line width=0.45pt, rounded corners=1pt, fill=nilesCell!13,
        minimum width=1.30cm, minimum height=1.70cm] (u0) at (1.72,-3.41) {};
  \node[cellname, anchor=south] at ($(u0.north)+(0,0.01)$) {ADDH};
  \coordinate (ain)   at ($(u0.west)+(0,0.48)$);
  \coordinate (bin)   at ($(u0.west)+(0,-0.48)$);
  \coordinate (sout)  at ($(u0.east)+(0,0.37)$);
  \coordinate (coout) at ($(u0.east)+(0,-0.37)$);
  \draw[dashed, -{Stealth[length=1.3mm]}, draw=black!28, line width=0.45pt] (ain) -- (coout);
  \draw[dashed, -{Stealth[length=1.3mm]}, draw=black!28, line width=0.45pt] (bin) -- (coout);
  \draw[dashed, -{Stealth[length=1.3mm]}, draw=nilesCell!80, line width=0.5pt] (ain) -- (sout);
  \draw[dashed, -{Stealth[length=1.3mm]}, draw=nilesCell!80, line width=0.5pt] (bin) -- (sout);
  \draw[thick] ($(ain)+(-0.50,0)$) -- (ain);
  \draw[thick] ($(bin)+(-0.50,0)$) -- (bin);
  \node[pinlbl, anchor=east] at ($(ain)+(-0.53,0)$) {A};
  \node[pinlbl, anchor=east] at ($(bin)+(-0.53,0)$) {B};
  \draw[thick] (sout) -- ++(0.32,0) coordinate (spin);
  \node[pinlbl, anchor=south] at ($(sout)+(0.16,0.02)$) {S};
  \draw[thick, draw=black!40] (coout) -- ++(0.28,0);
  \node[pinlbl, anchor=south, text=black!50] at ($(coout)+(0.17,0.02)$) {CO};
  \ovXnor{(5.84,-1.66)}{x1}
  \ovNand{(5.93,-4.42)}{n3}
  \node[cellname, anchor=south] at ($(x1top)+(0,0.03)$) {XNOR};
  \node[cellname, anchor=south] at ($(n3top)+(0,0.03)$) {NAND3};
  \draw[thick, draw=black!40] (x1in1) -- ++(-0.40,0);
  \draw[thick, draw=black!40] (n3in2) -- ++(-0.40,0);
  \draw[thick, draw=black!40] (n3in3) -- ++(-0.40,0);
  \draw[thick, draw=black!40] (x1out) -- ++(0.24,0);
  \draw[thick, draw=black!40] (n3out) -- ++(0.24,0);
  \coordinate (n0) at ($(spin)+(0.30,0)$);
  \coordinate (n1) at ($(n0)+(0.96,0)$);
  \coordinate (br) at ($(n1)+(0.36,0)$);
  \coordinate (a2port) at ($(x1in2)+(-0.48,0)$);
  \coordinate (n2) at ($(a2port)+(-0.26,0)$);
  \coordinate (r2e) at ($(n2)+(-0.14,0)$);
  \coordinate (r2s) at ($(r2e)+(-0.70,0)$);
  \coordinate (a1port) at ($(n3in1)+(-0.48,0)$);
  \coordinate (n3n) at ($(a1port)+(-0.26,0)$);
  \coordinate (r3e) at ($(n3n)+(-0.14,0)$);
  \coordinate (r3s) at ($(r3e)+(-0.70,0)$);
  \begin{scope}
    \ctikzset{bipoles/length=0.72cm, bipoles/thickness=1.3, capacitors/scale=0.8, grounds/scale=1.35}
    \draw[line width=0.6pt, nilesNet] (spin) -- (n0) to[R] (n1) -- (br);
    \draw[line width=0.6pt, nilesNet] (br) |- (r2s) to[R] (r2e) -- (a2port);
    \draw[line width=0.6pt, nilesNet] (br) |- (r3s) to[R] (r3e) -- (a1port);
    \draw[line width=0.6pt, nilesNet] (n0)  to[C] ++(0,-0.44) node[tlground]{};
    \draw[line width=0.6pt, nilesNet] (n1)  to[C] ++(0,-0.44) node[tlground]{};
    \draw[line width=0.6pt, nilesNet] (n2)  to[C] ++(0,-0.44) node[tlground]{};
    \draw[line width=0.6pt, nilesNet] (n3n) to[C] ++(0,-0.44) node[tlground]{};
  \end{scope}
  \fill[nilesNet] (br) circle (1.4pt);
  \node[rclbl, anchor=south] at ($(n0)!0.5!(n1)+(0,0.10)$) {$R_1$};
  \node[rclbl, anchor=south] at ($(r2s)!0.5!(r2e)+(0,0.10)$) {$R_2$};
  \node[rclbl, anchor=south] at ($(r3s)!0.5!(r3e)+(0,0.10)$) {$R_3$};
  \node[rclbl, anchor=north] at ($(n0)+(0,-0.60)$) {$C_1$};
  \node[rclbl, anchor=north] at ($(n1)+(0,-0.60)$) {$C_2$};
  \node[rclbl, anchor=north] at ($(n2)+(0,-0.60)$) {$C_3$};
  \node[rclbl, anchor=north] at ($(n3n)+(0,-0.60)$) {$C_4$};
  \draw[thick] (a2port) -- (x1in2);
  \draw[thick] (a1port) -- (n3in1);
  \node[pinlbl, anchor=south] at ($(a2port)!0.5!(x1in2)$) {A2};
  \node[pinlbl, anchor=south] at ($(a1port)!0.5!(n3in1)$) {A1};
  \node[anchor=south, align=center, inner sep=1pt, text=nilesNet!80!black] at ($(n0)!0.5!(n1)+(0.10,0.44)$) {routed net\\[-1.5pt](RC tree)};
}

\newcommand{\ovLevel}[4]{%
  \fill[#2] (8.42,#1+0.15) rectangle (8.48,#1-0.64);
  \node[anchor=west, inner sep=0pt] at (8.60,#1) {\textbf{\textcolor{#2!82!black}{#3}}\enspace\textcolor{black!62}{#4}};
}
\newcommand{\ovPanelB}{%
  \ovLevel{-0.76}{nilesCell}{Inside a cell:}{pins and timing arcs}
  \begin{scope}[start chain=going right, node distance=0.4mm]
    \node[on chain, pinchip, anchor=west] at (8.60,-1.17) {\nilestok{B}};
    \ovH \ovF \ovF \ovP{CO} \ovB \ovB \ovP{A} \ovF \ovF \ovF \ovF \ovP{S} \ovB \ovB \ovB \ovB \ovH
  \end{scope}
  \ovLevel{-1.75}{nilesNet}{Along a net:}{the RC tree}
  \begin{scope}[start chain=going right, node distance=0.4mm]
    \node[on chain, netchip, anchor=west] at (8.60,-2.16) {\textcolor{nilesNet!72!black}{\nilestok{DRV}}};
    \ovN{C} \ovN{R} \ovN{C} \ovO \ovN{R} \ovN{C} \ovN{SINK} \ovC \ovN{R} \ovN{C} \ovN{SINK}
  \end{scope}
  \ovLevel{-2.74}{nilesNetlist}{Across a subgraph:}{cells connected by net arcs}
  \begin{scope}[start chain=going right, node distance=0.4mm]
    \node[on chain, pinchip, anchor=west] at (8.60,-3.15) {\nilestok{B}};
    \ovF \ovF \ovP{S} \ovO \ovB \ovB \ovP{A} \ovC \ovO \ovA \ovP{A1} \ovC \ovA \ovP{A2}
  \end{scope}
  \draw[nilesNeutral!35, line width=0.4pt] (8.42,-3.56) -- (17.61,-3.56);
  \begin{scope}[start chain=going right, node distance=0.4mm]
    \node[on chain, delchip, anchor=west] at (8.42,-3.88) {\texttt{(}};
    \node[on chain, delchip] (lgb) {\texttt{)}};
  \end{scope}
  \node[anchor=west, inner sep=2.5pt] (lgbt) at (lgb.east) {branch};
  \node[delchip, anchor=west] (lgh) at ($(lgbt.east)+(0.44,0)$) {\texttt{\#}};
  \node[delchip, anchor=west] (lgh2) at ($(lgh.east)+(0.04,0)$) {\texttt{\#}};
  \node[anchor=west, inner sep=2.5pt] (lght) at (lgh2.east) {loop closure};
  \node[arcchip, anchor=west] (lga1) at ($(lght.east)+(0.44,0)$) {\ccellarc};
  \node[arcchip, anchor=west] (lga2) at ($(lga1.east)+(0.04,0)$) {\ccellarcrev};
  \node[anchor=west, inner sep=2.5pt] (lgat) at (lga2.east) {cell arc};
  \node[narcchip, anchor=west] (lgn) at ($(lgat.east)+(0.44,0)$) {\cnetarc};
  \node[narcchip, anchor=west] (lgn2) at ($(lgn.east)+(0.04,0)$) {\cnetarcrev};
  \node[anchor=west, inner sep=2.5pt] (lgnt) at (lgn2.east) {net arc};
  \draw[nilesNeutral!35, line width=0.4pt] (8.42,-4.27) -- (17.61,-4.27);
  \node[fill=white, inner xsep=5pt, inner ysep=0pt, gloss] at (13.015,-4.27) {three track groups, aligned at every token};
  \fill[nilesNeutral!11] (8.42,-4.44) rectangle (17.61,-4.72);
  \fill[nilesNeutral!5]  (8.42,-4.74) rectangle (17.61,-5.02);
  \fill[nilesChar!22]    (8.42,-5.04) rectangle (17.61,-5.32);
  \node[anchor=west, inner sep=0pt] at (8.54,-4.58) {\textbf{Token}};
  \node[anchor=west, inner sep=0pt] at (8.54,-4.88) {\textbf{Coordinates}};
  \node[anchor=west, inner sep=0pt] at (8.54,-5.18) {\textbf{Characterization}};
  \node[anchor=west, inner sep=0pt] at (11.30,-4.58) {what it is: pin, arc, R, C, delimiter};
  \node[anchor=west, inner sep=0pt] at (11.30,-4.88) {how it connects: relative pointers, branches, loops};
  \node[anchor=west, inner sep=0pt] at (11.30,-5.18) {how it behaves: logic, Liberty data, R and C};
}

\newcommand{\ovBottomRow}{%
  \draw[pframe] (0,0) rectangle (7.75,-2.95);
  \draw[pframe] (8.25,0) rectangle (17.78,-2.95);
  \node[ptitle] at (0.17,-0.17) {(c)\enspace Composed model: \ovSub{one transformer per level}};
  \node[ptitle] at (8.42,-0.17) {(d)\enspace Prediction and generation: \ovSub{from one shared representation}};
  \node[cellbox, minimum width=1.75cm, minimum height=0.72cm, anchor=west] (c2v) at (0.206,-0.92) {\textbf{\texttt{cell2vec}}\\[-1pt]library cells};
  \node[netbox,  minimum width=1.75cm, minimum height=0.72cm, anchor=west] (n2v) at (0.206,-1.80) {\textbf{\texttt{net2vec}}\\[-1pt]routed nets};
  \node[nlbox,   minimum width=2.75cm, minimum height=1.62cm, inner xsep=3pt, anchor=east] (nl) at (7.544,-1.36) {\textbf{\texttt{netlist2vec}}\\[1pt]composes cell and\\[-1pt]interconnect states in\\[-1pt]the subgraph sequence};
  \draw[cellflow] (c2v.east) -- node[above, inner sep=2pt, text=nilesCell!90!black]{pin, cell-arc states} (c2v.east -| nl.west);
  \draw[netflow]  (n2v.east) -- node[below, inner sep=2pt, text=nilesNet!80!black]{driver-to-sink states} (n2v.east -| nl.west);
  \node[anchor=north west, align=left, inner sep=0pt, text=black!70] at (0.22,-2.35)
    {Each transformer reads the connectivity encoded in its\\[-0.5pt]own aligned sequence. There is no separate graph encoder.};
  \draw[flow] (nl.east) -- (8.20,-1.36);
  \node[anchor=west, inner sep=0pt] at (8.42,-0.88) {\textbf{Predict}};
  \node[anchor=west, inner sep=0pt] at (9.90,-0.88) {arrival, slew, power, leakage, and area (differentiable)};
  \node[anchor=west, inner sep=0pt] at (8.42,-1.80) {\textbf{Generate}};
  \begin{scope}[start chain=going right, node distance=0.4mm]
    \node[on chain, varchip, anchor=west] at (9.90,-1.80) {\textcolor{nilesVariant!80!black}{\nilestok{ADDH}}};
    \node[on chain, chip, fill=white, draw=nilesVariant!75, densely dashed] {\textcolor{nilesVariant!80!black}{\nilestok{MASK}}};
    \ovV{LVT}
    \node[on chain, varchip] (g1) {\textcolor{nilesVariant!80!black}{\nilestok{F2}}};
  \end{scope}
  \begin{scope}[start chain=going right, node distance=0.4mm]
    \node[on chain, varchip, anchor=west] (g2) at ($(g1.east)+(0.62,0)$) {\textcolor{nilesVariant!80!black}{\nilestok{ADDH}}};
    \node[on chain, chip, fill=nilesVariant!38, draw=nilesVariant!90!black, line width=0.6pt] {\textcolor{nilesVariant!55!black}{\nilestok{D2}}};
    \ovV{LVT} \ovV{F2}
  \end{scope}
  \draw[-{Stealth[length=1.6mm]}, line width=0.7pt, draw=nilesVariant!85!black] ($(g1.east)+(0.10,0)$) -- ($(g2.west)+(-0.08,0)$);
  \node[anchor=west, inner sep=0pt, gloss] at (9.90,-2.36) {a masked variant token resolves to a legal library cell};
  \draw[guidance, line width=0.7pt, -{Stealth[length=1.6mm]}] (8.98,-1.08) -- (8.98,-1.60);
  \node[anchor=west, inner sep=0pt, text=nilesPhysics!85!black] at (9.09,-1.33) {guides};
}

\newcommand{\NilesOverviewFigure}{%
\begin{tikzpicture}[x=1cm,y=1cm,
  every node/.style={font=\scriptsize},
  pframe/.style={draw=nilesNeutral!45, line width=0.5pt, rounded corners=3pt},
  ptitle/.style={font=\footnotesize\bfseries, anchor=north west, inner sep=0pt},
  chip/.style={rounded corners=1.2pt, minimum height=4.6mm, inner xsep=1.3pt, inner ysep=0pt,
               font=\scriptsize, line width=0.45pt, draw=nilesNeutral!70, outer sep=0pt},
  pinchip/.style={chip, fill=nilesCell!13, minimum width=5.0mm},
  arcchip/.style={chip, fill=nilesCell!13, draw=nilesCell!70, minimum width=3.6mm},
  netchip/.style={chip, fill=nilesNet!16, draw=nilesNet!75, minimum width=5.0mm},
  narcchip/.style={chip, fill=nilesNet!16, draw=nilesNet!75, minimum width=3.6mm},
  delchip/.style={chip, fill=nilesNeutral!10, minimum width=3.3mm},
  varchip/.style={chip, fill=nilesVariant!15, draw=nilesVariant!75, minimum width=5.0mm},
  gloss/.style={text=black!62},
  pinlbl/.style={font=\scriptsize\ttfamily, inner sep=1pt},
  rclbl/.style={font=\scriptsize, text=nilesNet!78!black, inner sep=1pt},
  cellname/.style={font=\scriptsize\bfseries, text=nilesCell!85!black, inner sep=1.5pt}
]
\useasboundingbox (0,0.01) rectangle (17.78,-8.93);

\draw[pframe] (0,0) rectangle (7.75,-5.42);
\draw[pframe] (8.25,0) rectangle (17.78,-5.42);
\node[ptitle] at (0.17,-0.17) {(a)\enspace Circuit graph: \ovSub{the running example}};
\node[ptitle] at (8.42,-0.17) {(b)\enspace The NILES language: \ovSub{one traversal grammar at three levels}};
\draw[flow] (7.80,-2.71) -- (8.20,-2.71);
\ovPanelA
\ovPanelB

\draw[flow, rounded corners=2pt] (8.75,-5.47) -- (8.75,-5.695) -- (7.25,-5.695) -- (7.25,-5.92);

\begin{scope}[shift={(0,-5.97)}]
  \ovBottomRow
\end{scope}
\end{tikzpicture}%
}

\title{NILES: A Circuit Language for Foundation Models\\ in Generative Physical Design}
\author{%
  \begin{tabular}{ccc}
    Arash Hassibi\thanks{Corresponding author: \href{mailto:arash_hassibi@alumni.stanford.edu}{\texttt{arash\_hassibi@alumni.stanford.edu}}}\kern0.3em\thanks{Work done while at Synopsys, Inc.} & Pouria Mistani\footnotemark[2] & Soheil Nazar Shahsavani \\[0.5em]
    \multicolumn{3}{c}{Synopsys, Inc.} \\
    \multicolumn{3}{c}{Sunnyvale, California, USA}
  \end{tabular}
}

\date{}

\begin{document} \maketitle

\begin{abstract}
    \par\medskip\noindent
    NILES is a language that represents an implemented circuit as aligned token sequences, analogous to SMILES for molecular graphs.
    Each sequence is a traversal with branch delimiters for fan-out and paired markers for reconvergent loops, and aligned tracks carry relative pointers, logic function, electrical characterization, and physical implementation.
    A single grammar describes the inside of a standard cell, a routed net, and a connected netlist subgraph, so transformers can read circuit structure and physics from the same aligned sequence, with no separate graph encoder.
    NILESformer is a foundation model for circuits built from three such transformers: \texttt{cell2vec}, \texttt{net2vec}, and \texttt{netlist2vec} encode the three levels, where \texttt{netlist2vec} composes the cell and interconnect states into a contextual representation of the subgraph.
    Trained on an optimized design and controlled perturbations evaluated with a commercial place-and-route tool, NILESformer jointly learns two capabilities: a prior over the cell variants that the place-and-route flow selects and a differentiable predictor of timing, power, leakage, and area.
    As a first demonstration, it sizes the cells of a subgraph with masked discrete diffusion, which resolves their variant tokens step by step: the prior proposes likely choices and the predictor steers them toward the optimum of the sizing objective, replacing candidate-by-candidate tool analysis without enumerating every combination of cell variants.
    On unseen stages of an industrial 7\,nm block, NILESformer achieves sub-picosecond timing accuracy (0.29\,ps median error) and, when used as a differentiable simulator, finds the global optimum of its sizing objective on 98\% of enumerable subgraphs and processes 666 subgraph-sizing calls per second on four A100 GPUs.
    Inside a commercial place-and-route tool, NILESformer repairs 67--71\% of stages whose timing limits are tightened by 10\%.
\end{abstract}

    \section{Introduction}\label{introduction}
\begin{figure}[t]
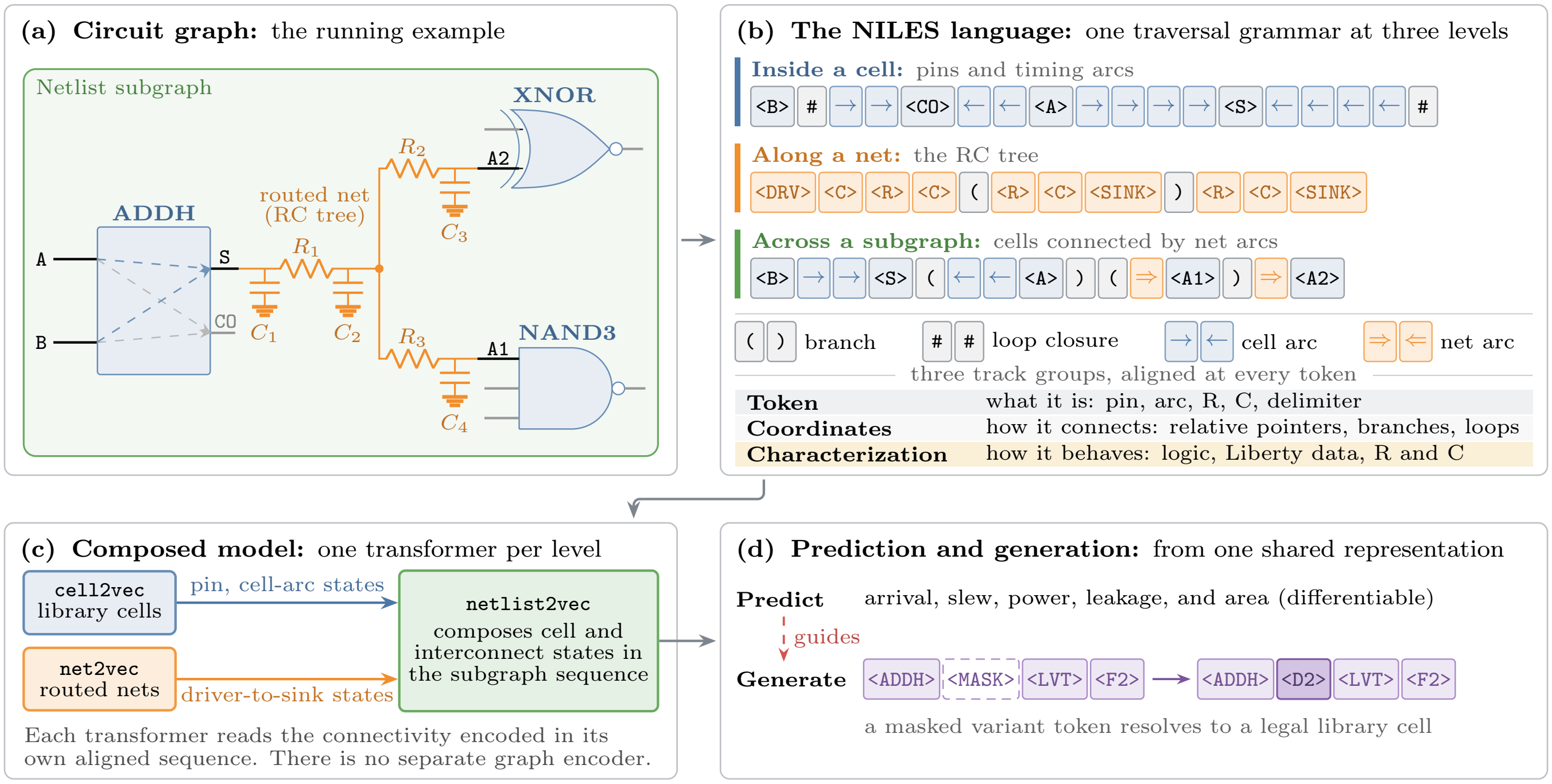

      \centering
      \NilesOverviewFigure
      \caption{Overview of NILES and NILESformer. In the same way SMILES writes a molecular graph as a string, NILES writes an implemented circuit as aligned token sequences. (a)~The running example: an ADDH driver, its routed net, and its XNOR and NAND3 sinks. (b)~The same circuit in the NILES language. One traversal grammar describes the inside of a cell, a routed net, and the connected subgraph, with parentheses for fan-out branches and paired \texttt{\#} markers for reconvergent loops. (c)~NILESformer's three transformers read these sequences directly, with no separate graph encoder, and \texttt{netlist2vec} composes the \texttt{cell2vec} and \texttt{net2vec} states. (d)~The composed model predicts timing, power, leakage, and area and generates legal cell variants. The same tokens and tracks can also describe a timing cone, a multi-stage path, or a full netlist.}
      \label{fig:niles-overview}
    \end{figure}

    NILES (Netlist Input Line Entry System) is a computational language for physical design. 
    In the same way SMILES writes a molecular graph as a string~\cite{weininger1988smiles}, NILES writes an implemented circuit as aligned token sequences (Figure~\ref{fig:niles-overview}). These sequences encode its standard cells, characterized library data, and routed interconnect, so that a transformer can learn how graph topology, physical implementation, and electrical behavior interact.
    NILESformer is a foundation model for circuits built from three such transformers. Unlike natural-language interfaces and tool-orchestrating agents, it does not generate scripts or invoke external workflows. It models circuit structure and physics directly.

    Domain-specific sequence representations, such as SMILES and the amino-acid sequences in AlphaFold~\cite{jumper2021alphafold}, have enabled foundation models to reason over scientific structure. A sequence alone is often not enough, however, especially for an implemented netlist. Alongside connectivity, its representation must encode Boolean logic, the direction and sense of each timing arc, the conditions under which an arc is active, the chosen implementation of every cell, routed interconnect, and continuous electrical characterization across large designs. NILES therefore represents circuits across multiple aligned \emph{tracks} rather than a single sequence.

    This paper introduces the NILES language and the NILESformer foundation model and demonstrates them on one generative use case: post-route cell sizing. Prior transformer-based sizers linearize timing paths~\cite{nath2022transsizer,lu2025legosize}, and LEGO-Size adds graph context through a separate graph transformer. In contrast, a NILES sequence is a traversal of the circuit graph itself, with fan-out, shared interconnect trunks, and reconvergence written into the sequence. As a foundation model, NILESformer encodes cells, routed interconnect, and netlist subgraphs into shared contextual representations that a wide range of generative physical-design tasks, such as buffer insertion and placement, can build on. These tasks would reuse the NILES language and the pretrained encoders and add their own training data, so no task would need a separate model trained from scratch (Section~\ref{beyond-cell-sizing}).

    \subsection{The Physical Implementation Bottleneck}\label{the-physical-implementation-challenge}
    Physical implementation maps a synthesized netlist to a manufacturable layout that satisfies timing, power, and area targets. It is a search over a vast combinatorial space of cell implementations, buffer locations, placements, and routing topologies. Although every design choice is discrete, its physical impact is continuous and nonlocal: a single local move alters electrical behavior across converging and diverging paths, turning physical optimization into a coupled assignment problem across the whole design rather than a set of independent local choices.

    Cell sizing makes this coupling concrete. In large designs, millions of instances may each need to be assigned a legal variant from a characterized Liberty library (the standard format for cell timing and power data). The variants of a logic function trade off drive strength, delay, internal power, leakage, input capacitance, and area. Upsizing a gate can repair its own path while loading the upstream driver, sharpening downstream transitions, increasing dynamic power, and shifting the critical arrival at a distant endpoint. Commercial physical-design and signoff tools model these interactions accurately, but repeated high-fidelity analysis still constrains how broadly candidate implementations can be explored, especially near timing and slew (signal transition time) limits.

    A circuit foundation model offers a complementary route. Trained on the outputs of a commercial place-and-route tool, NILESformer encodes circuit structure and electrical behavior in a single differentiable representation. It proposes legal implementations directly and acts as a fast physical predictor whose outputs quantify how timing, power, leakage, and area respond to a design move. In this approach, the model proposes candidate implementations, and its physical predictions steer the selection among them. GPUs evaluate thousands of candidates per second, and the tool verifies the resulting design.

    \subsection{Compositional Modeling with a Circuit Language}
\label{sec:compositional-modeling}
The NILES language writes a circuit at three levels (the inside of a library cell, a routed net, and a connected netlist subgraph) with one traversal grammar (Figure~\ref{fig:niles-overview}b). Tokens follow the graph, parentheses delimit fan-out branches, paired markers close reconvergent loops, and aligned tracks carry pointers and physics. We illustrate NILES on the single-stage circuit of Figure~\ref{fig:niles-overview}a. A NILES single stage spans from the input pins of the driver to the input pins of its sinks. In this circuit, a half-adder (ADDH) driver with inputs \pin{A} and \pin{B} drives a branching net from its sum output \pin{S} to input \pin{A2} of an XNOR gate and input \pin{A1} of a NAND3 gate. The carry output \pin{CO} belongs to a separate stage and is not part of this one.

  \paragraph{The three composable encoders.}
NILESformer models the characterized cells and routed interconnect
independently, then composes their states with the subgraph
representation in \texttt{netlist2vec}:
  \begin{enumerate}[leftmargin=1.6em,itemsep=4pt,topsep=3pt]
    \item \emph{The library-cell encoder (\texttt{cell2vec})} models each
standard cell as a traversal of its pins and characterized internal
timing arcs. The ADDH has four arcs, from each input to each output (Figure~\ref{fig:niles-overview}a, where the two arcs to \pin{CO} are gray because \pin{CO} lies outside the stage). Its traversal is the sequence below, in which the paired \texttt{\#} markers close the loop from \nilestok{B} to \nilestok{S} that a tree traversal would miss:
  \[\text{\nilestok{B}\;\texttt{\#}\;\ccellarc\;\ccellarc\;\nilestok{CO}\;\ccellarcrev\;\ccellarcrev\;\nilestok{A}\;\ccellarc\;\ccellarc\;\ccellarc\;\ccellarc\;\nilestok{S}\;\ccellarcrev\;\ccellarcrev\;\ccellarcrev\;\ccellarcrev\;\texttt{\#}}\]
  Each arc token carries its arc sense, its Liberty tables, and its \texttt{when} conditions (the input states under which the arc is active), and each input pin carries its pin capacitance. Self-attention fuses logic and physics into contextual per-pin states and per-arc states for each transition direction.

      \item \emph{The interconnect encoder (\texttt{net2vec})} models the
routed net as a driver-rooted RC tree
(Figure~\ref{fig:niles-overview}a). Written with a compact
grammar (\nilestok{DRV}, \nilestok{R}, \nilestok{C}, parentheses for
branch splits, and \nilestok{SINK}), the net of the running example becomes:
\[
\text{\textcolor{nilesNet}{
\nilestok{DRV}\;\nilestok{C}\;\nilestok{R}\;\nilestok{C}\;
(\,\nilestok{R}\;\nilestok{C}\;\nilestok{SINK}\,)\;
\nilestok{R}\;\nilestok{C}\;\nilestok{SINK}}}
\]
Self-attention over the RC values and tree structure produces one
contextual state per driver-to-sink path: $\mathbf n_1$ for
\texttt{XNOR.A2} and $\mathbf n_2$ for \texttt{NAND3.A1}. Each reflects
the shared trunk $(R_1,C_2)$ and its own branch, $(R_2,C_3)$ or
$(R_3,C_4)$.

        \item \emph{The netlist encoder (\texttt{netlist2vec})} composes the
        cell and interconnect states within the subgraph sequence, whose tokens
        represent cell pins, internal cell timing arcs (paired output-falling and output-rising tokens \ccellarc\,\ccellarc\ / \ccellarcrev\,\ccellarcrev), and driver-to-sink net arcs (\cnetarc\ / \cnetarcrev):
\[\text{\nilestok{B}\;\ccellarc\;\ccellarc\;\nilestok{S}\;(\,\ccellarcrev\;\ccellarcrev\;\nilestok{A}\,)\;(\,\cnetarc\;\nilestok{A1}\,)\;\cnetarc\;\nilestok{A2}}\]
A single stage is a tree, so this sequence uses branch delimiters only. Loop markers are needed when a subgraph has reconvergent paths, as they are inside the ADDH cell.

This model is compositional: rather than encoding each subgraph token from its identity alone, \texttt{netlist2vec} builds its base embeddings directly from \texttt{cell2vec} and \texttt{net2vec} token states (Figure~\ref{fig:niles-overview}c and Table~\ref{tab:stage-tracks}). Pin and cell-arc tokens receive the matching \texttt{cell2vec} states, and each net-arc token receives its \texttt{net2vec} driver-to-sink state, $\mathbf n_1$ or $\mathbf n_2$. Both \texttt{cell2vec} and \texttt{net2vec} are pretrained independently on standard-cell libraries and RC trees, then composed within \texttt{netlist2vec} and refined jointly end to end. Through self-attention over the connected subgraph, the composed model learns how the chosen ADDH implementation, interconnect parasitics, and sink capacitances jointly govern stage delay, slews, power, and area.

      \end{enumerate}

      \paragraph{The three aligned track groups.}
      In the sequences above, the token names alone specify only which
      circuit objects appear. To represent connectivity and physics together,
      NILES aligns three track groups at every sequence position:
      
      \begin{enumerate}[leftmargin=1.6em,itemsep=2pt,topsep=3pt,
        parsep=0pt,partopsep=0pt]

        \item \emph{The token track} identifies circuit objects (pins,
cell timing arcs, driver-to-sink net arcs, resistors, and
capacitors) and the branch delimiters and loop markers of the traversal.

\item \emph{The coordinate tracks} encode graph connectivity and
grouping: pin directions, arc senses, tree-parent offsets, relative
endpoint pointers, and group labels such as instance, net, and reconvergent-loop identifiers.

\item \emph{The characterization tracks} encode logical, electrical, and physical
behavior: Boolean functions, Liberty tables (timing, power, and current), pin
capacitances, interconnect parasitics, and per-cell attributes of the chosen variant, such as leakage and area.
      \end{enumerate}

Tables~\ref{tab:addh-tracks}--\ref{tab:stage-tracks} show the complete aligned tracks for the cell, RC tree, and subgraph of the running example. For now, each table can be read as three parallel groups of tracks at every sequence position, labeled Token, Coords., and Char. Section~\ref{niles-model-architecture-and-training} explains the individual tracks and how they are encoded, related, and fused.

\begin{table}[!htbp]
  \centering\scriptsize
  \setlength{\tabcolsep}{2.0pt}
  \renewcommand{\arraystretch}{1.12}
  \begin{adjustbox}{max width=\textwidth}
  \begin{tabular}{@{}ll cccccccccccccccccccc@{}}
  \toprule
  \textbf{Group} & \textbf{Track} & 0 & 1 & 2 & 3 & 4 & 5 & 6 & 7 & 8 & 9 & 10 & 11 & 12 & 13 & 14 & 15 & 16 & 17 & 18 & 19 \\
  \midrule
    \addlinespace[1.5pt]
  \textbf{Token} & token & BOS & \nilestok{B} & \texttt{\#} & \ccellarc & \ccellarc & \nilestok{CO} & \ccellarcrev & \ccellarcrev & \nilestok{A} & \ccellarc & \ccellarc & \ccellarc & \ccellarc & \nilestok{S} & \ccellarcrev & \ccellarcrev & \ccellarcrev & \ccellarcrev & \texttt{\#} & EOS \\
  & kind & special & pin & loop & arc & arc & pin & arc & arc & pin & arc & arc & arc & arc & pin & arc & arc & arc & arc & loop & special \\
  \midrule
    \addlinespace[1.5pt]
  \textbf{Coords.} & direction & $\cdot$ & in & $\cdot$ & $\cdot$ & $\cdot$ & out & $\cdot$ & $\cdot$ & in & $\cdot$ & $\cdot$ & $\cdot$ & $\cdot$ & out & $\cdot$ & $\cdot$ & $\cdot$ & $\cdot$ & $\cdot$ & $\cdot$ \\
  & arc sense & $\cdot$ & $\cdot$ & $\cdot$ & FF & RR & $\cdot$ & FF & RR & $\cdot$ & FF & FR & RF & RR & $\cdot$ & FF & FR & RF & RR & $\cdot$ & $\cdot$ \\
  & parent offset & $[r]$ & 1 & $\cdot$ & 2 & 1 & 1 & 1 & 1 & 1 & 1 & 1 & 1 & 1 & 1 & 1 & 1 & 1 & 1 & $\cdot$ & 2 \\
  & endpoint offset (from) & $\cdot$ & $\cdot$ & $\cdot$ & $+2$ & $+3$ & $\cdot$ & $-2$ & $-1$ & $\cdot$ & $+1$ & $+2$ & $+3$ & $+4$ & $\cdot$ & $+13$ & $+14$ & $+15$ & $+16$ & $\cdot$ & $\cdot$ \\
  & endpoint offset (to) & $\cdot$ & $\cdot$ & $\cdot$ & $-2$ & $-1$ & $\cdot$ & $+1$ & $+2$ & $\cdot$ & $-4$ & $-3$ & $-2$ & $-1$ & $\cdot$ & $+1$ & $+2$ & $+3$ & $+4$ & $\cdot$ & $\cdot$ \\
  & loop-marker offset & $\cdot$ & $\cdot$ & $[op]$ & $\cdot$ & $\cdot$ & $\cdot$ & $\cdot$ & $\cdot$ & $\cdot$ & $\cdot$ & $\cdot$ & $\cdot$ & $\cdot$ & $\cdot$ & $\cdot$ & $\cdot$ & $\cdot$ & $\cdot$ & 16 & $\cdot$ \\
  & pin pair (label) & $\cdot$ & $\cdot$ & $\cdot$ & 0 & 0 & $\cdot$ & 1 & 1 & $\cdot$ & 2 & 2 & 2 & 2 & $\cdot$ & 3 & 3 & 3 & 3 & $\cdot$ & $\cdot$ \\
  \midrule
    \addlinespace[1.5pt]
  \textbf{Char.} & \texttt{when} condition & $\cdot$ & $\cdot$ & $\cdot$ & w & w & $\cdot$ & w & w & $\cdot$ & w & w & w & w & $\cdot$ & w & w & w & w & $\cdot$ & $\cdot$ \\
  & Boolean function & $\cdot$ & $\cdot$ & $\cdot$ & $\cdot$ & $\cdot$ & $f(CO)$ & $\cdot$ & $\cdot$ & $\cdot$ & $\cdot$ & $\cdot$ & $\cdot$ & $\cdot$ & $f(S)$ & $\cdot$ & $\cdot$ & $\cdot$ & $\cdot$ & $\cdot$ & $\cdot$ \\
  & Liberty tables $\mathbf F$ (retrieved) & $\cdot$ & $\cdot$ & $\cdot$ & $\mathbf F$ & $\mathbf F$ & $\cdot$ & $\mathbf F$ & $\mathbf F$ & $\cdot$ & $\mathbf F$ & $\mathbf F$ & $\mathbf F$ & $\mathbf F$ & $\cdot$ & $\mathbf F$ & $\mathbf F$ & $\mathbf F$ & $\mathbf F$ & $\cdot$ & $\cdot$ \\
  & pin capacitance $\mathbf P$ (retrieved) & $\cdot$ & $\mathbf P$ & $\cdot$ & $\cdot$ & $\cdot$ & $\cdot$ & $\cdot$ & $\cdot$ & $\mathbf P$ & $\cdot$ & $\cdot$ & $\cdot$ & $\cdot$ & $\cdot$ & $\cdot$ & $\cdot$ & $\cdot$ & $\cdot$ & $\cdot$ & $\cdot$ \\
  & variant vector $\mathbf V$ (broadcast) & $\mathbf V$ & $\mathbf V$ & $\mathbf V$ & $\mathbf V$ & $\mathbf V$ & $\mathbf V$ & $\mathbf V$ & $\mathbf V$ & $\mathbf V$ & $\mathbf V$ & $\mathbf V$ & $\mathbf V$ & $\mathbf V$ & $\mathbf V$ & $\mathbf V$ & $\mathbf V$ & $\mathbf V$ & $\mathbf V$ & $\mathbf V$ & $\mathbf V$ \\
  \bottomrule
  \end{tabular}
  \end{adjustbox}
  \caption{Complete 20-position \texttt{cell2vec} tracks for the ADDH cell of the running example, grouped into Token, Coords., and Char. tracks. Per-token coordinates are added to the token states. Arc tokens with the same pin-pair label form a group. Group relations and the links from an arc to its endpoint pins are applied as attention biases. $\mathbf F$ denotes token-aligned Liberty arc characterization and $\mathbf P$ the retrieved input-pin capacitance. $[r]$ marks the traversal root. $[op]$ marks the opening marker of a pair, and the closing marker holds the offset back to it.}
  \label{tab:addh-tracks}
  
  \end{table}

\begin{table}[!htb]
  \centering\scriptsize
  \setlength{\tabcolsep}{2.4pt}
  \renewcommand{\arraystretch}{1.12}
  \begin{adjustbox}{max width=\textwidth}
  \begin{tabular}{@{}ll cccccccccccccc@{}}
  \toprule
  \textbf{Group} & \textbf{Track} & 0 & 1 & 2 & 3 & 4 & 5 & 6 & 7 & 8 & 9 & 10 & 11 & 12 & 13 \\
  \midrule
    \addlinespace[1.5pt]
  \textbf{Token} & token & BOS & \textcolor{nilesNet}{\nilestok{DRV}} & \textcolor{nilesNet}{\nilestok{C}} & \textcolor{nilesNet}{\nilestok{R}} & \textcolor{nilesNet}{\nilestok{C}} & \textcolor{nilesNet}{(} & \textcolor{nilesNet}{\nilestok{R}} & \textcolor{nilesNet}{\nilestok{C}} & \textcolor{nilesNet}{\nilestok{SINK}} & \textcolor{nilesNet}{)} & \textcolor{nilesNet}{\nilestok{R}} & \textcolor{nilesNet}{\nilestok{C}} & \textcolor{nilesNet}{\nilestok{SINK}} & EOS \\
  & kind & special & port & node & arc & node & branch & arc & node & port & branch & arc & node & port & special \\
  \midrule
    \addlinespace[1.5pt]
  \textbf{Coords.} & direction & $\cdot$ & out & $\cdot$ & $\cdot$ & $\cdot$ & $\cdot$ & $\cdot$ & $\cdot$ & in & $\cdot$ & $\cdot$ & $\cdot$ & in & $\cdot$ \\
  & node id (label) & $\cdot$ & 0 & 0 & 0,1 & 1 & $\cdot$ & 1,2 & 2 & 2 & $\cdot$ & 1,3 & 3 & 3 & $\cdot$ \\
  & depth & 0 & 0 & 0 & 1 & 1 & 1 & 2 & 2 & 2 & 1 & 2 & 2 & 2 & 0 \\
  & parent offset & $[r]$ & 1 & 1 & 1 & 1 & $\cdot$ & 2 & 1 & 1 & $\cdot$ & 6 & 1 & 1 & 1 \\
  & branch offset & $\cdot$ & $\cdot$ & $\cdot$ & $\cdot$ & $\cdot$ & $[op]$ & $\cdot$ & $\cdot$ & $\cdot$ & 4 & $\cdot$ & $\cdot$ & $\cdot$ & $\cdot$ \\
  \midrule
    \addlinespace[1.5pt]
  \textbf{Char.} & resistance & $\cdot$ & $\cdot$ & $\cdot$ & $R_1$ & $\cdot$ & $\cdot$ & $R_2$ & $\cdot$ & $\cdot$ & $\cdot$ & $R_3$ & $\cdot$ & $\cdot$ & $\cdot$ \\
  & capacitance & $\cdot$ & $\cdot$ & $C_1$ & $\cdot$ & $C_2$ & $\cdot$ & $\cdot$ & $C_3$ & $\cdot$ & $\cdot$ & $\cdot$ & $C_4$ & $\cdot$ & $\cdot$ \\
  \bottomrule
  \end{tabular}
  \end{adjustbox}
  \caption{Complete 14-position \texttt{net2vec} tracks for the RC tree of the running example, grouped into Token, Coords., and Char. tracks. Rotary position embeddings encode the sequence position. Depth, parent, and branch coordinates are added to the token states. Tokens with the same node id form a group and are related through an attention bias. Resistance and capacitance are the only characterization inputs. Reduced-order moments, load sensitivities, and uncertainty are prediction targets rather than input tracks.}
  \label{tab:rcp-tracks}
\end{table}

\begin{table}[!htb]
    \centering\scriptsize
    \setlength{\tabcolsep}{2.0pt}
    \renewcommand{\arraystretch}{1.12}
    \begin{adjustbox}{max width=\textwidth}
    \begin{tabular}{@{}ll ccccccccccccccccc@{}}
    \toprule
    \textbf{Group} & \textbf{Track} & 0 & 1 & 2 & 3 & 4 & 5 & 6 & 7 & 8 & 9 & 10 & 11 & 12 & 13 & 14 & 15 & 16 \\
    \midrule
    \addlinespace[1.5pt]
    \textbf{Token} & token & BOS & \nilestok{B} & \ccellarc & \ccellarc & \nilestok{S} & ( & \ccellarcrev & \ccellarcrev & \nilestok{A} & ) & ( & \cnetarc & \nilestok{A1} & ) & \cnetarc & \nilestok{A2} & EOS \\
    & kind & special & pin & arc & arc & pin & branch & arc & arc & pin & branch & branch & arc & pin & branch & arc & pin & special \\
    \midrule
    \addlinespace[1.5pt]
    \textbf{Coords.} & direction & $\cdot$ & in & $\cdot$ & $\cdot$ & out & $\cdot$ & $\cdot$ & $\cdot$ & in & $\cdot$ & $\cdot$ & $\cdot$ & in & $\cdot$ & $\cdot$ & in & $\cdot$ \\
    & output edge & $\cdot$ & $\cdot$ & F & R & $\cdot$ & $\cdot$ & F & R & $\cdot$ & $\cdot$ & $\cdot$ & $\cdot$ & $\cdot$ & $\cdot$ & $\cdot$ & $\cdot$ & $\cdot$ \\
    & parent offset & $[r]$ & 1 & 1 & 1 & 1 & $\cdot$ & 2 & 1 & 1 & $\cdot$ & $\cdot$ & 7 & 1 & $\cdot$ & 10 & 1 & 1 \\
    & branch offset & $\cdot$ & $\cdot$ & $\cdot$ & $\cdot$ & $\cdot$ & $[op]$ & $\cdot$ & $\cdot$ & $\cdot$ & 4 & $[op]$ & $\cdot$ & $\cdot$ & 3 & $\cdot$ & $\cdot$ & $\cdot$ \\
    & endpoint offset (from) & $\cdot$ & $\cdot$ & $+1$ & $+2$ & $\cdot$ & $\cdot$ & $-2$ & $-1$ & $\cdot$ & $\cdot$ & $\cdot$ & $+7$ & $\cdot$ & $\cdot$ & $+10$ & $\cdot$ & $\cdot$ \\
    & endpoint offset (to) & $\cdot$ & $\cdot$ & $-2$ & $-1$ & $\cdot$ & $\cdot$ & $+2$ & $+3$ & $\cdot$ & $\cdot$ & $\cdot$ & $-1$ & $\cdot$ & $\cdot$ & $-1$ & $\cdot$ & $\cdot$ \\
    & instance (label) & $\cdot$ & 0 & 0 & 0 & 0 & $\cdot$ & 0 & 0 & 0 & $\cdot$ & $\cdot$ & $\cdot$ & 1 & $\cdot$ & $\cdot$ & 2 & $\cdot$ \\
    & net (label) & $\cdot$ & $\cdot$ & $\cdot$ & $\cdot$ & $\cdot$ & $\cdot$ & $\cdot$ & $\cdot$ & $\cdot$ & $\cdot$ & $\cdot$ & 0 & $\cdot$ & $\cdot$ & 0 & $\cdot$ & $\cdot$ \\
    \midrule
    \addlinespace[1.5pt]
    \textbf{Char.} & \texttt{cell2vec} pin state & $\cdot$ & $\mathbf J$ & $\cdot$ & $\cdot$ & $\mathbf J$ & $\cdot$ & $\cdot$ & $\cdot$ & $\mathbf J$ & $\cdot$ & $\cdot$ & $\cdot$ & $\mathbf J$ & $\cdot$ & $\cdot$ & $\mathbf J$ & $\cdot$ \\
    & cell-arc state & $\cdot$ & $\cdot$ & $\mathbf a^{\mathrm{F}}_{B\to S}$ & $\mathbf a^{\mathrm{R}}_{B\to S}$ & $\cdot$ & $\cdot$ & $\mathbf a^{\mathrm{F}}_{A\to S}$ & $\mathbf a^{\mathrm{R}}_{A\to S}$ & $\cdot$ & $\cdot$ & $\cdot$ & $\cdot$ & $\cdot$ & $\cdot$ & $\cdot$ & $\cdot$ & $\cdot$ \\
    & driver-to-sink state & $\cdot$ & $\cdot$ & $\cdot$ & $\cdot$ & $\cdot$ & $\cdot$ & $\cdot$ & $\cdot$ & $\cdot$ & $\cdot$ & $\cdot$ & $\mathbf n_2$ & $\cdot$ & $\cdot$ & $\mathbf n_1$ & $\cdot$ & $\cdot$ \\
    & driver-input slew & $\cdot$ & $s$ & $\cdot$ & $\cdot$ & $\cdot$ & $\cdot$ & $\cdot$ & $\cdot$ & $s$ & $\cdot$ & $\cdot$ & $\cdot$ & $\cdot$ & $\cdot$ & $\cdot$ & $\cdot$ & $\cdot$ \\
    \bottomrule
    \end{tabular}
    \end{adjustbox}
    \caption{Complete 17-position \texttt{netlist2vec} tracks for the subgraph of the running example, grouped into Token, Coords., and Char. tracks. Each cell arc is represented by a pair of tokens, one for output falling (F) and one for output rising (R), whereas each passive net arc is represented by a single token. Tokens with the same instance or net label form a group.
    $\mathbf J$ is the \texttt{cell2vec} pin state, $\mathbf a^{\mathrm F}/\mathbf a^{\mathrm R}$ the falling/rising cell-arc states, $\mathbf n_1/\mathbf n_2$ the \texttt{net2vec} driver-to-sink states, and $s$ the driver-input slew.}
    \label{tab:stage-tracks}
    
  \end{table}

  \subsection{Variant-Conditioned Generation and Guided Cell Sizing}\label{variant-conditioned-generation-and-guided-cell-sizing}
  \paragraph{Generative sizing via factorized variant tokens.}\label{niles-factorized-variant-tokens}
  The structural NILES token sequences introduced in Section~\ref{sec:compositional-modeling} encode pin--arc topology and graph connectivity, which are the same for every implementation of a logic gate. Every \texttt{ADDH} variant has exactly the same pins and timing arcs, regardless of drive strength or threshold-voltage (VT) type, so structural tokens alone cannot express \emph{which} physical implementation is chosen, and a new one cannot be generated from them. To enable generative cell sizing, NILES factorizes each library-cell name (anonymized in this paper) into a sequence of \textbf{variant tokens}, one per discrete design axis. The axes include function, drive strength, VT type, and cell form (e.g., the layout footprint of the cell):
  \[\texttt{LIBLVT08\_ADDH\_F2\_2}\;\;\xrightarrow[\text{variant}]{\text{tokenize}}\;\;\text{\nilestok{ADDH}\;\nilestok{D2}\;\nilestok{LVT}\;\nilestok{F2}}\]
The function token identifies the logical equivalence class and remains fixed during sizing. The other variant axes are masked, and generation resolves them one at a time. For example, \nilestok{ADDH}\;\nilestok{MASK}\;\nilestok{LVT}\;\nilestok{F2} leaves drive strength open. Each masked token can only be filled with a choice that the library offers for the tokens already chosen on the other axes, so every completed token sequence names a valid library cell. LEGO-Size~\cite{lu2025legosize} takes a similar view of a cell, factorizing it into gate-type, drive-strength, and threshold-voltage tokens and restricting its predictions to permitted tokens with a constraint mask. What NILESformer adds is the treatment of characterization under masking, described next.
  
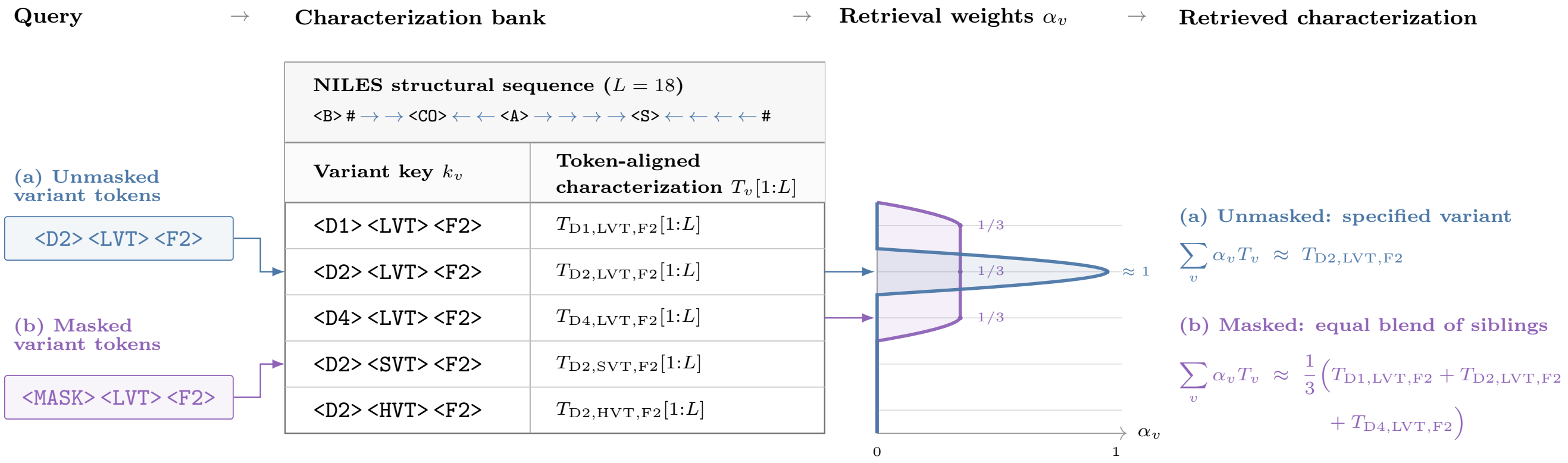
\begin{figure}[!htbp]
  \centering
  \resizebox{0.98\textwidth}{!}{%
  \begin{tikzpicture}[
    x=1cm,y=1cm,
    font=\scriptsize,
    flow/.style={-{Latex[length=1.7mm]},line width=0.55pt,draw=black!60},
    bank/.style={draw=black!55,line width=0.55pt,fill=white},
    query/.style={draw=black!50,rounded corners=1pt,minimum width=3.05cm,
      minimum height=0.58cm,align=center,font=\small},
    output/.style={draw=black!50,rounded corners=1pt,minimum width=2.75cm,
      minimum height=0.90cm,align=center,font=\scriptsize,inner sep=2.5pt}
  ]
  \colorlet{exactblue}{nilesCell}
  \colorlet{familyrust}{nilesVariant}
  \node[font=\footnotesize\bfseries,anchor=west] at (0,5.85) {Query};
  \node[font=\footnotesize\bfseries,anchor=west] at (3.75,5.85) {Characterization bank};
  \node[font=\footnotesize\bfseries,anchor=west] at (11.02,5.85) {Retrieval weights $\alpha_v$};
  \node[font=\footnotesize\bfseries,anchor=west] at (15.55,5.85) {Retrieved characterization};
  \node[font=\scriptsize,text=black!50] at (3.15,5.85) {$\rightarrow$};
  \node[font=\scriptsize,text=black!50] at (10.65,5.85) {$\rightarrow$};
  \node[font=\scriptsize,text=black!50] at (15.12,5.85) {$\rightarrow$};
  \draw[bank] (3.75,5.25) rectangle (10.95,0.30);
  \fill[black!3] (3.75,5.25) rectangle (10.95,4.18);
  \node[font=\bfseries\scriptsize,anchor=west] at (4.00,4.93)
    {NILES structural sequence ($L=18$)};
  \node[font=\scriptsize,anchor=west] at (4.00,4.54)
    {\texttt{<B>}\,\texttt{\#}\,\ccellarc\,\ccellarc\,\texttt{<CO>}\,\ccellarcrev\,\ccellarcrev\,\texttt{<A>}\,\ccellarc\,\ccellarc\,\ccellarc\,\ccellarc\,\texttt{<S>}\,\ccellarcrev\,\ccellarcrev\,\ccellarcrev\,\ccellarcrev\,\texttt{\#}};
  \fill[black!1.5] (3.75,4.18) rectangle (10.95,3.38);
  \draw[black!45,line width=0.60pt] (3.75,4.18) -- (10.95,4.18);
  \draw[black!45,line width=0.60pt] (3.75,3.38) -- (10.95,3.38);
  \draw[black!35] (7.02,4.18) -- (7.02,0.30);
  \node[font=\bfseries\scriptsize,anchor=west] at (4.00,3.78)
    {Variant key $k_v$};
  \node[font=\bfseries\scriptsize,anchor=west,align=left] at (7.24,3.74)
    {Token-aligned\\[2pt]characterization $T_v[1{:}L]$};
  \foreach \y in {2.764,2.148,1.532,0.916}{
    \draw[black!22] (3.75,\y) -- (10.95,\y);
  }
  \node[font=\small,anchor=west] at (4.00,3.072)
    {\nilestok{D1}\,\nilestok{LVT}\,\nilestok{F2}};
  \node[anchor=west] at (7.24,3.072) {$T_{\mathrm{D1,LVT,F2}}[1{:}L]$};
  \node[font=\small,anchor=west] at (4.00,2.456)
    {\nilestok{D2}\,\nilestok{LVT}\,\nilestok{F2}};
  \node[anchor=west] at (7.24,2.456) {$T_{\mathrm{D2,LVT,F2}}[1{:}L]$};
  \node[font=\small,anchor=west] at (4.00,1.840)
    {\nilestok{D4}\,\nilestok{LVT}\,\nilestok{F2}};
  \node[anchor=west] at (7.24,1.840) {$T_{\mathrm{D4,LVT,F2}}[1{:}L]$};
  \node[font=\small,anchor=west] at (4.00,1.224)
    {\nilestok{D2}\,\nilestok{SVT}\,\nilestok{F2}};
  \node[anchor=west] at (7.24,1.224) {$T_{\mathrm{D2,SVT,F2}}[1{:}L]$};
  \node[font=\small,anchor=west] at (4.00,0.608)
    {\nilestok{D2}\,\nilestok{HVT}\,\nilestok{F2}};
  \node[anchor=west] at (7.24,0.608) {$T_{\mathrm{D2,HVT,F2}}[1{:}L]$};
  \node[font=\bfseries\scriptsize,text=exactblue,anchor=west,align=left]
    at (0,3.61) {(a) Unmasked\\[-1pt]variant tokens};
  \node[query,draw=exactblue,fill=exactblue!7,text=exactblue,anchor=west] (qu2) at (0,2.900)
    {\nilestok{D2}\,\nilestok{LVT}\,\nilestok{F2}};
  \node[font=\bfseries\scriptsize,text=familyrust,anchor=west,align=left]
    at (0,1.63) {(b) Masked\\[-1pt]variant tokens};
  \node[query,draw=familyrust,fill=familyrust!7,text=familyrust,anchor=west] (qm2) at (0,0.78)
    {\nilestok{MASK}\,\nilestok{LVT}\,\nilestok{F2}};
  \coordinate (elbowAin) at (3.42,2.900);
  \coordinate (elbowAout) at (3.42,2.456);
  \coordinate (elbowBin) at (3.42,0.780);
  \coordinate (elbowBout) at (3.42,1.224);
  \draw[flow,draw=exactblue]
    (qu2.east) -- (elbowAin) -- (elbowAout) -- (3.75,2.456);
  \draw[flow,draw=familyrust]
    (qm2.east) -- (elbowBin) -- (elbowBout) -- (3.75,1.224);
  \foreach \y in {3.072,2.456,1.840,1.224,0.608}{
    \draw[black!13] (11.65,\y) -- (14.92,\y);
  }
  \draw[black!40] (11.65,0.30) -- (11.65,3.38);
  \draw[black!40,->] (11.65,0.30) -- (14.98,0.30);
  \node[font=\tiny,anchor=north] at (11.65,0.24) {$0$};
  \node[font=\tiny,anchor=north] at (14.84,0.24) {$1$};
  \node[font=\scriptsize,anchor=west] at (15.00,0.30) {$\alpha_v$};
  \fill[familyrust,fill opacity=0.10]
    (11.65,3.38)
    .. controls (12.05,3.32) and (12.70,3.18) .. (12.76,3.072)
    -- (12.76,1.840)
    .. controls (12.70,1.72) and (12.05,1.60) .. (11.65,1.532)
    -- (11.65,0.30) -- cycle;
  \draw[familyrust,line width=1.25pt,draw opacity=0.95]
    (11.65,3.38)
    .. controls (12.05,3.32) and (12.70,3.18) .. (12.76,3.072)
    -- (12.76,1.840)
    .. controls (12.70,1.72) and (12.05,1.60) .. (11.65,1.532)
    -- (11.65,0.30);
  \foreach \y in {3.072,2.456,1.840}{
    \fill[familyrust] (12.76,\y) circle[radius=0.9pt];
    \node[font=\tiny,text=familyrust,anchor=west] at (12.86,\y) {$1/3$};
  }
  \fill[exactblue,fill opacity=0.10]
    (11.65,3.38) -- (11.65,2.764)
    .. controls (12.20,2.72) and (14.72,2.59) .. (14.72,2.456)
    .. controls (14.72,2.32) and (12.20,2.19) .. (11.65,2.148)
    -- (11.65,0.30) -- cycle;
  \draw[exactblue,line width=1.25pt,draw opacity=0.95]
    (11.65,3.38) -- (11.65,2.764)
    .. controls (12.20,2.72) and (14.72,2.59) .. (14.72,2.456)
    .. controls (14.72,2.32) and (12.20,2.19) .. (11.65,2.148)
    -- (11.65,0.30);
  \fill[exactblue] (14.72,2.456) circle[radius=0.9pt];
  \node[font=\tiny,text=exactblue,anchor=west] at (14.79,2.456) {$\approx 1$};
  \draw[flow,draw=exactblue] (10.95,2.456) -- (11.62,2.456);
  \draw[flow,draw=familyrust] (10.95,1.840) -- (11.62,1.840);
  \node[font=\bfseries\scriptsize,text=exactblue,anchor=west]
    at (15.55,3.18) {(a) Unmasked: specified variant};
  \node[font=\scriptsize,text=exactblue,anchor=west]
    at (15.55,2.58)
    {$\displaystyle \sum_v \alpha_v T_v \;\approx\; T_{\mathrm{D2,LVT,F2}}$};
  \node[font=\bfseries\scriptsize,text=familyrust,anchor=west]
    at (15.55,1.73) {(b) Masked: equal blend of siblings};
  \node[font=\scriptsize,text=familyrust,anchor=west,align=left]
    at (15.55,0.78)
    {$\displaystyle
      \begin{aligned}
        \sum_v \alpha_v T_v
        &\;\approx\; \frac{1}{3}\Bigl(
          T_{\mathrm{D1,LVT,F2}} + T_{\mathrm{D2,LVT,F2}} \\[-3pt]
        &\hphantom{\;\approx\; \frac{1}{3}\Bigl(}
          {}+ T_{\mathrm{D4,LVT,F2}}\Bigr)
      \end{aligned}$};
  \end{tikzpicture}%
  }
  \caption{Variant-conditioned characterization retrieval for ADDH. (a)~An unmasked query retrieves the characterization of one specific variant ($\alpha_v \approx 1$). (b)~When drive strength is masked, the compatible D1, D2, and D4 siblings receive equal weight. Panel~(b) shows an idealized profile restricted to these siblings. The learned profile also weights the siblings equally but may put some weight on cells outside the compatible class.}
  \label{fig:variant-conditioned-characterization}
\end{figure}

\paragraph{Leak-free variant-conditioned characterization via retrieval superposition.}
When a variant token is masked, the cell's Liberty data must not reveal the hidden answer. NILESformer therefore uses only the visible variant tokens of a cell to retrieve its characterization. The result is a weighted blend, or \emph{superposition}, of the characterization of the library's cells, with one weight per cell. The same weights are used for timing, power, capacitance, leakage, area, and waveform data, which keeps these physical attributes mutually consistent. When every variant token is visible, all the weight is on one cell. When a token is masked, the cells that match the visible tokens receive equal weight, so the blend does not reveal which one is hidden, and it narrows to a single cell as the masked tokens are filled in (Figure~\ref{fig:variant-conditioned-characterization}). Section~\ref{cell2vec-learning-library-cells} defines the mechanism, and Section~\ref{training-and-prediction-results} evaluates its learned behavior.

\paragraph{Physics-guided sizing by iterative unmasking.}
Trained on optimized post-route stages paired with tool-analyzed perturbations (Section~\ref{sec:sizing-data}), \texttt{netlist2vec} produces two complementary outputs from the same contextual representation: a prior over legal cell choices and differentiable predictions of stage timing, slew, power, leakage, and area. At inference, cell sizing proceeds via iterative unmasking (absorbing-state discrete diffusion). The variant axes start masked. Each step tilts the prior scores by the model's predicted sizing objective, commits the most confident legal choice, and re-encodes the updated circuit context. This procedure, which we call physics-guided generation, evaluates every legal variant of each cell (Section~\ref{sec:guidance}). Alternatively, NILESformer can be used as a differentiable simulator, a method we call differentiable guidance: the gradient of the predicted objective selects a short list of candidate changes, and NILESformer evaluates only those instead of every variant of every cell. The savings grow with the size of the subgraph. In both cases, the commercial timer verifies the final cells (Section~\ref{sec:signoff-loop}).

\paragraph{Compositional scaling beyond single stages.}
Single-stage subgraphs serve as the controlled experimental testbed in this work. On many of these subgraphs, the candidate space is small enough to find the global optimum of the sizing objective by enumeration. Section~\ref{sec:sizing-scaling} describes two routes to larger circuit regions: processing a netlist or timing cone level by level with a model trained on single-stage subgraphs, and training \texttt{netlist2vec} directly on larger subgraphs.

\subsection{Relation to Prior Work}\label{relation-to-prior-work}
\paragraph{Learning and optimization in physical design.}
Machine learning in physical design has largely produced single-task tools, such as learned placers~\cite{mirhoseini2021graph} and netlist graph neural networks~\cite{guo2022timinggnn,zhang2020grannite}. Standalone library-cell embeddings have also been proposed~\cite{liang2025lib2vec}. General circuit encoders such as CircuitEncoder and NetTAG~\cite{fang2025circuitencoder,fang2025nettag} now learn embeddings that transfer across design tasks~\cite{fang2025circuitfmsurvey}, but they are designed for prediction, not for generating legal cell choices. Classical cell sizing relies on posynomial or geometric programming with simplified analytical delay models~\cite{fishburn1985tilos,boyd2005gp}, or on sensitivity heuristics that modify one cell at a time and check the changes by static timing analysis~\cite{hu2012sensitivity}. The ISPD-2012 contest provides a benchmark suite for discrete cell sizing~\cite{ozdal2012ispd}. Differentiable optimization has since brought gradients to placement and sizing, including GPU-accelerated analytical placement~\cite{lin2019dreamplace}, timing-driven placement~\cite{guo2022dtdp}, joint placement and gate sizing~\cite{du2024fusion}, and gate sizing with INSTA, a GPU-accelerated differentiable timer~\cite{lu2025insta}. Where these methods optimize timing, they compute it with a timing engine rather than learning it.

\paragraph{Learned sizers.}
Two learned sizers are the closest prior work. TransSizer~\cite{nath2022transsizer} feeds a timing path to a transformer as a sequence of instance features and generates a size for each instance. LEGO-Size~\cite{lu2025legosize} additionally factorizes each library cell into gate-type, drive-strength, and threshold-voltage tokens with a function token, and attaches encoded timing tables and pin capacitance and resistance to them. It pretrains a transformer over timing paths by masked-token and arrival-increment prediction, restricts each prediction to permitted tokens with a constraint mask, and refines the predicted cell probabilities by gradients through a differentiable timing engine. NILES uses a similar factorized, legality-constrained representation of a cell (Section~\ref{variant-conditioned-generation-and-guided-cell-sizing}). This work differs from LEGO-Size in three ways:

\begin{enumerate}[leftmargin=1.6em,itemsep=2pt,topsep=3pt,
                  parsep=0pt,partopsep=0pt]

\item \emph{Resolution}. Prior learned sizers treat the cell as the smallest unit. In LEGO-Size a cell is a few tokens with an attached table embedding, and interconnect is not tokenized. NILES tokens represent objects one level below the cell: pins, timing arcs with their sense and conditions, resistors, capacitors, branch delimiters, and driver-to-sink net arcs. Any standard cell is a traversal of pins and arcs, any routed net is a tree of resistors and capacitors, and any connected subgraph is a composition of the two. What distinguishes one cell or net from another is the numerical data on the characterization tracks, such as Liberty tables, pin capacitances, and interconnect parasitics, aligned with the pin, arc, resistor, and capacitor tokens. The tokens for arcs, branches, loops, resistors, and capacitors are the same for every library. Pin-name, function, and variant tokens still follow the library's naming, as LEGO-Size's tokens do, and \texttt{cell2vec} is trained for one library (Section~\ref{training-the-niles-model-family}).

\item \emph{Source of the physics}. In LEGO-Size, the timing effect of a candidate cell comes from the commercial tool's what-if analysis and is propagated by the differentiable timer. In this work, the effect of a candidate on arrival, slew, power, leakage, and area is predicted by NILESformer itself, so the search needs no tool query per candidate.

\item \emph{Objective}. LEGO-Size optimizes total negative slack, whereas NILESformer sizes cells for power, leakage, and area subject to timing and slew limits.

\end{enumerate}

The trade-off is in scope and evidence. LEGO-Size operates on whole timing paths with design-level context and is evaluated on five unseen blocks of 1.2 to 1.8 million cells. NILESformer operates on connected netlist subgraphs and is evaluated in this paper on unseen single-stage subgraphs of a single block, so the two are not compared numerically.

\paragraph{A graph, not a path.}
The structural difference is that a NILES sequence encodes a graph, not a path. TransSizer and LEGO-Size linearize a timing path, which is a chain, and LEGO-Size supplies graph context through a separate graph transformer. In NILES, the token track defines the traversal, with branch delimiters for fan-out and paired markers for reconvergent loops, and the coordinate tracks encode connectivity as relative pointers and attention biases. Fan-out, shared interconnect trunks, and reconvergence are therefore part of the language, and one transformer reads them with no separate graph encoder. NILES is not limited to single stages. The same tokens and tracks can describe any connected subgraph, from a timing cone or a multi-stage path to a full netlist, and the same architecture can read it, given enough model capacity, training data, and compute. This paper demonstrates NILES and NILESformer on single-stage subgraphs (Section~\ref{variant-conditioned-generation-and-guided-cell-sizing}). Section~\ref{training-and-prediction-results} shows that the models recover this graph structure: on validation stages, \texttt{netlist2vec} recovers every masked cell-arc and net-arc token, and \texttt{net2vec} predicts the depth and branch count of held-out RC trees.

\paragraph{Graph-to-sequence encodings.}
Writing a graph as a sequence is well established in chemistry, where SMILES and SELFIES write a molecular graph as a string~\cite{weininger1988smiles,krenn2020selfies}, and it has since reached process engineering and circuit design. SFILES writes process flowsheets in a SMILES-style notation~\cite{vogel2023sfiles}, Circuit Transformer generates and-inverter graphs as depth-first token sequences~\cite{li2025circuittransformer}, and AnalogGenie generates analog topologies as pin-level sequences~\cite{gao2025analoggenie}. These encodings describe topology. For buffer insertion, BUFFALO~\cite{hsiao2025buffalo} writes a net as a depth-first sequence of cells in which parentheses mark the tree structure, and it splits each library-cell name into a gate-type token and a gate-size token. BUFFALO also aligns a sequence of cell embeddings, computed from cell and pin features, with the token sequence. Its smallest unit is the cell, and it does not tokenize pins, timing arcs, or interconnect. In comparison, NILES writes implemented digital circuits at pin, timing-arc, and RC-segment resolution and uses one traversal grammar for the inside of a cell, a routed net, and a connected subgraph. It aligns relative coordinates, legal implementation choices, continuous multi-modal cell characterization, and routed interconnect physics with every token, and one compositional generative model, NILESformer, reads these aligned sequences.

\paragraph{What this work adopts and what it adds.}
This work adopts established building blocks. Factorized cell tokens, masked-token pretraining, and legality masking appear in LEGO-Size~\cite{lu2025legosize}. Masked language modeling~\cite{devlin2019bert}, masked generative modeling~\cite{chang2022maskgit}, discrete diffusion~\cite{austin2021d3pm}, and predictor guidance~\cite{dhariwal2021diffusion,gruver2023nos,nisonoff2024guidance} are standard generative methods, and guidance also has a predictor-free form~\cite{ho2022classifier}. What this work adds is the circuit language, with its tokenization of the inside of the cell and of routed interconnect. It also adds the composition of the three encoders, a learned predictor of timing, power, leakage, and area, and characterization retrieval that does not reveal a masked choice. NILESformer's legal-variant prior and differentiable physical predictor are trained jointly on the same composed circuit representation. The physical predictions can therefore guide generation without an external surrogate model, and the commercial tool provides final verification.

\subsection{Contributions and Paper Organization}\label{contributions-and-paper-organization}

This work makes five key contributions. The first is the circuit language, and the other four build on it.

\begin{enumerate}[leftmargin=1.6em,itemsep=2pt,topsep=3pt,
                  parsep=0pt,partopsep=0pt]

\item \emph{A circuit language}. We introduce a graph-to-sequence
encoding for implemented circuits in which the token sequence is a
traversal of the circuit graph, written with one grammar for library
cells, routed interconnect, and connected subgraphs. Position-aligned
tracks bind relative coordinates, legal variant axes, and
continuous Liberty and interconnect physics to every token. Prior
transformer-based sizers linearize timing paths. In contrast, NILES writes
fan-out, shared interconnect trunks, and reconvergence into the
aligned sequence itself.

\item \emph{A compositional circuit foundation model}. The subgraph
sequence refers to the same pins, cell arcs, and routed nets that the cell
and net sequences describe. In NILESformer, the independently pretrained
library-cell encoder (\texttt{cell2vec}) and interconnect encoder
(\texttt{net2vec}) are therefore composed into the subgraph model
(\texttt{netlist2vec}) at the matching tokens, through contextual pin
states, falling and rising cell-arc states, and driver-to-sink RC
states. When the variant tokens of a cell are masked, its
characterization is retrieved without revealing the hidden choice.

\item \emph{A learned physical predictor}. From the composed sequence,
NILESformer predicts timing, power, leakage, and area with one
differentiable model. On unseen industrial 7\,nm post-route stages from
a single placed-and-routed block, it achieves sub-picosecond timing
accuracy: the median arrival error against the commercial timer is
$0.29$\,ps, about $1\%$ of the median stage delay. It also
closely tracks the tool's power, leakage, and area, and the validation
error continues to fall as training is extended and the corpus is enlarged.

\item \emph{Guided generative cell sizing}. As a first demonstration,
we formulate cell sizing as absorbing-state discrete diffusion over
legal variants, guided by predictions of timing, power, leakage, and
area. Physics-guided generation finds the global optimum of the sizing
objective in $99.2\%$ of enumerable cases (smaller subgraphs for which
exhaustive search is possible) and processes $459$ sizing calls per
second on four A100 GPUs. Differentiable guidance uses NILESformer as a
differentiable simulator: the gradient of the sizing objective selects a short list of
candidates, and NILESformer evaluates only those instead of every
variant of every cell. It finds that optimum in $97.7\%$ of enumerable cases and processes
$666$ calls per second. Its speed advantage over physics-guided generation grows from
$1.5\times$ on three-cell subgraphs to more than $3\times$ on subgraphs
with seven or more cells.

\item \emph{Validation inside a commercial place-and-route tool}. NILESformer
runs inside a commercial place-and-route tool, where the commercial
timer checks the cells it selects. On 148 held-out stages whose timing
limits are tightened so that every stage starts with a violation, the
timer confirms that NILESformer repairs $67$--$71\%$ of them across the four
sizing configurations tested (Section~\ref{sec:pnr-verification}).

\end{enumerate}

Section~\ref{niles-model-architecture-and-training} explains how \texttt{cell2vec}, \texttt{net2vec}, and \texttt{netlist2vec} encode, compose, and learn the NILES representation. Section~\ref{generative-and-differentiable-cell-sizing} uses the resulting legal-variant prior and differentiable physical predictor for guided cell sizing with tool verification. Section~\ref{results} evaluates representation quality, physical accuracy, search quality, GPU throughput, and post-route timing repair inside the place-and-route tool. Section~\ref{discussion-and-future-directions} outlines how the representation scales and how it extends to buffering and placement, and Section~\ref{conclusion} concludes.

\section{NILESformer Architecture and Training}\label{niles-model-architecture-and-training}
Section~\ref{sec:compositional-modeling} introduced the three parallel track groups and showed their complete layouts for the running example. We now define the individual tracks and explain how per-token features, group relations, and characterization states are encoded and composed.

\subsection{Shared Architecture}\label{sec:multitrack-interface}
\paragraph{The traversal grammar.}
All three sequences are produced by the same depth-first traversal, applied to the corresponding circuit graph. The traversal starts at a root node and emits each node as a token when it first reaches it, followed by the arc tokens that lead to the next node. When the traversal branches at a node, the branches are enclosed in parentheses, so a closing parenthesis marks the return of the traversal to that node. The one exception applies outside any parentheses, where the last branch at a node continues without them. When the traversal reaches a node that is already in the sequence, it emits a loop marker instead of repeating the node, and a matching marker follows the first occurrence of that node. Nodes and arcs differ by level: a cell connects pins through timing arcs, a net connects ports and capacitors through resistors, and a subgraph connects pins through timing arcs and net arcs. A cell-arc token is written as \ccellarc{} or \ccellarcrev{}, depending on whether the traversal follows the arc from its input pin to its output pin or in the opposite direction. A net-arc token is likewise written as \cnetarc{} or \cnetarcrev{}, depending on whether the traversal follows it from the driver to a sink or from a sink back to the driver.

\paragraph{Per-token features and group relations.}
Each model uses the same input interface (Table~\ref{tab:token-kinds}). Token identity, per-token coordinates and features, and available physical values are encoded at the token position. Group relations are encoded differently. A group is a set of tokens that belong to the same circuit object, for example the tokens of one cell instance, the net arcs of one net, the tokens at one electrical node, or the paired markers of one reconvergent loop. A learned bias is added to the attention between any two tokens of the same group. A bias of the same kind is added to the attention between each arc token and its two endpoint pins. The bias weights are initialized to zero, so adding the group relations does not change the output of an already trained model at the start of fine-tuning. The resulting attention is
\begin{equation}
\mathrm{Attn}_h(Q,K,V)=\mathrm{softmax}\!\left(\frac{QK^{\top}}{\sqrt{d_k}}+B_h\right)V,\qquad B_{h,ij}=\sum_{c}\beta_{h,c}\,r_c(i,j),
\label{eq:relation-bias}
\end{equation}
where $r_c(i,j)\in\{0,1\}$ indicates that tokens $i$ and $j$ belong to the same group of kind $c$ or, for the endpoint kinds, that one is an arc token and the other is one of its endpoint pins. Each per-head weight $\beta_{h,c}$ is learned. Rotary position embeddings (RoPE)~\cite{su2021roformer} encode sequence order. Circuit connectivity is not inferred from that order: it is encoded in the coordinate tracks of the same aligned sequence, as relative pointers and same-group attention biases, so no separate graph encoder is needed.

\paragraph{Physical-value encoding and fusion.}
Continuous values are normalized with a robust signed-log transform before they enter the transformer, and missing measurements are marked with explicit masks rather than numerical placeholders. Scalar element attributes, such as resistance and capacitance, are projected and added directly to the token embedding. \texttt{cell2vec} uses a learned channel-wise gate to combine retrieved Liberty characterization with its structural token states. \texttt{netlist2vec} applies ReZero residual gates~\cite{bachlechner2021rezero} to the representations supplied by \texttt{cell2vec} and \texttt{net2vec}. Each gate is initialized to zero, so these representations contribute nothing at first, and the gate values are learned during the training of the composed model.

\paragraph{Relative pointers.}
As the running example in Tables~\ref{tab:addh-tracks}--\ref{tab:stage-tracks} shows, a relative pointer links a token to the structural object it refers to: arc tokens point to their endpoints, RC tokens to their parents or electrical nodes, and branch or loop markers to their matching delimiters. The pointers are relative offsets, not absolute positions, so their values stay the same when a sequence is shifted or becomes part of a longer one. An offset gives the distance back to the token it points to, so a positive offset points to an earlier position and a negative offset points to a later one. NILES tokenization is lossless by construction: together with the token track, these pointers determine the graph. Every arc token points to its two endpoint pins and every RC token to its parent, so a sequence can be decoded back to the circuit graph it was generated from.

\begin{table}[htbp]
\centering
\footnotesize
\setlength{\tabcolsep}{4pt}
\renewcommand{\arraystretch}{1.15}
\begin{tabularx}{\textwidth}{@{}l l X X@{}}
\toprule
\textbf{Group} & \textbf{Track} & \textbf{Examples} & \textbf{Use} \\
\midrule
Token & Identity & pin, arc, RC element, branch, port, special & learned token embedding \\
Token & Kind & structural kind & per-token role encoding \\
Coords. & Role & direction, arc sense, node role & per-token role encoding \\
Coords. & Coordinates/pointers & depth, parent, branch, loop, endpoint, instance, net & sinusoidal or learned coordinate encoding \\
Coords. & Group relations & same instance, net, electrical node, or loop, and arc endpoints & zero-initialized attention bias \\
Char. & Physical data/model states & Liberty data, $R/C$, input slew, \texttt{cell2vec} and \texttt{net2vec} states & direct addition or learned gating \\
\bottomrule
\end{tabularx}
\caption{Shared NILES input interface. The first four rows describe one token at a time, the group-relation row relates the tokens of a group to each other, and the last row adds physical data or states produced by \texttt{cell2vec} and \texttt{net2vec}.}
\label{tab:token-kinds}
\end{table}

\paragraph{Model sizes.}
All three encoders use the same width (Table~\ref{tab:model-sizes}), so \texttt{cell2vec} and \texttt{net2vec} states need no width-matching projection before the ReZero gates of \texttt{netlist2vec}.

\begin{table}[htbp]
\centering
\footnotesize
\setlength{\tabcolsep}{5pt}
\renewcommand{\arraystretch}{1.15}
\begin{tabular}{@{}l l r r r r r r@{}}
\toprule
\textbf{Encoder} & \textbf{Stack} & \textbf{Layers} & \textbf{Heads} & \textbf{Width} & \textbf{Feed-forward} & \makecell[r]{\textbf{Stack}\\\textbf{parameters}} & \makecell[r]{\textbf{Encoder}\\\textbf{parameters}} \\
\midrule
\texttt{cell2vec} & Cell transformer & 8 & 8 & 1024 & 4096 & 167.9\,M & 435.5\,M \\
 & Cross- and co-attention decoder & 4 & 4 & 1024 & 4096 & 50.4\,M & \\
\texttt{net2vec} & Transformer & 4 & 8 & 1024 & 4096 & 50.4\,M & 63.1\,M \\
\texttt{netlist2vec} & Transformer & 8 & 8 & 1024 & 4096 & 100.8\,M & 129.3\,M \\
\midrule
Composed model & & & & & & & 627.9\,M \\
\bottomrule
\end{tabular}
\caption{Transformer stacks and parameter counts of the reported model. Encoder totals also include embedders, retrieval, pooling, and all heads, including those used only in training. A \texttt{cell2vec} layer is larger than a \texttt{netlist2vec} layer of the same width because it contains the conditioning layers of its adaptive normalization. The decoder's four cross-attention layers form one co-attention block and one symmetric block, and each block has one layer per direction.}
\label{tab:model-sizes}
\end{table}

\subsection{Cell2Vec: Library-Cell Modeling}\label{cell2vec-learning-library-cells}

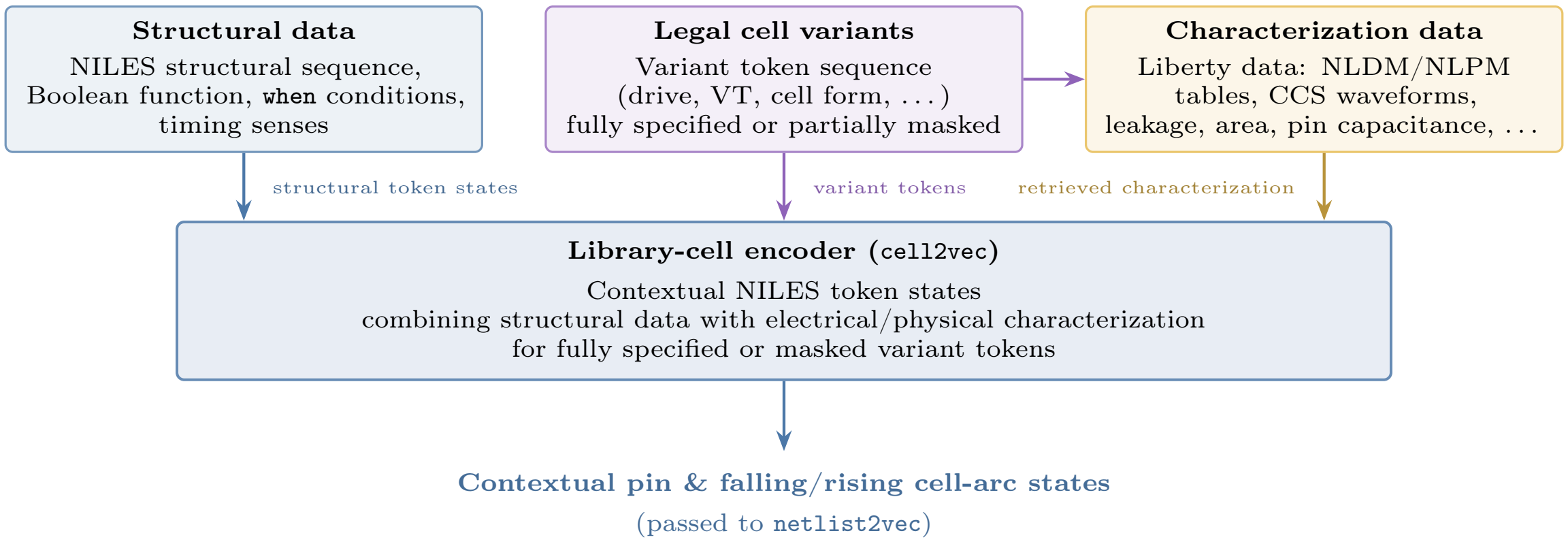
\begin{figure}[t]
  \centering
  \begin{tikzpicture}[
    font=\scriptsize,
    sourcebox/.style={
      rounded corners=2pt,
      align=center,
      text width=4.35cm,
      minimum height=1.28cm,
      inner sep=4pt,
      line width=0.6pt
    },
    modelbox/.style={
      cellbox,
      align=center,
      minimum width=11.8cm,
      minimum height=1.48cm,
      inner sep=5pt,
      line width=0.75pt
    }
  ]
  
  \node[sourcebox, fill=nilesCell!10, draw=nilesCell!78,
        anchor=north] (struct) at (-5.25,3.15)
  {\textbf{Structural data}\\[2pt]
   NILES structural sequence,\\
   Boolean function, \texttt{when} conditions,\\
   timing senses};
  
  \node[sourcebox, fill=nilesVariant!10, draw=nilesVariant!78,
        anchor=north] (variant) at (0,3.15)
  {\textbf{Legal cell variants}\\[2pt]
   Variant token sequence (drive, VT, cell form, \ldots)\\
   fully specified or partially masked};
  
  \node[sourcebox, fill=nilesChar!12, draw=nilesChar!82,
        anchor=north] (char) at (5.25,3.15)
  {\textbf{Characterization data}\\[2pt]
   Liberty data: NLDM/NLPM tables, CCS waveforms,\\
   leakage, area, pin capacitance, \ldots};
  
  \draw[flow, draw=nilesVariant] (variant.east) -- (char.west);
  
  \node[modelbox] (cell2vec) at (0,0.28)
  {\textbf{Library-cell encoder (\texttt{cell2vec})}\\[3pt]
   Contextual NILES token states\\
   combining structural data with electrical/physical characterization\\
   for fully specified or masked variant tokens};
  
  \draw[cellflow]
    (struct.south) -- node[midway, right=1.5mm, font=\tiny,
    text=nilesCell!85!black] {structural token states}
    (struct.south |- cell2vec.north);
  
  \draw[flow, draw=nilesVariant]
    (variant.south) -- node[midway, right=1.5mm, font=\tiny,
    text=nilesVariant!90!black] {variant tokens}
    (variant.south |- cell2vec.north);
  
  \draw[flow, draw=nilesChar!80!black]
    (char.south) -- node[midway, left=1.5mm, font=\tiny,
    text=nilesChar!70!black, align=right]
    {retrieved characterization}
    (char.south |- cell2vec.north);
  
  \draw[cellflow] (cell2vec.south) -- ++(0,-0.68);
  \node[font=\scriptsize, align=center, text=nilesCell!90!black,
        anchor=north] at ($(cell2vec.south)+(0,-0.76)$)
  {\textbf{Contextual pin \& falling/rising cell-arc states}\\[3pt]
   (passed to \texttt{netlist2vec})};
  
  \end{tikzpicture}
  \caption{\texttt{cell2vec} builds a library-cell
  representation from structural data, variant tokens, and
  variant-conditioned Liberty characterization. The variant tokens query
  the characterization bank, selecting one cell when they are fully
  specified and blending compatible cells when some are masked. The resulting
  contextual pin and falling/rising cell-arc states are passed to
  \texttt{netlist2vec}. NLDM, NLPM, and CCS denote the nonlinear delay model, the nonlinear power model, and the composite current source model.}
  \label{fig:cell2vec-parts}
  \end{figure}

Section~\ref{sec:compositional-modeling} introduced the ADDH NILES sequence and its token, coordinate, and characterization tracks in Figure~\ref{fig:niles-overview} and Table~\ref{tab:addh-tracks}. We now describe how \texttt{cell2vec} learns this representation. Figure~\ref{fig:cell2vec-parts} summarizes its inputs and output. The model encodes the logic and topology shared across ADDH variants separately from their variant-dependent electrical and physical characterization, then combines the two to represent either a specified cell or a partially masked family of legal implementations.

\paragraph{Pretrained cell components.}
Small expression transformers are first trained on Boolean functions and Liberty \texttt{when} conditions written in reverse Polish notation (RPN), a postfix tokenization of these expressions. A separate cell-structure model is trained on pins, directions, timing arcs, timing sense, branch depth, and reconvergence, without numerical Liberty data as input. A variant model is trained on the legal combinations of drive strength, threshold type, and cell form. Its contrastive training also includes illegal combinations, constructed by recombining real axis values into combinations that do not exist in the library, so that the model learns which combinations are legal. Characterization models then encode delay and slew tables, power tables, pin capacitance, leakage, area, and current-source waveform data at the matching NILES token positions.
These components initialize \texttt{cell2vec}
(Section~\ref{training-the-niles-model-family}).

\begin{figure}[htbp]
  \centering
  \begin{tikzpicture}[
    x=1cm,y=1cm,
    every node/.style={font=\scriptsize},
    encbox/.style={minimum width=4.0cm, minimum height=0.74cm, align=center},
    bankbox/.style={charbox, minimum width=4.3cm, minimum height=0.96cm, align=center},
    stackbox/.style={cellbox, minimum width=8.6cm, minimum height=0.74cm, align=center},
    outbox/.style={minimum width=4.1cm, minimum height=0.74cm, align=center}
  ]
  \node[align=center] (vtok) at (-5.6, 4.65)
    {{\tiny\color{nilesNeutral!90!black}Variant tokens of this cell}\\[2pt]
     \nilestok{ADDH}\;\nilestok{D2}\;\nilestok{LVT}\;\nilestok{F2}};
  \node[align=center] (stok) at (5.6, 4.65)
    {{\tiny\color{nilesNeutral!90!black}NILES structural sequence (Table~\ref{tab:addh-tracks})}\\[2pt]
     \nilestok{B}\;\texttt{\#}\;\ccellarc\;\ccellarc\;\nilestok{CO}\;\ccellarcrev\;\ccellarcrev\;\nilestok{A}\;\ccellarc\;\ccellarc\;\ccellarc\;\ccellarc\;\nilestok{S}\;\ccellarcrev\;\ccellarcrev\;\ccellarcrev\;\ccellarcrev\;\texttt{\#}};
  \node[varbox, encbox] (venc) at (-5.6, 3.35) {Variant encoder $\to$ query $\mathbf q$};
  \node[cellbox, encbox] (senc) at (5.6, 3.35) {Structural embedder};
  \draw[flow, draw=nilesVariant] (vtok.south) -- (venc.north);
  \draw[cellflow] (stok.south) -- (senc.north);
  \node[bankbox] (bank) at (-2.55, 1.90)
    {Characterization bank\\
     keys $\mathbf k_v \;\mid\;$ values $\mathbf T_v$ ($V$ variants)};
  \node[bankbox] (alpha) at (2.55, 1.90)
    {Retrieval weights $\alpha_v$ (Eq.~\eqref{eq:variant-retrieval})\\
     blended characterization $\sum_v \alpha_v \mathbf T_v$};
  \draw[flow, draw=nilesVariant]
  (venc.south) |- (bank.west)
  node[pos=0.7, below=1.5pt, font=\tiny, text=nilesVariant!90!black] {query $\mathbf q$};
  \draw[flow, draw=nilesChar!80!black] (bank.east) -- (alpha.west);
  \node[stackbox] (fuse) at (0, 0.50)  {Gated fusion $\to$ base embeddings};
  \node[stackbox] (t1)   at (0, -0.58) {(1) Cell transformer (AdaLN on $\mathbf q$ + retrieval-weight stats)};
  \node[stackbox] (t2)   at (0, -1.66) {(2) Cross- and co-attention decoder (variant $\leftrightarrow$ structure)};
  \draw[flow, draw=nilesChar!80!black]
    (alpha.south) -- (alpha.south |- fuse.north);
  \draw[cellflow]
    (senc.south) |- (fuse.east);
  \draw[flow, dashed, draw=nilesVariant]
    ($(venc.south)+(-1.1,0)$) |- (t1.west)
    node[pos=0.25, left=1.5mm, font=\tiny, align=right, text=nilesVariant!90!black]
    {AdaLN cond.\\[-1pt]$\mathbf q$ + $\alpha$ stats};
  \draw[cellflow] (fuse.south) -- (t1.north);
  \draw[cellflow] (t1.south)   -- (t2.north);
  \node[cellbox, outbox] (sout) at (-2.45, -2.95) {Pin-and-arc states $S'$};
  \node[varbox,  outbox] (vout) at ( 2.45, -2.95) {Variant states $V'$};
  \coordinate (outfork) at (0, -2.30);
  \draw[flow] (t2.south) -- (outfork);
  \draw[cellflow] (outfork) -| (sout.north);
  \draw[flow, draw=nilesVariant] (outfork) -| (vout.north);
  \node[charbox, outbox] (chead) at (-2.45, -4.15) {Characterization \&\\[-1pt]structural heads};
  \node[physbox, outbox] (vhead) at ( 2.45, -4.15) {Variant-generation \&\\[-1pt]ranking heads};
  \draw[cellflow] (sout.south) -- (chead.north);
  \draw[flow, draw=nilesVariant] (vout.south) -- (vhead.north);
  \end{tikzpicture}
  \caption{The \texttt{cell2vec} architecture. The variant tokens (top left) are encoded into a query $\mathbf q$ that retrieves a token-aligned characterization blend $\sum_v \alpha_v \mathbf T_v$ from the characterization bank. The blend is fused with the shared structural stream (top right). The variant query, augmented with retrieval-weight statistics, also modulates the cell transformer via adaptive layer normalization (AdaLN). A cross- and co-attention decoder between the two streams then produces pin-and-arc states $S'$ and variant states $V'$.}
  \label{fig:variant-conditioned-architecture}
  \end{figure}
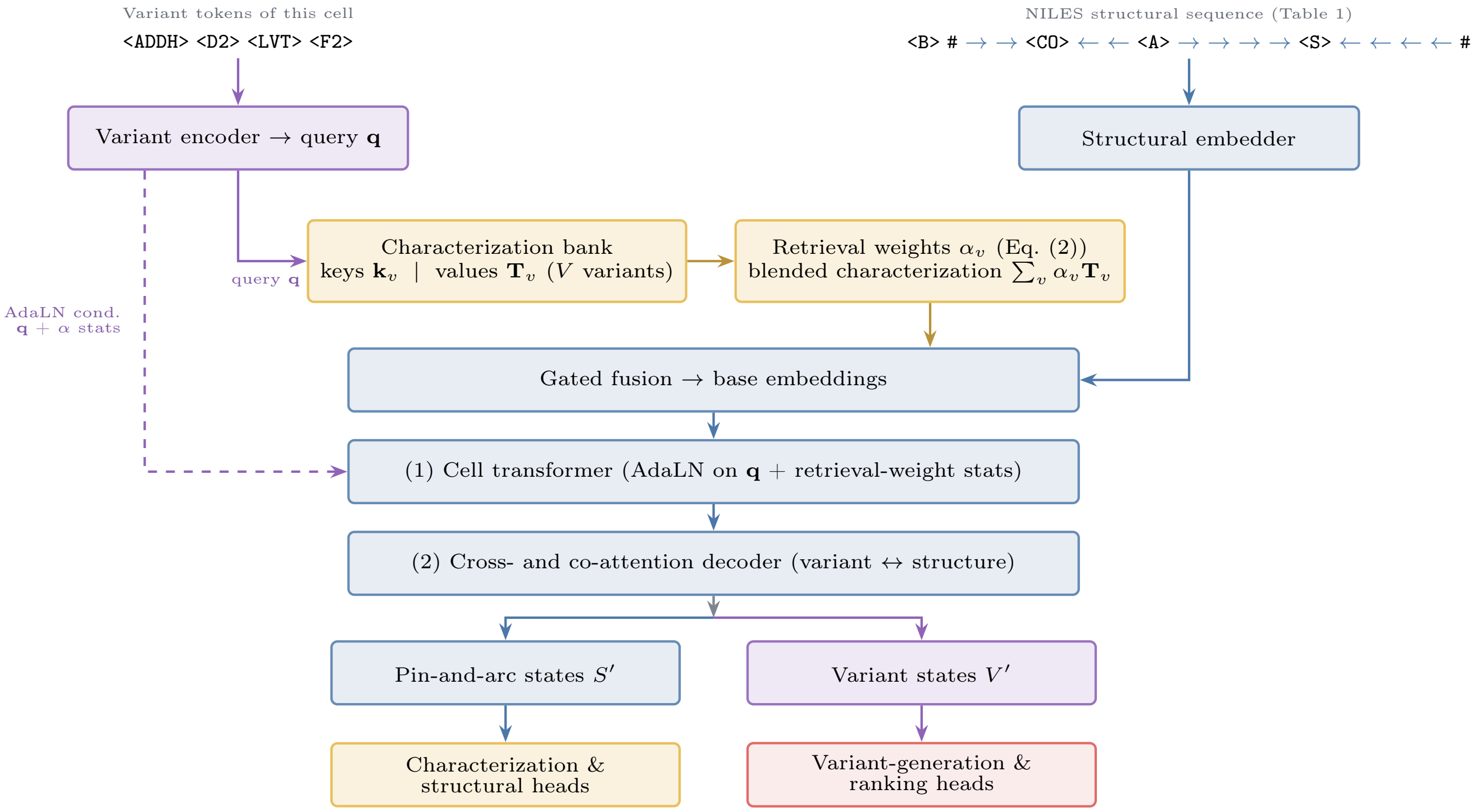

\paragraph{Variant-conditioned characterization.}
Section~\ref{variant-conditioned-generation-and-guided-cell-sizing} and Figure~\ref{fig:variant-conditioned-characterization} introduced variant-conditioned retrieval. We now define its mechanism within the full \texttt{cell2vec} architecture shown in Figure~\ref{fig:variant-conditioned-architecture}.
For each legal cell variant $v$ and each NILES structural token position $i$, the characterization encoders produce an entry $\mathbf T_{v,i}$ of the characterization bank. The cell's variant tokens, including any \nilestok{MASK} tokens, are encoded into a query $\mathbf q$. A momentum encoder~\cite{he2020moco}, updated as an exponential moving average, encodes each legal variant into a stable key $\mathbf k_v$. A single set of retrieval weights then blends the bank entries at every structural token position and across every characterization modality,
\begin{equation}
\alpha_v=\operatorname{softmax}_v\!\left(\frac{\mathbf q^\mathsf T\mathbf k_v}{\sqrt d\,\tau}\right),
\qquad
\mathbf d_i=\sum_v\alpha_v\mathbf T_{v,i}.
\label{eq:variant-retrieval}
\end{equation}
Here $d$ is the dimension of $\mathbf q$ and $\mathbf k_v$, and $\tau$ is a learned temperature. The retrieved characterization is combined with the cell-structure tokens through a learned gate. The variant query $\mathbf q$, augmented with summary statistics of the retrieval weights $\alpha_v$ (entropy, peak weight, and number of variants whose weight exceeds a threshold), conditions every transformer layer through adaptive layer normalization (AdaLN)~\cite{peebles2023dit}. This conditioning indicates to each layer whether the cell is fully specified or partially masked. The model then produces one set of states for pins and arcs and a second set for variant prediction and ranking. For each directed pin pair and output edge, attention pooling over that pair's arc tokens, queried by the two pin states, gives the falling or rising cell-arc state.

\paragraph{Specified and masked variants.}
Training uses two forward passes. In the fully specified pass, every variant axis is visible, although masked language modeling (MLM) may still be active on the structural sequence. Retrieval is supervised to select the exact legal cell, and the model is trained to reproduce that cell's characterization. In the masked pass, a random subset of variant axes is hidden in both the query and the keys, so the variants that agree on every visible axis form a compatible class and receive equal retrieval weights,
\begin{equation}
\alpha_v=\alpha_{v'}\qquad\text{whenever $v$ and $v'$ agree on every visible axis}.
\label{eq:marginal-retrieval}
\end{equation}
No training target identifies the hidden variant: the retrieval loss rewards the whole compatible class, and the generation, characterization, and ranking losses are applied to the resulting blended representation.

\paragraph{Prediction heads and objectives.}
Heads attached to the pin-and-arc states reconstruct delay and slew tables, power tables, pin capacitance, leakage, area, current-source waveforms and their scalar parameters, receiver capacitance, and Th\'evenin delay (the time for the driver's equivalent resistor--capacitor circuit to reach half the supply voltage). They also predict characterization at off-grid operating points and estimate local sensitivities and uncertainty. Heads attached to the variant states predict masked axis values and rank legal choices using delay, slew, power, area, and leakage. This ranker is used only while training \texttt{cell2vec}, not by the sizing algorithm. Masked-token heads recover NILES tokens, pin names, arc endpoints, function class, and symbolic expressions. Separate losses ensure that the falling and rising cell-arc states preserve worst-case delay and slew, represent the full pin pair, and do not collapse onto a single arc. Table~\ref{tab:model-heads-losses} summarizes the heads and losses of all three models.

\subsection{Net2Vec: Interconnect Modeling}\label{net2vec-learning-interconnects}
\paragraph{RC-tree representation.}
\texttt{net2vec} encodes each extracted RC tree as a token sequence rooted at the driver (Figure~\ref{fig:niles-overview}), with driver, sink, resistor, capacitor, branch, and special tokens. The resistance or capacitance of each element is normalized and supplied as an input at its token, and tree depth, parent and branch pointers, node roles, and electrical-node groups encode the connectivity. The same \texttt{net2vec} encoder processes the RC tree of every stage (Table~\ref{tab:rcp-tracks}).

\paragraph{Pooled representations.}
The encoder computes three pooled states from the token states. The whole-net state is the mean of the token states. The driving-point state is a learned projection of the driver-token state concatenated with the whole-net state, and each driver-to-sink state is a learned projection of the driver-token state concatenated with that sink's token state. Self-attention has already propagated the tree's resistances and capacitances into these token states. Each net-arc token of the subgraph sequence receives the driver-to-sink state of its path through a zero-initialized ReZero gate~\cite{bachlechner2021rezero}. The moments and uncertainty values predicted by \texttt{net2vec} are used in its training and are not inputs to \texttt{netlist2vec}.

\paragraph{Prediction heads and objectives.}
Masked-token heads recover token type, node role, resistance, and capacitance. Driver-to-sink heads predict Elmore delay, two higher transfer moments, and the sensitivity of all three to the sink load. Driving-point heads predict the first four moments at the driver and the load sensitivity of the two higher moments. Whole-net heads recover counts of nodes, resistors, capacitors, sinks, and branches, together with depth and fan-out statistics. The delay and moment heads can also predict a variance, trained with a Gaussian negative log-likelihood (NLL) loss, so the model estimates its own uncertainty. Together, these objectives require the representation to encode local RC values, global tree structure, path-specific transient behavior, load sensitivity, and uncertainty.

\subsection{Netlist2Vec: Compositional Subgraph Modeling}\label{netlist2vec-learning-circuit-subgraphs}
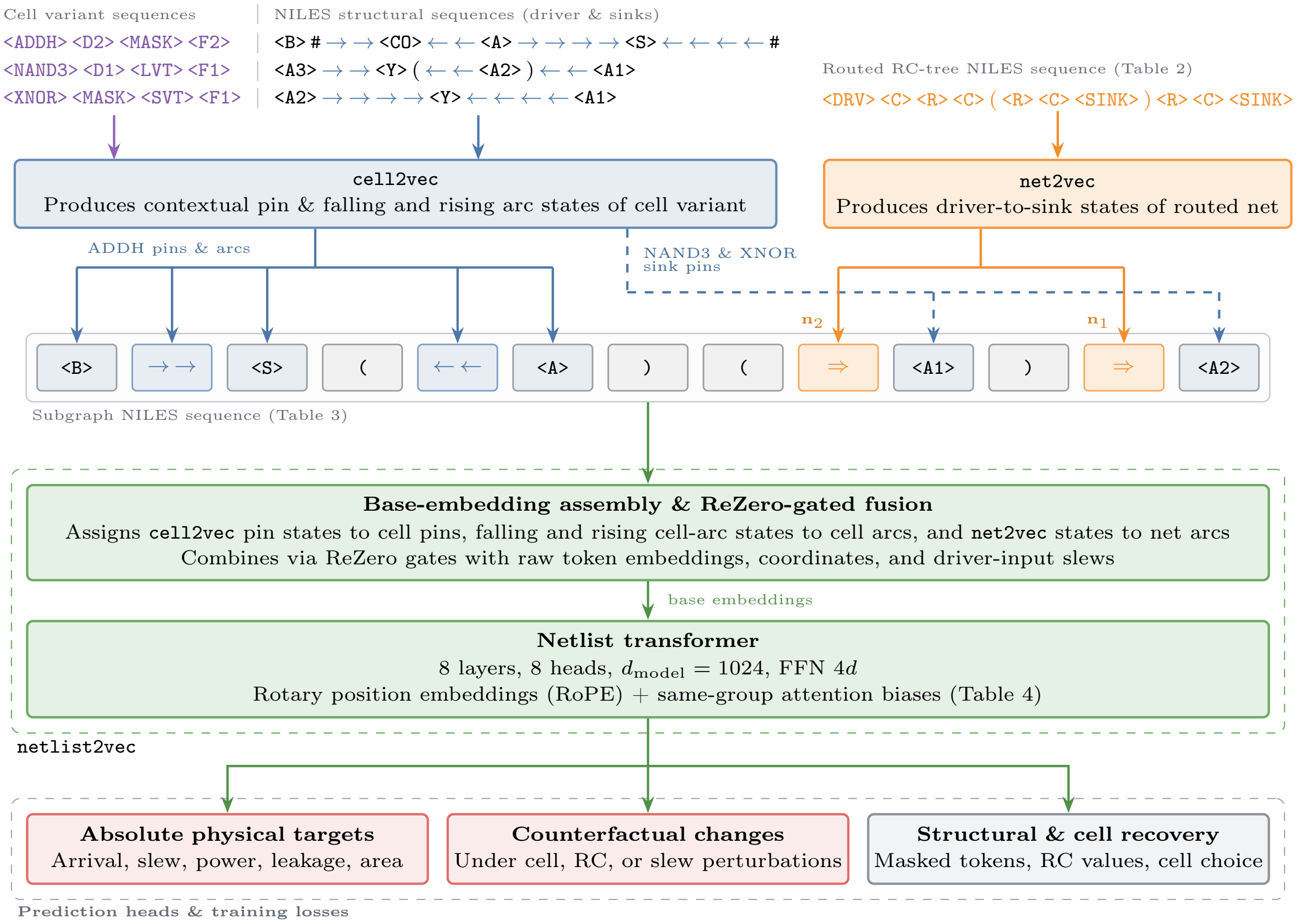
\begin{figure}[htbp]
  \centering
  \begin{tikzpicture}[
    x=1cm,y=1cm,
    every node/.style={font=\scriptsize},
    toktile/.style={rounded corners=1.5pt, minimum width=0.96cm, minimum height=0.56cm, align=center, font=\scriptsize, inner sep=1pt, line width=0.55pt},
    stackbox/.style={nlbox, minimum width=15.0cm, minimum height=1.04cm, align=center, thick},
    headcard/.style={text width=4.84cm, inner xsep=0pt, minimum height=0.84cm, align=center},
    grouplabel/.style={anchor=north west, inner sep=0pt}
  ]
  \node[align=left, anchor=south west, inner sep=0pt] (cellin) at (-7.80, 5.05)
    {\begin{tabular}{@{}l@{\;\;\textcolor{nilesNeutral!50}{|}\;\;}l@{}}
       {\tiny\color{nilesNeutral!90!black}Cell variant sequences} & {\tiny\color{nilesNeutral!90!black}NILES structural sequences (driver \& sinks)} \\[2pt]
       \textcolor{nilesVariant!90!black}{\nilestok{ADDH}\,\nilestok{D2}\,\nilestok{MASK}\,\nilestok{F2}} & \nilestok{B}\,\texttt{\#}\,\ccellarc\,\ccellarc\,\nilestok{CO}\,\ccellarcrev\,\ccellarcrev\,\nilestok{A}\,\ccellarc\,\ccellarc\,\ccellarc\,\ccellarc\,\nilestok{S}\,\ccellarcrev\,\ccellarcrev\,\ccellarcrev\,\ccellarcrev\,\texttt{\#} \\[1.5pt]
       \textcolor{nilesVariant!90!black}{\nilestok{NAND3}\,\nilestok{D1}\,\nilestok{LVT}\,\nilestok{F1}} & \nilestok{A3}\,\ccellarc\,\ccellarc\,\nilestok{Y}\,(\,\ccellarcrev\,\ccellarcrev\,\nilestok{A2}\,)\,\ccellarcrev\,\ccellarcrev\,\nilestok{A1} \\[1.5pt]
       \textcolor{nilesVariant!90!black}{\nilestok{XNOR}\,\nilestok{MASK}\,\nilestok{SVT}\,\nilestok{F1}} & \nilestok{A2}\,\ccellarc\,\ccellarc\,\ccellarc\,\ccellarc\,\nilestok{Y}\,\ccellarcrev\,\ccellarcrev\,\ccellarcrev\,\ccellarcrev\,\nilestok{A1}
     \end{tabular}};
    \node[align=left, anchor=south, inner sep=0pt] (netin) at (4.95, 5.05)
    {{\tiny\color{nilesNeutral!90!black}Routed RC-tree NILES sequence (Table~\ref{tab:rcp-tracks})}\\[3pt]
     \textcolor{nilesNet}{\nilestok{DRV}\,\nilestok{C}\,\nilestok{R}\,\nilestok{C}\,(\,\nilestok{R}\,\nilestok{C}\,\nilestok{SINK}\,)\,\nilestok{R}\,\nilestok{C}\,\nilestok{SINK}}};
  \node[cellbox, minimum width=9.2cm, minimum height=0.82cm, align=center] (jct) at (-3.05, 4.05)
    {\textbf{\texttt{cell2vec}}\\[1pt]
     Produces contextual pin \& falling and rising arc states of cell variant};
  \node[netbox, minimum width=5.2cm, minimum height=0.82cm, align=center] (rcp) at (4.95, 4.05)
    {\textbf{\texttt{net2vec}}\\[1pt]
     Produces driver-to-sink states of routed net};
  \draw[flow, draw=nilesVariant] (-6.45, 5.00) -- (-6.45, 4.46);
  \draw[cellflow]                (-2.05, 5.00) -- (-2.05, 4.46);
  \draw[netflow]                 (netin.south) -- (rcp.north);

  \node[pintoken, toktile]     (t1)  at (-6.90, 1.95) {\nilestok{B}};
  \node[cellarctoken, toktile] (t2)  at (-5.75, 1.95) {\ccellarc\,\ccellarc};
  \node[pintoken, toktile]     (t3)  at (-4.60, 1.95) {\nilestok{S}};
  \node[token, toktile, fill=nilesNeutral!10] (t4)  at (-3.45, 1.95) {\texttt{(}};
  \node[cellarctoken, toktile] (t5)  at (-2.30, 1.95) {\ccellarcrev\,\ccellarcrev};
  \node[pintoken, toktile]     (t6)  at (-1.15, 1.95) {\nilestok{A}};
  \node[token, toktile, fill=nilesNeutral!10] (t7)  at ( 0.00, 1.95) {\texttt{)}};
  \node[token, toktile, fill=nilesNeutral!10] (t8)  at ( 1.15, 1.95) {\texttt{(}};
  \node[netarctoken, toktile]  (t9)  at ( 2.30, 1.95) {\cnetarc};
  \node[pintoken, toktile]     (t10) at ( 3.45, 1.95) {\nilestok{A1}};
  \node[token, toktile, fill=nilesNeutral!10] (t11) at ( 4.60, 1.95) {\texttt{)}};
  \node[netarctoken, toktile]  (t12) at ( 5.75, 1.95) {\cnetarc};
  \node[pintoken, toktile]     (t13) at ( 6.90, 1.95) {\nilestok{A2}};

  \begin{scope}[on background layer]
    \node[draw=nilesNeutral!45, rounded corners=2.5pt, fill=black!1,
          fit=(t1)(t13), inner sep=3.5pt] (substrip) {};
  \end{scope}
  \node[grouplabel, font=\tiny\color{nilesNeutral!90!black}] (striplbl)
    at ($(substrip.south west)+(2pt,-2pt)$) {Subgraph NILES sequence (Table~\ref{tab:stage-tracks})};

  \coordinate (jctbus) at (-4.02, 3.16);
  \draw[cellflow, -] (jct.south -| jctbus) -- (jctbus);
  \draw[cellflow, -] (-6.90, 3.16) -- (-1.15, 3.16);
  \foreach \tok in {t1,t2,t3,t5,t6} {
    \draw[cellflow] (\tok.north |- jctbus) -- (\tok.north);
  }
  \node[font=\tiny, text=nilesCell!90!black, anchor=south west]
    at (-6.90, 3.18) {ADDH pins \& arcs};

  \coordinate (snkbus) at (-0.25, 2.86);
  \draw[cellflow, dashed, -] (jct.south -| snkbus) -- (snkbus);
  \draw[cellflow, dashed, -] (snkbus) -- (6.90, 2.86);
  \draw[cellflow, dashed] (3.45, 2.86) -- (t10.north);
  \draw[cellflow, dashed] (6.90, 2.86) -- (t13.north);
  \node[font=\tiny, text=nilesCell!90!black, align=left, anchor=west]
    at (-0.18, 3.24) {NAND3 \& XNOR\\[-1.5pt]sink pins};

  \coordinate (netbus) at (4.02, 3.16);
  \draw[netflow, -] (rcp.south -| netbus) -- (netbus);
  \draw[netflow, -] (2.30, 3.16) -- (5.75, 3.16);
  \draw[netflow] (2.30, 3.16) -- (t9.north)  node[pos=0.72, left=1pt, font=\tiny, text=nilesNet!90!black]{$\mathbf n_2$};
  \draw[netflow] (5.75, 3.16) -- (t12.north) node[pos=0.72, left=1pt, font=\tiny, text=nilesNet!90!black]{$\mathbf n_1$};

  \coordinate (fusetop) at ($(striplbl.south)+(0,-0.55cm-5pt)$);
  \node[stackbox, anchor=north] (fuse) at (0, 0 |- fusetop)
    {\textbf{Base-embedding assembly \& ReZero-gated fusion}\\[1.5pt]
     Assigns \texttt{cell2vec} pin states to cell pins, falling and rising cell-arc states to cell arcs, and \texttt{net2vec} states to net arcs\\[1pt]
     Combines via ReZero gates with raw token embeddings, coordinates, and driver-input slews};
  \draw[nlflow] (substrip.south) -- (fuse.north);

  \node[stackbox] (tx) at ($(fuse.center)+(0,-1.65)$)
    {\textbf{Netlist transformer}\\[1.5pt]
     8 layers, 8 heads, $d_{\mathrm{model}} = 1024$, FFN $4d$\\[1pt]
     Rotary position embeddings (RoPE) + same-group attention biases (Table~\ref{tab:token-kinds})};
  \draw[nlflow] (fuse.south) -- node[midway, right=3pt, font=\tiny, text=nilesNetlist!90!black]{base embeddings} (tx.north);
  \begin{scope}[on background layer]
    \node[draw=nilesNetlist!90, dashed, rounded corners=3pt,
          fit=(fuse)(tx), inner sep=5pt] (nlgrp) {};
  \end{scope}
  \node[grouplabel] (nllbl)
    at ($(nlgrp.south west)+(2pt,-2pt)$) {\textbf{\texttt{netlist2vec}}};

  \coordinate (headtop) at ($(nllbl.south)+(0,-0.55cm)$);
  \coordinate (headrow) at ($(headtop)+(0,-5pt)$);
  \coordinate (txfork) at ($(tx.south |- nlgrp.south)!0.5!(tx.south |- headtop)$);
  \draw[nlflow, -] (tx.south) -- (txfork);
  \node[physbox, headcard, anchor=north] (habs) at (-5.08, 0 |- headrow)
    {\textbf{Absolute physical targets}\\[1pt]
     Arrival, slew, power, leakage, area};
  \node[physbox, headcard, anchor=north] (hdel) at (0, 0 |- headrow)
    {\textbf{Counterfactual changes}\\[1pt]
     Under cell, RC, or slew perturbations};
  \node[neutralbox, headcard, anchor=north] (hself) at (5.08, 0 |- headrow)
    {\textbf{Structural \& cell recovery}\\[1pt]
     Masked tokens, RC values, cell choice};
  \draw[nlflow] (txfork) -| (habs.north);
  \draw[nlflow] (txfork) -- (hdel.north);
  \draw[nlflow] (txfork) -| (hself.north);
  \begin{scope}[on background layer]
    \node[draw=nilesNeutral!65, dashed, rounded corners=3pt,
          fit=(habs)(hdel)(hself), inner sep=5pt] (headgrp) {};
  \end{scope}
  \node[grouplabel, font=\tiny\bfseries, text=nilesNeutral!90!black]
    at ($(headgrp.south west)+(2pt,-2pt)$) {Prediction heads \& training losses};
  \end{tikzpicture}
  \caption{The \texttt{netlist2vec} architecture. \texttt{cell2vec} encodes the variant and structural sequences of the driver (\texttt{ADDH}) and of the sinks (\texttt{NAND3}, \texttt{XNOR}) (top left, shown with masked axes during generation), and \texttt{net2vec} encodes the routed RC tree (top right). Cell-pin tokens are initialized with contextual \texttt{cell2vec} states. The paired falling and rising cell-arc tokens receive pooled cell-arc states, and the net-arc tokens receive the driver-to-sink states ($\mathbf n_2, \mathbf n_1$). Zero-initialized ReZero gates combine these states with raw token embeddings, coordinates, and driver-input slews. Heads on the netlist transformer predict physical targets and counterfactual changes and recover masked tokens and cell choices.}
 \label{fig:nst-router}
\end{figure}

\paragraph{End-to-end model composition.}
For a given circuit subgraph, \texttt{netlist2vec} composes the states computed by \texttt{cell2vec} and \texttt{net2vec} at the matching tokens of the subgraph sequence (Figure~\ref{fig:nst-router}). The cell-pin tokens of the subgraph are initialized with the contextual pin states of \texttt{cell2vec}. The falling and rising \texttt{cell2vec} arc states of each directed pin pair are fused into the cell-arc tokens, and the \texttt{net2vec} driver-to-sink states are fused into the net-arc tokens. Driver-input slews supplied to the subgraph, together with structural coordinates such as instance, net, and endpoint links, provide the remaining circuit context. Driver-input arrivals are not model inputs: they are added analytically to the predicted stage delays to give the arrivals at the sink pins. The three encoders are trained together (Eq.~\eqref{eq:joint-loss} and Section~\ref{training-the-niles-model-family}).

\paragraph{Physical and counterfactual predictions.}
The reported model uses one prediction head per physical quantity. Driver power is predicted at the driver, and leakage and area at the driver and the sinks. Each training example pairs an optimized baseline stage with perturbed copies of it, and each training step uses up to eight of them (Section~\ref{sec:sizing-data}). The same head is applied to the baseline and to each copy, and the loss supervises both the predicted values and their changes from the baseline (Eq.~\eqref{eq:abs-delta}). All physical quantities are trained with SmoothL1, a robust regression loss, on normalized targets and only where a valid target exists. The change losses are applied only to copies that differ from the baseline, and the timing change losses only to arcs that still correspond to an arc of the baseline after a cell swap.

\paragraph{Stage timing.}
A dedicated stage-timing head enumerates every driver-input $\rightarrow$ cell-arc $\rightarrow$ driver-output $\rightarrow$ net-arc $\rightarrow$ sink path. It reads the five corresponding token states together with the driver-input slew, timing sense, and transition direction, then predicts the stage delay and sink slew of each path. A smooth maximum combines the path predictions into the arrival and slew at each sink, which are trained against timing-analysis results. For arrival,
\begin{equation}
\hat a_{n,e}=\sum_{p\in\mathcal P(n,e)} w_p\,\hat a_p,\qquad w_p=\frac{\exp(\hat a_p/T)}{\sum_{q\in\mathcal P(n,e)}\exp(\hat a_q/T)},
\label{eq:stage-smooth-max}
\end{equation}
where $\mathcal P(n,e)$ is the set of candidate paths that reach sink pin $n$ with edge $e$, $\hat a_p$ is the predicted arrival through path $p$, and the smoothing parameter is $T=0.1$\,ps, so the combination stays differentiable and approaches the worst-path arrival of static timing analysis. Section~\ref{netlist2vec-modeling} evaluates this stage-timing head on held-out stages. With this head, the model is trained directly on stage delay, stage slew, pin arrival, pin slew, and their changes from the baseline. Auxiliary driver-output and worst-case timing losses help training but are not used to select the final model.

\paragraph{Structural and sizing-related losses.}
Structural heads recover masked token identity and topology. To predict a cell choice from circuit context, the model masks the target instance and compares the average \texttt{netlist2vec} state with the average \texttt{cell2vec} state of every legal cell. Three additional losses are computed directly from the predicted physical quantities of the baseline and up to eight perturbed copies. They train the model to rank the copies by a fixed leakage-plus-power cost, classify whether arrival and slew limits are met, and predict the change in physical energy from the baseline. The limits and objective weights chosen for a particular sizing run are not part of these losses. They are applied at sizing time through the physical energy defined in Section~\ref{sec:guidance}.

\paragraph{Joint refinement.}
When the three models are optimized together, each model is still trained on its own batches, and the total loss is
\begin{equation}
\mathcal L=
 w_{\mathrm{NL}}\mathcal L_{\mathrm{netlist2vec}}
 +w_{\mathrm N}\mathcal L_{\mathrm{net2vec}}
 +w_{\mathrm C}\mathcal L_{\mathrm{cell2vec}}.
\label{eq:joint-loss}
\end{equation}
\texttt{cell2vec} and \texttt{net2vec} use smaller learning rates than \texttt{netlist2vec} during the final stage of training. At inference, differentiable guidance (Section~\ref{sec:guidance}) can temporarily represent each cell by a probability distribution over its legal variants without requiring an additional training loss.

\begin{table}[htbp]
\centering
\scriptsize
\setlength{\tabcolsep}{3pt}
  \renewcommand{\arraystretch}{1.15}
\begin{tabularx}{\textwidth}{@{}l X X X@{}}
\toprule
\textbf{Model} & \textbf{Heads} & \textbf{Losses} & \textbf{Passed downstream} \\
\midrule
\texttt{cell2vec} & retrieval; characterization; structural recovery; variant generation and ranking; falling/rising cell-arc states & exact and compatible-class retrieval, physical reconstruction, Gaussian NLL, hidden-axis prediction, cell-arc state quality & contextual pin states; falling/rising cell-arc states \\
\texttt{net2vec} & RC masked-token prediction; transfer and driving-point moments; load sensitivity; structure; uncertainty & cross-entropy, numerical regression, sensitivity matching, Gaussian NLL & 
differentiable \texttt{net2vec} encoder and driver-to-sink states\\
\texttt{netlist2vec} & masked cell-choice prediction; stage and pin timing; power, leakage, and area; structure & cross-entropy, robust physical regression, change losses, ranking, feasibility, energy-change regression & contextual subgraph states and physical predictions for sizing \\
\bottomrule
\end{tabularx}
\caption{Prediction heads, training losses, and downstream outputs of the three NILESformer encoders.}
\label{tab:model-heads-losses}
\end{table}

\subsection{Training the Model Family}\label{training-the-niles-model-family}
\paragraph{Bottom-up pretraining and selective transfer.}
The models are trained bottom-up, in the order of the compositional hierarchy introduced in Figure~\ref{fig:niles-overview}c. The expression, cell-structure, variant, and characterization models initialize \texttt{cell2vec}, and training on RC trees initializes \texttt{net2vec}. The trained \texttt{cell2vec} and \texttt{net2vec} models then initialize the corresponding components inside \texttt{netlist2vec}. The weights of the token encoders, transformers, and pooling modules are transferred to the next model. A prediction head is retained only when the downstream model predicts the same target. Otherwise, the downstream head is initialized separately.

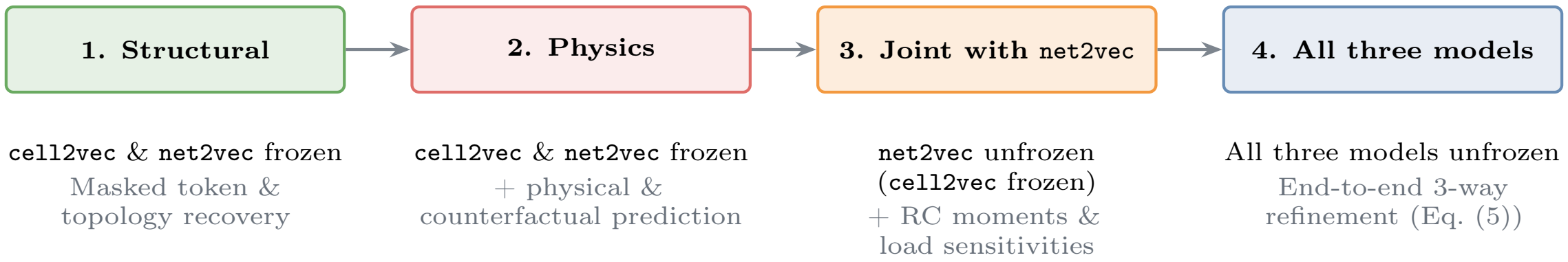
\begin{figure}[htbp]
  \centering
  \begin{tikzpicture}[
    x=1cm,y=1cm,
    every node/.style={font=\scriptsize},
    stagebox/.style={minimum width=3.25cm, minimum height=0.82cm, align=center, thick},
    subnote/.style={font=\scriptsize, align=center, text width=3.35cm, anchor=north}
  ]
  \node[nlbox, stagebox]   (s1) at (-5.85, 0) {\textbf{1. Structural}};
  \node[physbox, stagebox] (s2) at (-1.95, 0) {\textbf{2. Physics}};
  \node[netbox, stagebox]  (s3) at ( 1.95, 0) {\textbf{3. Joint with \texttt{net2vec}}};
  \node[cellbox, stagebox] (s4) at ( 5.85, 0) {\textbf{4. All three models}};

  \draw[flow] (s1.east) -- (s2.west);
  \draw[flow] (s2.east) -- (s3.west);
  \draw[flow] (s3.east) -- (s4.west);

  \node[subnote] at ($(s1.south)+(0,-3.5mm)$)
    {\texttt{cell2vec} \& \texttt{net2vec} frozen\\[1.5pt]
     {\color{nilesNeutral!95!black}Masked token \& topology recovery}};
  \node[subnote] at ($(s2.south)+(0,-3.5mm)$)
    {\texttt{cell2vec} \& \texttt{net2vec} frozen\\[1.5pt]
     {\color{nilesNeutral!95!black}+ physical \& \mbox{counterfactual} prediction}};
  \node[subnote] at ($(s3.south)+(0,-3.5mm)$)
    {\texttt{net2vec} unfrozen (\texttt{cell2vec} frozen)\\[1.5pt]
     {\color{nilesNeutral!95!black}+ RC moments \& load sensitivities}};
  \node[subnote] at ($(s4.south)+(0,-3.5mm)$)
    {All three models unfrozen\\[1.5pt]
     {\color{nilesNeutral!95!black}End-to-end 3-way \mbox{refinement} (Eq.~\eqref{eq:joint-loss})}};
  \end{tikzpicture}
  \caption{The four-stage \texttt{netlist2vec} training curriculum. Stages~1 and~2 stabilize subgraph structural recovery and then physical and counterfactual prediction while keeping the pretrained \texttt{cell2vec} and \texttt{net2vec} encoders frozen. Stage~3 unfreezes \texttt{net2vec} and trains it with its interconnect moment and sensitivity losses, and Stage~4 unfreezes both \texttt{cell2vec} and \texttt{net2vec} for end-to-end refinement of all three models under Eq.~\eqref{eq:joint-loss}.}
  \label{fig:four-stage-netlist2vec-curriculum}
\end{figure}

\paragraph{Curriculum training.}
The training of \texttt{cell2vec} alternates between fully specified passes and passes with one or more variant axes hidden. \texttt{netlist2vec} is trained with the four-stage curriculum in Figure~\ref{fig:four-stage-netlist2vec-curriculum}: structural recovery while \texttt{cell2vec} and \texttt{net2vec} are fixed, physical prediction with those two models still fixed, joint training with \texttt{net2vec}, and finally joint training of all three models. In the final reported model, both \texttt{cell2vec} and \texttt{net2vec} receive gradients from the composed \texttt{netlist2vec} predictions as well as from their own training tasks.

\paragraph{Loss balancing and model selection.}
Ordinary point-estimate losses use homoscedastic uncertainty weighting~\cite{kendall2018multi} to balance tasks with different scales and noise levels. Gaussian-NLL objectives, physical constraints, regularizers, and the harder hidden-axis objectives retain fixed weights so they cannot be suppressed by adaptive weighting. Checkpoints are scored with a separate fixed-weight objective. The \texttt{netlist2vec} accuracy in Section~\ref{training-and-prediction-results} is that of the final epoch, and the sizing experiments of Section~\ref{generative-subgraph-sizing} use the average of the last three saved checkpoints.

\paragraph{New libraries and technology nodes.}
\texttt{cell2vec} is trained on one library: its Liberty data and cell variants belong to that library, so \texttt{cell2vec} must be retrained for a new library or technology node. \texttt{net2vec} and \texttt{netlist2vec} can be reused as initialization, and the three models are then trained together again, because the \texttt{cell2vec} states that \texttt{netlist2vec} composes have changed.

\section{Generative and Differentiable Cell Sizing}\label{generative-and-differentiable-cell-sizing}
Cell sizing is the first application of the NILES language and of NILESformer. This section combines the legal-variant prior and the differentiable physical predictor from Section~\ref{niles-model-architecture-and-training} into the complete sizing method. We first state the sizing problem (Section~\ref{sec:sizing-problem}) and describe the data used to train the prior and the predictor (Section~\ref{sec:sizing-data}). We then show how the method generates legal cells by unmasking their variant tokens one at a time (Section~\ref{sec:unmasking}) and how it guides each choice with the predicted timing, power, leakage, and area (Section~\ref{sec:guidance}). Finally, we describe how the commercial timer checks the selected cells (Section~\ref{sec:signoff-loop}) and how the method extends from single stages to larger circuit regions (Section~\ref{sec:sizing-scaling}). Section~\ref{generative-subgraph-sizing} evaluates this method on single stages, and Section~\ref{sec:pnr-verification} tests it inside a commercial place-and-route tool.

\subsection{Problem Formulation}\label{sec:sizing-problem}
\paragraph{Legal sizing state and circuit context.}
Consider a circuit subgraph $G$ with $M$ cells selected for sizing. The state is $\mathbf x=\{x_i\}_{i=1}^{M}$ with $x_i\in\mathcal V_i$, where $\mathcal V_i$ is the legal variant bank of cell $i$, that is, the set of its legal variants. Each $x_i$ selects one characterized library cell. The function token of cell $i$ (for example, \nilestok{ADDH}) identifies its logic function and stays fixed during sizing. Only the remaining variant tokens, such as drive strength, threshold type, and cell form, are chosen, and together they must name a cell that exists in the library rather than an arbitrary combination of axis values. The surrounding circuit context also stays fixed: topology, routed RC, neighboring cells, input and boundary slews, and operating corner. Each partial assignment must remain consistent with at least one legal library cell, $\mathcal V_i(\mathbf z_i)\neq\varnothing$, where $\mathbf z_i$ denotes the axes already fixed for cell $i$ and $\mathcal V_i(\mathbf z_i)$ the legal cells consistent with them. This ensures that every completed assignment maps to a valid Liberty entry.

\paragraph{Feasibility and optimization objective.}
In general, any subset of the circuit metrics (arrival, slew, dynamic power, leakage, and area) can be treated as constraints. The constraints are enforced through barrier or hinge penalties in a scalar physical energy, which is defined in Section~\ref{sec:guidance}, and the remaining metrics are minimized in the objective. In this work we consider the timing-closure problem evaluated in Section~\ref{generative-subgraph-sizing} and define feasibility through per-transition arrival and slew limits at every sink,
\begin{equation}
\hat a_{n,e}(\mathbf x,G)\le a^\star_{n,e},\qquad
\hat s_{n,e}(\mathbf x,G)\le s^\star_{n,e},
\label{eq:sizing-constraints}
\end{equation}
and minimize a normalized weighted combination of dynamic power, leakage, and area among assignments that satisfy Eq.~\eqref{eq:sizing-constraints}. The learned prior $p_\theta(\mathbf x\mid G)$ captures which legal implementations are plausible in the circuit context, while the chosen constraint limits and objective weights $\mathbf c$ enter separately through the physical energy function of Section~\ref{sec:guidance}.

\subsection{Training from Optimized Designs and Perturbations}\label{sec:sizing-data}
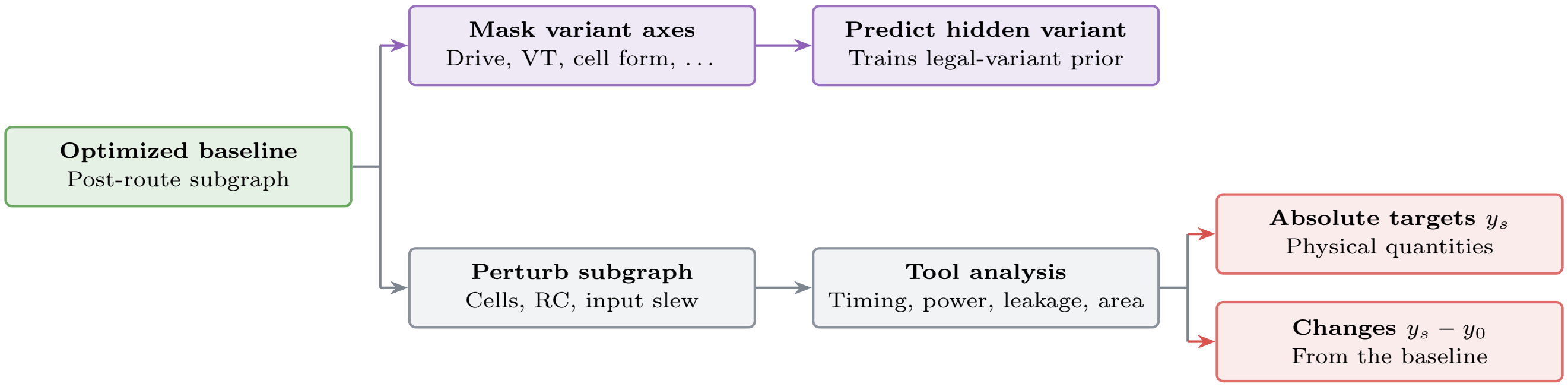
\begin{figure}[htbp]
  \centering
  \begin{tikzpicture}[
    x=1cm,y=1cm,
    every node/.style={font=\scriptsize},
    figbox/.style={minimum width=3.85cm, minimum height=0.88cm, align=center}
  ]
  \node[nlbox, figbox] (base) at (-6.75, 0)
    {\textbf{Optimized baseline}\\[1pt]
     Post-route subgraph};

  \draw[flow, -] (base.east) -- (-4.50, 0);
  \draw[flow, -] (-4.50, 1.35) -- (-4.50, -1.35);

  \node[varbox, figbox] (mask) at (-2.25, 1.35)
    {\textbf{Mask variant axes}\\[1pt]
     Drive, VT, cell form, \ldots};
  \node[neutralbox, figbox] (pert) at (-2.25, -1.35)
    {\textbf{Perturb subgraph}\\[1pt]
     Cells, RC, input slew};
  \draw[flow, draw=nilesVariant] (-4.50, 1.35) -- (mask.west);
  \draw[flow]                   (-4.50, -1.35) -- (pert.west);

  \node[varbox, figbox] (prior) at (2.25, 1.35)
    {\textbf{Predict hidden variant}\\[1pt]
     Trains legal-variant prior};
  \node[neutralbox, figbox] (signoff) at (2.25, -1.35)
    {\textbf{Tool analysis}\\[1pt]
     Timing, power, leakage, area};
  \draw[flow, draw=nilesVariant] (mask.east) -- (prior.west);
  \draw[flow]                   (pert.east) -- (signoff.west);

  \draw[flow, -] (signoff.east) -- (4.50, -1.35);
  \draw[flow, -] (4.50, -0.75) -- (4.50, -1.95);

  \node[physbox, figbox] (abs) at (6.75, -0.75)
    {\textbf{Absolute targets $y_s$}\\[1pt]
     Physical quantities};
  \node[physbox, figbox] (del) at (6.75, -1.95)
    {\textbf{Changes $y_s - y_0$}\\[1pt]
     From the baseline};
  \draw[guidance, solid] (4.50, -0.75) -- (abs.west);
  \draw[guidance, solid] (4.50, -1.95) -- (del.west);
  \end{tikzpicture}
  \caption{Dual supervision from optimized designs and controlled perturbations. The legal-variant prior is trained by masking variant axes on the optimized post-route baseline (top). The physical predictor is trained on perturbed subgraphs reanalyzed with the commercial tool, which supplies absolute targets $y_s$ and changes from the baseline $y_s - y_0$ (bottom).}
  \label{fig:learning-from-perturbations}
\end{figure}

\paragraph{Optimized baselines and controlled perturbations.}
Each training example begins with one optimized post-route stage, which serves as the baseline (Figure~\ref{fig:learning-from-perturbations}). The baseline is then perturbed in 64 controlled ways and reanalyzed with a commercial place-and-route tool. From the baseline, the model learns which cell choices are plausible in context, and from the perturbations it learns how the physical quantities respond. The perturbations are driver and sink swaps, RC scaling, and input or boundary slew changes, applied individually or in combination (Table~\ref{tab:scenario-families}). Each training step uses the baseline together with up to eight sampled perturbations (Section~\ref{netlist2vec-learning-circuit-subgraphs}).

\begin{table}[htbp]
\centering\footnotesize

\renewcommand{\arraystretch}{1.15}
\begin{tabularx}{\textwidth}{@{}l X@{}}
\toprule
\textbf{Perturbation} & \textbf{What the model learns} \\
\midrule
driver replaced by another legal variant & how the driver's own delay, slew, power, leakage, and area change, and how its drive affects the net and the sinks \\
a sink replaced by another legal variant & how a sink's input capacitance changes the load on the driver \\
RC values scaled & how interconnect parasitics change delay, slew, and switching power \\
input or boundary slew changed & how the operating point changes the downstream quantities \\
combinations of the above & how effects combine \\
\bottomrule
\end{tabularx}
\caption{Perturbation types in a training example and what the model learns from each.}
  \label{tab:scenario-families}
\end{table}

\paragraph{Absolute and finite-difference supervision.}
For each physical quantity $y$, one loss supervises its absolute value and a second supervises its change from the optimized baseline,
\begin{equation}
\mathcal L_{\mathrm{abs}}=\rho(\hat y_s-y_s),\qquad
\mathcal L_{\Delta}=\rho\!\left[(\hat y_s-\hat y_0)-(y_s-y_0)\right],
\label{eq:abs-delta}
\end{equation}
where $0$ denotes the baseline, $s$ one perturbed stage, and $\rho$ a robust regression loss. The same prediction head is applied to both stages. After a cell swap, the per-arc differences from the baseline are computed with the recorded arc correspondence, and unmatched arcs are excluded. With $S$ perturbed stages, the change loss requires $S$ differences from the baseline rather than all $O(S^2)$ pairs. All perturbations of one stage remain in the same data split.

\subsection{Legal-Variant Generation by Iterative Unmasking}\label{sec:unmasking}
\paragraph{Mask the decisions, preserve the context.}
Training hides variant axes such as drive strength, threshold type, and cell form while retaining function, topology, routed RC, fixed neighbors, slews, and operating context. An axis selected for hiding is usually replaced by \nilestok{MASK}. It is occasionally replaced by a different legal value so the model learns to correct an incorrect choice, and sometimes left visible so the model also learns to confirm a valid one.

\paragraph{Iterative legal completion.}
At inference, the model predicts values for the still-hidden axes and discards any value that is incompatible with the choices already made. It commits the most confident remaining value, restricts the characterization bank to cells compatible with the committed axes, and reruns \texttt{netlist2vec} on the updated subgraph before selecting the next axis. The procedure resolves the variant axes one at a time until the variant tokens of every selected instance identify a legal library cell (Table~\ref{tab:unmasking-steps}). This procedure can be viewed as the reverse process of an absorbing-state discrete diffusion model, in which each \nilestok{MASK} token is replaced by a valid axis value~\cite{chang2022maskgit,austin2021d3pm}.

\begin{table}[htbp]
  \centering\footnotesize
  \renewcommand{\arraystretch}{1.15}
  \setlength{\tabcolsep}{4pt}
  \begin{tabularx}{0.88\textwidth}{@{}c X c c c c@{}}
  \toprule
  \textbf{Step} & \textbf{State} & \textbf{Function} & \textbf{Drive} & \textbf{VT} & \textbf{Form} \\
  \midrule
  0 & unresolved & \nilestok{ADDH} & \nilestok{MASK} & \nilestok{MASK} & \nilestok{F2} \\
  1 & drive committed & \nilestok{ADDH} & \nilestok{D2} & \nilestok{MASK} & \nilestok{F2} \\
  2 & fully resolved & \nilestok{ADDH} & \nilestok{D2} & \nilestok{LVT} & \nilestok{F2} \\
  \bottomrule
  \end{tabularx}
  \caption{Iterative completion of the ADDH driver. The function and
        cell form are fixed in this example. Generation resolves only drive
        strength and threshold type. After each decision, the retrieval of
        Section~\ref{cell2vec-learning-library-cells} narrows to the remaining
        compatible cells, and \texttt{netlist2vec} reevaluates the updated
        subgraph.}
  \label{tab:unmasking-steps}
\end{table}

A partially specified cell has no unique physical behavior. The prior can score plausible completions while some axes remain hidden, but timing, power, leakage, and area losses are applied only after the axes identify a complete legal variant.

\subsection{Physics-Guided Search}\label{sec:guidance}
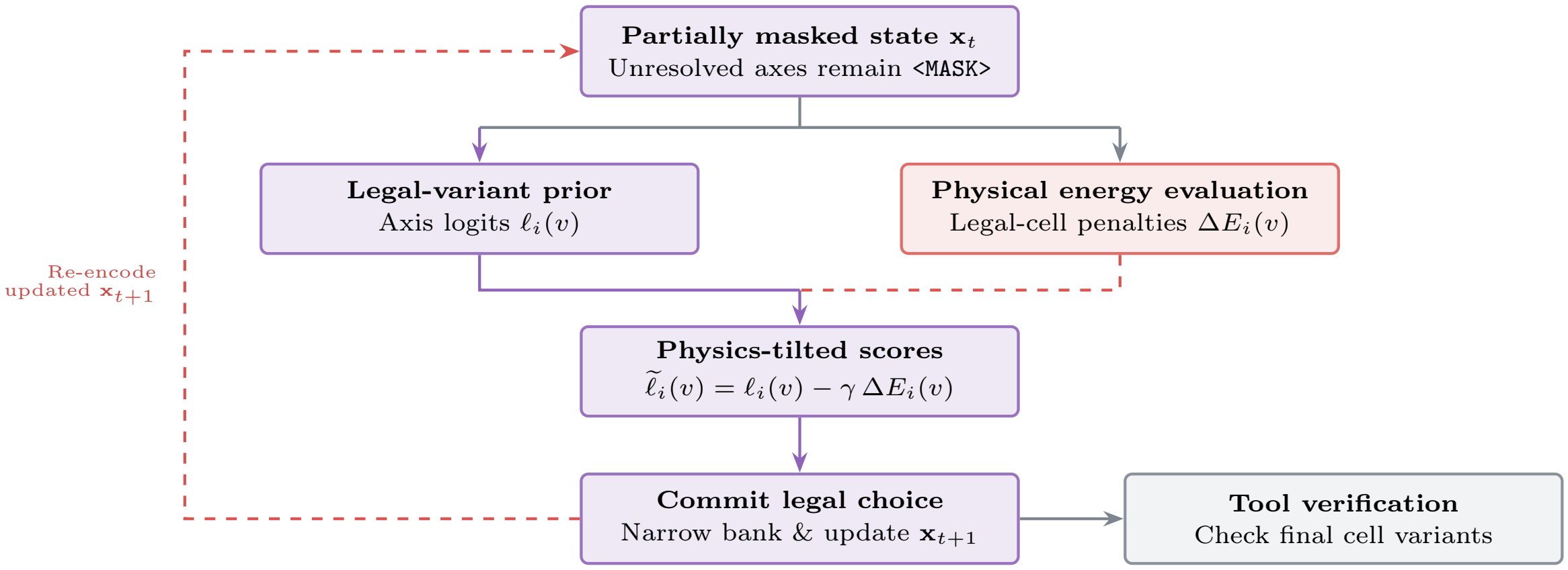
\begin{figure}[htbp]
  \centering
  \begin{tikzpicture}[
    x=1cm,y=1cm,
    every node/.style={font=\scriptsize},
    stepbox/.style={minimum width=4.30cm, minimum height=0.88cm, align=center}
  ]
  \node[varbox, stepbox] (xt) at (0, 2.55)
    {\textbf{Partially masked state $\mathbf x_t$}\\[1pt]
     Unresolved axes remain \nilestok{MASK}};

  \coordinate (tfork) at (0, 1.80);
  \draw[flow, -] (xt.south) -- (tfork);
  \draw[flow, -] (-3.15, 1.80) -- (3.15, 1.80);

  \node[varbox, stepbox] (prior) at (-3.15, 1.00)
    {\textbf{Legal-variant prior}\\[1pt]
     Axis logits $\ell_i(v)$};
  \node[physbox, stepbox] (pred) at (3.15, 1.00)
    {\textbf{Physical energy evaluation}\\[1pt]
     Legal-cell penalties $\Delta E_i(v)$};
  \draw[flow, draw=nilesVariant] (-3.15, 1.80) -- (prior.north);
  \draw[flow]                   ( 3.15, 1.80) -- (pred.north);

  \coordinate (tjoin) at (0, 0.20);
  \draw[flow, draw=nilesVariant, -] (prior.south) |- (tjoin);
  \draw[guidance, -]                (pred.south)  |- (tjoin);

  \node[varbox, stepbox] (guided) at (0, -0.60)
    {\textbf{Physics-tilted scores}\\[1pt]
     $\widetilde\ell_i(v) = \ell_i(v) - \gamma\,\Delta E_i(v)$};
  \draw[flow, draw=nilesVariant] (tjoin) -- (guided.north);

  \node[varbox, stepbox] (commit) at (0, -2.05)
    {\textbf{Commit legal choice}\\[1pt]
     Narrow bank \& update $\mathbf x_{t+1}$};
  \draw[flow, draw=nilesVariant] (guided.south) -- (commit.north);

  \node[neutralbox, stepbox] (verify) at (5.35, -2.05)
    {\textbf{Tool verification}\\[1pt]
     Check final cell variants};
  \draw[flow] (commit.east) -- (verify.west);

  \draw[guidance]
    (commit.west) -- (-6.05, -2.05)
    -- node[midway, left=1.5mm, font=\tiny, align=right, text=nilesPhysics!90!black]
       {Re-encode\\[-1pt]updated $\mathbf x_{t+1}$}
    (-6.05, 2.55) -- (xt.west);
  \end{tikzpicture}
  \caption{Physics-guided generation at step $t$. From the partially masked state $\mathbf x_t$, NILESformer combines the legal-variant prior logit $\ell_i(v)$ of each candidate axis value with an energy penalty $\Delta E_i(v)$ computed from the legal cells that have that value (Eq.~\eqref{eq:intro-tilt}) to tilt the selection of the axis value. The subgraph is re-encoded after each committed choice until all axes are resolved, and the commercial tool checks the final cells.}
  \label{fig:guided-generation-loop}
\end{figure}

\paragraph{Energy-tilted generation.}
The prior favors cell variants that resemble choices found in optimized designs, but plausibility alone does not enforce the timing limits or the desired power--area trade-off. NILESformer therefore guides generation with an energy function that assigns a large cost to timing and slew violations and, among feasible variants, favors lower dynamic power, leakage, and area. For limits and objective weights $\mathbf c$, the guided distribution is
\begin{equation}
\pi(\mathbf x\mid G,\mathbf c)\propto
p_\theta(\mathbf x\mid G)\exp[-\gamma E(\mathbf x;G,\mathbf c)],
\label{eq:intro-tilted}
\end{equation}
where $\gamma$ sets the guidance strength. The energy combines the constraint penalty $H$ with the normalized physical objective $J$,
\begin{equation}
E(\mathbf x;G,\mathbf c)=H(\mathbf x;G,\mathbf c)+J(\mathbf x;G,\mathbf c),
\label{eq:intro-energy}
\end{equation}
where
\begin{equation*}
\begin{aligned}
H &= w_a\!\sum_{n,e}\!\left[\frac{\operatorname{ReLU}(\hat a_{n,e}-a^\star_{n,e})}{\sigma_a}\right]^2
     + w_s\!\sum_{n,e}\!\left[\frac{\operatorname{ReLU}(\hat s_{n,e}-s^\star_{n,e})}{\sigma_s}\right]^2, \\
J &= \lambda_P\bar P + \lambda_{Lk}\overline{Lk} + \lambda_A\bar A.
\end{aligned}
\end{equation*}
Here $\bar P$, $\overline{Lk}$, and $\bar A$ are predicted dynamic power, leakage, and area normalized by their values in the starting assignment. Each violation is divided by its own limit ($\sigma_a=a^\star_{n,e}$ and $\sigma_s=s^\star_{n,e}$), so $H$ is dimensionless. Section~\ref{generative-subgraph-sizing} evaluates this energy, and Figure~\ref{fig:guided-generation-loop} shows one guided step.

\paragraph{Legal-cell guidance and block-coordinate search.}
The guidance for each axis value is computed from the predicted energies of real library cells. With $\mathbf z_i$ and $\mathcal V_i(\mathbf z_i)$ as defined in Section~\ref{sec:sizing-problem}, let $\mathcal V_i(v\mid\mathbf z_i)$ be the subset of $\mathcal V_i(\mathbf z_i)$ whose cells also have candidate value $v$. For example, with threshold type and cell form fixed and drive strength hidden, each drive value is scored by the lowest predicted energy among the compatible cells that have that value. One GPU batch evaluates the complete bank, and the axis score is
\begin{equation}
\begin{aligned}
\Delta E_i(v)&=
\min_{j\in\mathcal V_i(v\mid\mathbf z_i)}E(\mathbf x_{i=j};G,\mathbf c)
-\min_{j\in\mathcal V_i(\mathbf z_i)}E(\mathbf x_{i=j};G,\mathbf c),\\
\widetilde\ell_i(v)&=\ell_i(v)-\gamma\Delta E_i(v).
\end{aligned}
\label{eq:intro-tilt}
\end{equation}
The best compatible value has no additional energy penalty, while the others are penalized according to their excess energy. The procedure below gives the complete search and acceptance order, and Table~\ref{tab:guided-step-example} illustrates the tilt on one cell.

\begin{tcolorbox}[colback=white,colframe=black!40,boxrule=0.4pt,arc=1pt,
  left=4pt,right=4pt,top=3pt,bottom=3pt,
  title={\small Guided block-coordinate sizing of one stage},
  coltitle=black,colbacktitle=black!6]
\small
\textbf{Input:} a circuit subgraph, its legal variant banks, the starting assignment, physical energy $E$, prior $p_\theta$, guidance schedule $\gamma(t)$, top-$k$, and maximum rounds $R$.
\begin{enumerate}[leftmargin=*,itemsep=1pt,topsep=2pt]
\item Record the starting assignment's feasibility, total timing/slew violation, and physical objective.
\item For each round, visit the driver and then the sinks from worst to best timing margin.
  \begin{enumerate}[leftmargin=*,itemsep=1pt,topsep=1pt]
  \item For the selected cell, evaluate all legal variants together in one GPU batch while leaving the other cells unchanged.
  \item Resolve the hidden axes using the prior score and the energy penalty of Eq.~\eqref{eq:intro-tilt}, always keeping at least one compatible library cell.
  \item Reevaluate the top-$k$ completed variants with NILESformer. Prefer a feasible variant. Otherwise, choose the smallest timing/slew violation, then the lowest physical objective.
  \item Accept the new cell only when it ranks above the current cell in this ordering.
  \end{enumerate}
\item Stop when a full round changes no cell, and return the best assignment found.
\end{enumerate}
Conditioned sizing follows the same procedure with $\gamma=0$, so its choices come from the learned prior without physical guidance.
\end{tcolorbox}

\begin{table}[htbp]
  \centering\footnotesize
  \renewcommand{\arraystretch}{1.15}
  \setlength{\tabcolsep}{3.6pt}
  \begin{tabularx}{\textwidth}{@{}X r r r r r r@{}}
  \toprule
  \textbf{Candidate} & $\hat a$ (ps) & $\widehat{Lk}$ (nW) & $\hat A$ ($\mu$m$^2$) & $E$ & prior $\ell$ & guided $\ell-\gamma E$ \\
  \midrule
  \nilestok{D1}\,\nilestok{SVT} & 290 & 5 & 1.0 & 16.25 & $-1.8$ & $-34.3$ \\
  \nilestok{D1}\,\nilestok{LVT} & 265 & 20 & 1.0 & 2.65 & $\mathbf{-0.5}$ & $-5.8$ \\
  \nilestok{D2}\,\nilestok{SVT} & 255 & 9 & 1.3 & 0.60 & $-1.6$ & $-2.8$ \\
  \nilestok{D2}\,\nilestok{LVT} & 238 & 36 & 1.3 & 0.62 & $-1.0$ & $\mathbf{-2.2}$ \\
  \nilestok{D4}\,\nilestok{SVT} & 236 & 17 & 2.0 & $\mathbf{0.57}$ & $-2.4$ & $-3.5$ \\
  \nilestok{D4}\,\nilestok{LVT} & 224 & 68 & 2.0 & 1.08 & $-3.0$ & $-5.2$ \\
  \bottomrule
  \end{tabularx}
  \caption{One guided decision for the ADDH driver with drive and threshold type still open (illustrative values). The arrival limit is $a^\star=250$\,ps and $E=(\operatorname{ReLU}(\hat a-a^\star)/10\,\mathrm{ps})^2+0.01\,\widehat{Lk}+0.2\,\hat A$, with leakage in nW, area in $\mu\mathrm{m}^2$, and guidance strength $\gamma=2$. This reduced example shows arrival, leakage, and area only, whereas the experiments also include slew and dynamic power. For clarity, the table scores complete drive-and-threshold candidates, although the method applies the same tilt to one axis at a time through the energy difference of Eq.~\eqref{eq:intro-tilt}. Larger scores are preferred. The prior favors \nilestok{D1}\,\nilestok{LVT}, the energy favors \nilestok{D4}\,\nilestok{SVT}, and their combination selects \nilestok{D2}\,\nilestok{LVT}.}
  \label{tab:guided-step-example}
\end{table}

\paragraph{Differentiable guidance for larger subgraphs.}
Evaluating every legal variant of every cell becomes expensive for a larger subgraph containing many cells and nets. Instead of choosing one variant immediately, the method can temporarily represent cell $i$ as a probability distribution $p_{ij}$ over its legal variants $j$. If $\mathbf E_j$ is the \texttt{cell2vec} embedding of variant $j$, the weighted representation passed through \texttt{netlist2vec} is $\tilde{\mathbf e}_i=\sum_j p_{ij}\mathbf E_j$. Because this representation is differentiable, one backward pass gives the gradient of the physical energy with respect to the variant logits of every cell,
\begin{equation}
\tilde{\mathbf e}_i=\sum_j p_{ij}\mathbf E_j,
\qquad
\tilde{\boldsymbol\ell}_i=\boldsymbol\ell_i-\gamma\frac{\partial E}{\partial\boldsymbol\ell_i}.
\label{eq:gradient-guidance}
\end{equation}
The mixture is exact at every real assignment: when $\mathbf p_i$ is one-hot, the weighted representation is identical to the input of that variant. The simplest use of Eq.~\eqref{eq:gradient-guidance} is to take one gradient step on the logits and assign each cell its most likely variant. This works poorly (Section~\ref{generative-subgraph-sizing}), because the gradient predicts whether a move lowers or raises the energy far better than it ranks the best moves. Differentiable guidance therefore uses the gradient only to select candidates, and model evaluations choose among them. A model evaluation is one forward pass of \texttt{netlist2vec} that scores a complete set of cell choices. At the current assignment $\mathbf a$, with one-hot encoding $\mathbf 1_{\mathbf a}$, the gradient of the energy with respect to the mixture weights estimates the energy change of every single-cell move, and the prior enters as a separate term,
\begin{equation}
\Delta_{ij}=\Big(\frac{\partial E}{\partial p_{ij}}-\frac{\partial E}{\partial p_{i a_i}}\Big)\Big|_{\mathbf p=\mathbf 1_{\mathbf a}},
\qquad
s_{ij}=\log p_{\theta,ij}-\gamma\,\Delta_{ij}.
\label{eq:fo-proposal}
\end{equation}
The prior keeps candidates on plausible library choices, and $\Delta$ steers them toward lower energy. Because the two terms stay separate, a low-prior variant with a large reduction in energy can still be proposed, whereas the prior-weighted logit gradient of Eq.~\eqref{eq:gradient-guidance} suppresses it. In each round, NILESformer uses the scores $s_{ij}$ to select a short list of $K$ candidates: the best variant for each cell (at several guidance strengths $\gamma$), the best combinations of variants across cells, and the best single-cell changes. NILESformer then evaluates these candidates together with the current cell choices and ranks them in the same order as physics-guided generation. Candidates that meet the timing and slew limits come first, then those with the smallest violations, and then those with the lowest power, leakage, and area. If the best candidate ranks above the current cells, the search adopts it and starts another round, up to three rounds in total, and otherwise it stops. Because the current cells are evaluated again in every round, the search never adopts a candidate that the model ranks below them. Each round costs one batched backward pass and $K$ model evaluations instead of a sweep over every variant of every cell. The variant inputs required for the gradient are constructed for all cells in one batch, whose number of rows is the size of the largest legal variant bank rather than the sum of the sizes of all banks.

\subsection{Verification with the Commercial Timer}\label{sec:signoff-loop}
\texttt{netlist2vec} supplies fast physical predictions during the search, and the commercial tool makes the final timing and power decisions. In the tests of Section~\ref{sec:pnr-verification}, NILESformer performs the whole search, and the commercial timer checks only the final cell choice. A deployed flow could also request a new timing and power analysis periodically, and it could add timing margins sized from the measured error between the model and the tool. The experiments in this paper use neither and report the outcomes as measured: feasibility after sizing and the timing error between the model and the tool.

\subsection{Scaling from Single Stages to Circuit Regions}\label{sec:sizing-scaling}
A model trained on single-stage subgraphs can still be applied to a larger circuit region by processing a multi-stage timing cone level by level. Once the inputs to a level are available, its stages can be evaluated in parallel as one GPU batch. Predicted output arrivals and slews from that level become boundary inputs to the next. Each stage's load comes from its downstream connectivity, while power is computed locally and accumulated across the circuit region. This approach reuses the trained model without retraining it for larger graphs, but it has limitations. Prediction errors can accumulate as timing and slew propagate downstream, overlapping subgraphs must agree on shared cells and nets, and local stage boundaries may hide interactions across reconvergent or multi-level paths.

A more direct and potentially more accurate approach is to represent the larger circuit region as one NILES subgraph. The NILES language is not restricted to single-stage topologies. Its token, coordinate, and characterization tracks can encode any connected circuit subgraph, including a complete cone of influence, a $k$-hop neighborhood, a multi-level critical path, or another arbitrary connected region. Relative parent, branch, and endpoint pointers preserve connectivity as the sequence grows, and instance and net identifiers keep shared circuit objects aligned. \texttt{cell2vec} can provide the pin and cell-arc states for every cell, and \texttt{net2vec} can provide the driver-to-sink states for every interconnect represented in the subgraph. \texttt{netlist2vec} can then reason over all cells, nets, and boundary conditions together rather than repeatedly passing predictions between separately evaluated stages.

With direct training on larger subgraphs, the model can learn multi-level slew propagation, reconvergent timing interactions, coupled driver and sink choices, and path-specific behavior within one representation. It can be supervised with graph-based arrival and slew targets, path-specific waveform and slack targets, or both. The experiments in this paper use single-stage subgraphs because their complete sizing spaces can often be enumerated, which gives the global optimum of the model's sizing objective and separates search quality from prediction error. Extending training to multi-stage regions requires longer-sequence training data and additional computation, but it does not require a redesign of the NILES language.

\section{Results}
\label{results}

This section presents our experimental results. We first evaluate representation learning and physical-prediction accuracy for \texttt{cell2vec}, \texttt{net2vec}, and \texttt{netlist2vec}. We then evaluate generative cell sizing with NILESformer using physics-guided generation and differentiable guidance and report GPU runtime. Finally, we test NILESformer inside a commercial place-and-route tool, where the commercial timer checks the cells it selects. All experiments use one setup corner.

\subsection{Training and Prediction Results}
\label{training-and-prediction-results}

Model training uses two datasets from a single industrial 7\,nm placed-and-routed block. The first is the library-cell dataset, which defines the legal cell variants and spans 91 function classes of logically equivalent cells and 555 distinct library cells. The cells are characterized at three process corners (setup, hold, and power), and this paper uses the setup corner. The dataset contains the Liberty characterization data: nonlinear delay model (NLDM) delay and slew tables, nonlinear power model (NLPM) power tables, composite current source (CCS) waveforms, pin capacitances, leakage, and cell area. These data are paired with the NILES structural token sequence of each function class and the factorized variant tokens of every legal cell variant. This dataset is used to train \texttt{cell2vec} and provides the library data for every cell swap in the netlist dataset.

The second is the single-stage netlist dataset, which contains $25{,}000$ driver-and-sink subgraphs extracted from the same block's post-route implementation. Each record pairs an optimized baseline implementation with the 64 tool-analyzed perturbations of Section~\ref{sec:sizing-data} (Figure~\ref{fig:learning-from-perturbations} and Table~\ref{tab:scenario-families}). The curriculum comparison in Section~\ref{netlist2vec-modeling} is first run on a smaller corpus of $10{,}000$ stages.

We report training and held-out validation results for the three NILESformer encoders. The held-out data are library variants for \texttt{cell2vec}, interconnect RC trees for \texttt{net2vec}, and $2{,}500$ validation stages for \texttt{netlist2vec}. The other $22{,}500$ stages are used for training, and all perturbations of a stage are assigned to the same split. The held-out nets and stages come from the same block as the training data. The results therefore show generalization to unseen stages of a design seen in training, not to unseen designs, which this paper does not evaluate. For \texttt{netlist2vec}, the composed model queried during sizing, we report absolute prediction errors in physical units against the commercial tool's timing and power analysis.

\subsubsection{Cell2Vec: Library-Cell Modeling}
\label{cell2vec-modeling}

\begin{figure}[!htbp]
  \centering
  \begin{subfigure}[t]{0.42\linewidth}
    \centering
    \includegraphics[width=\linewidth]{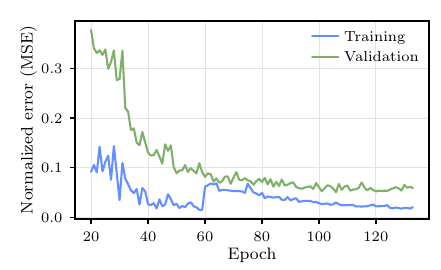}
    \caption{Delay, table entries.}
    \label{fig:jct:L_recon_delay}
  \end{subfigure}
  \hspace{0.04\linewidth}
  \begin{subfigure}[t]{0.42\linewidth}
    \centering
    \includegraphics[width=\linewidth]{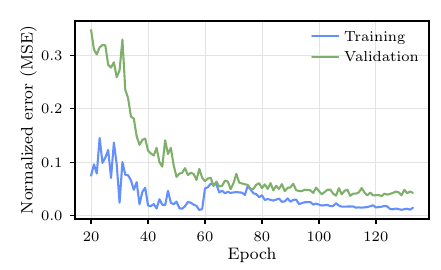}
    \caption{Output slew, table entries.}
    \label{fig:jct:L_recon_slew}
  \end{subfigure}
  \par\medskip
  \begin{subfigure}[t]{0.42\linewidth}
    \centering
    \includegraphics[width=\linewidth]{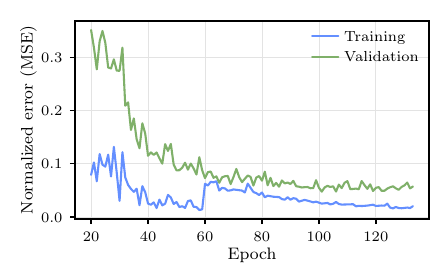}
    \caption{Delay, between table points.}
    \label{fig:jct:L_recon_delay_op}
  \end{subfigure}
  \hspace{0.04\linewidth}
  \begin{subfigure}[t]{0.42\linewidth}
    \centering
    \includegraphics[width=\linewidth]{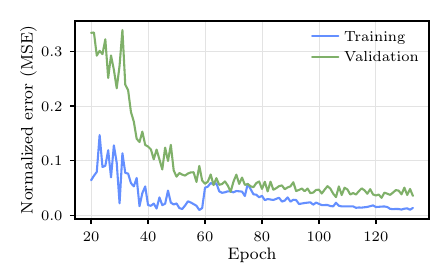}
    \caption{Output slew, between table points.}
    \label{fig:jct:L_recon_slew_op}
  \end{subfigure}
  \caption{Normalized mean squared error (MSE) of the masked delay and
  output-slew values predicted by \texttt{cell2vec}, on training (blue) and
  held-out validation (green) data. The top row shows entries of the Liberty
  tables. The bottom row shows values evaluated between table points, at
  operating points of input slew and load that are not on the characterization
  grid. Characterization training begins at epoch 20 of the curriculum.}
  \label{fig:jct:recon}
\end{figure}

We evaluate \texttt{cell2vec} on two tasks: reproducing the characterization of a fully specified cell variant, and representing a cell's structure and legal variants well enough for generation to proceed from partial information. Figure~\ref{fig:jct:recon} shows the accuracy on the first task: values between table points, at input slews and loads off the characterization grid, are predicted as accurately as the table entries themselves (normalized delay MSE of 0.057 versus 0.059). The model therefore learns a continuous response surface rather than memorizing table entries, which matches how a timer queries characterization data. The validation delay error stays at about 0.06, compared with 0.02 in training, so a generalization gap remains on the 56 held-out variants, about 10\% of the library.

\graphicspath{{figures/typeset/}}

\begin{figure}[!htbp]
  \centering
  \includegraphics[width=0.6625\linewidth]{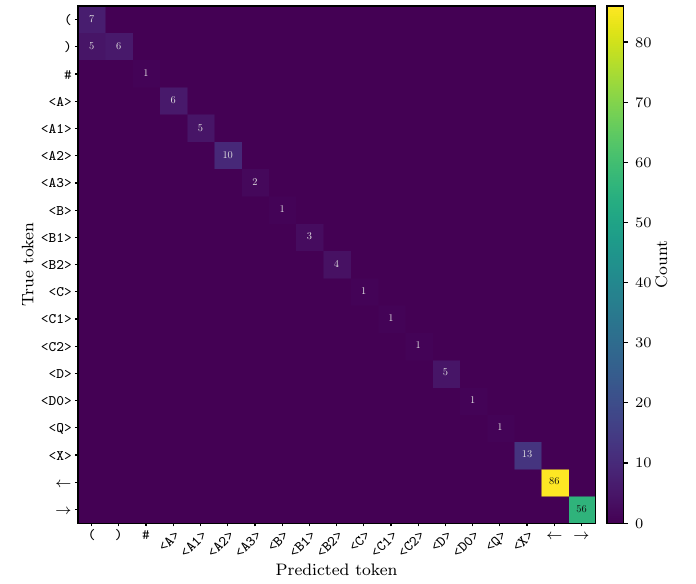}
  \caption{Recovery of masked structural tokens (pins, branch delimiters, and
  arc directions) by \texttt{cell2vec} on the validation pass. Rows are the
  true tokens and columns are the predictions.}
  \label{fig:jct:nsp_mtp_token_id}
\end{figure}

\begin{figure}[!htbp]
  \centering
  \includegraphics[width=\linewidth]{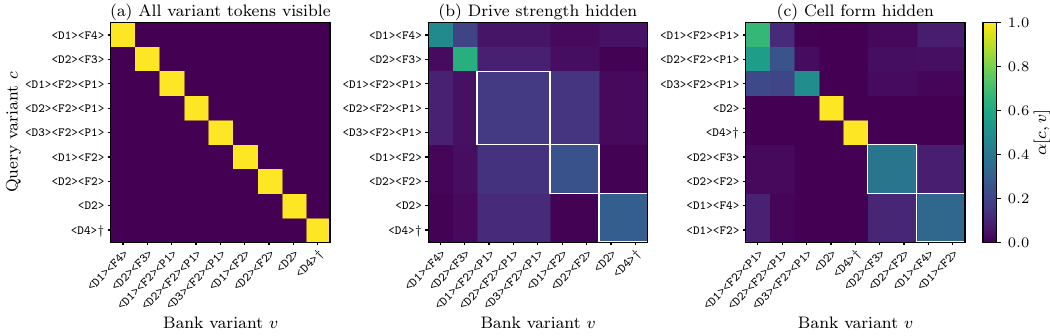}
  \caption{Retrieval weights $\alpha$ for the nine library variants of the
  \texttt{MUXI2} function, each labeled by its variant tokens: \nilestok{D1} to \nilestok{D4} for drive strength, \nilestok{F2}, \nilestok{F3}, and \nilestok{F4} for cell form, and \nilestok{P1} for a further variant axis. Rows are query variants and columns the bank
  variants they retrieve. A $\dagger$ marks variants held out of training.
  (a)~With every variant token visible, each query retrieves its own
  characterization. (b)~With drive strength hidden in both query and keys,
  variants that differ only in drive receive equal weight, and boxes mark these
  compatible classes. (c)~When cell form is hidden instead of drive strength,
  the bank variants are grouped by the remaining visible tokens, and the rows
  and columns are reordered so that each compatible class stays together.}
  \label{fig:jct:alpha_exemplar}
\end{figure}

\begin{figure}[!htbp]
  \centering
  \begin{subfigure}[t]{0.49\linewidth}
    \centering
    \includegraphics[width=\linewidth]{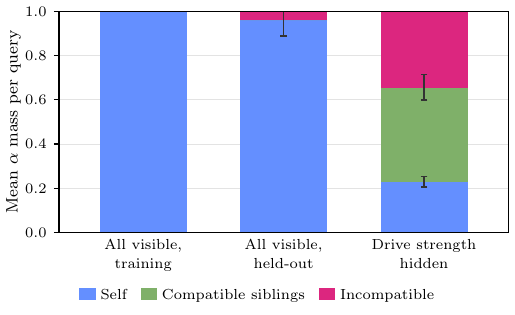}
    \caption{Distribution of each query's retrieval weight.}
    \label{fig:jct:alpha_mass}
  \end{subfigure}
  \hfill
  \begin{subfigure}[t]{0.49\linewidth}
    \centering
    \includegraphics[width=\linewidth]{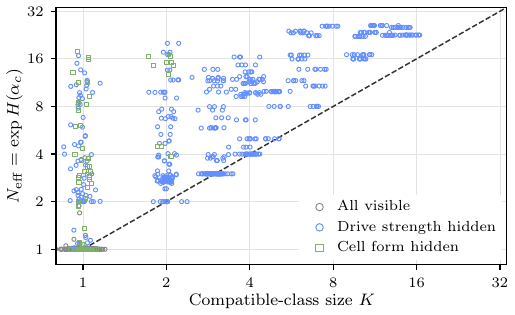}
    \caption{Effective support against compatible-class size.}
    \label{fig:jct:alpha_support}
  \end{subfigure}
  \caption{Retrieval over all 89 library functions with at least two variants
  (means over functions with 95\% bootstrap intervals). (a)~Share of each
  query's weight on itself, on compatible siblings (the other variants of its
  compatible class), and on incompatible variants. With all tokens visible
  the self share is 0.9999\,[0.9998,\,1.0000] for training variants and
  0.959\,[0.889,\,1.000] for held-out variants (42 functions, 56 variants). With drive strength hidden
  (85 functions, 481 queries), the compatible class receives
  0.655\,[0.599,\,0.715]. When any other axis is hidden, a compatible class of more than
  one variant exists in only two functions, too few for a population estimate, so these
  functions appear in (b) only.
  (b)~Effective number of retrieved variants $N_{\mathrm{eff}}=\exp H(\alpha)$
  against compatible-class size $K$. The dashed line $N_{\mathrm{eff}}=K$ denotes
  equal weight over exactly the compatible class.}
  \label{fig:jct:alpha_population}
\end{figure}

For the second task, \texttt{cell2vec} recovers 210 of 215 masked structural-token positions (97.7\%, Figure~\ref{fig:jct:nsp_mtp_token_id}). All five errors are closing branch delimiters predicted as opening ones, so every pin identity and timing-arc direction is recovered correctly. This result measures recall of structures present in the training data, not generalization to new ones. The library has 91 function classes, all variants of a class share one structure, and \texttt{cell2vec} learns these structures directly. For a closed library, in which every cell structure is present in the training data, recall is sufficient.

Retrieval also behaves as designed (Figures~\ref{fig:jct:alpha_exemplar} and~\ref{fig:jct:alpha_population}). When every variant token is visible, the query of a training variant assigns 0.9999 of its retrieval weight to its own variant, and 0.959 for variants held out of training, which gives a sharp diagonal (Figure~\ref{fig:jct:alpha_exemplar}a). When an axis such as drive strength is hidden in both the query and the keys, variants that differ only in that axis have identical keys and therefore receive equal weight, forming uniform diagonal blocks (Figure~\ref{fig:jct:alpha_exemplar}b--c). With drive strength hidden, most of the weight, 65.5\%, is assigned to these compatible variants, and the rest spreads over other variants of the same function. Because the retrieval weights depend only on the visible tokens (Eq.~\eqref{eq:marginal-retrieval}), they carry no information about the hidden token. Generation must therefore infer it from the circuit context rather than read it from the bank.

\subsubsection{Net2Vec: Interconnect Modeling}
\label{net2vec-modeling}

\begin{figure}[!htbp]
  \centering
  \begin{subfigure}[t]{0.42\linewidth}
    \centering
    \includegraphics[width=\linewidth]{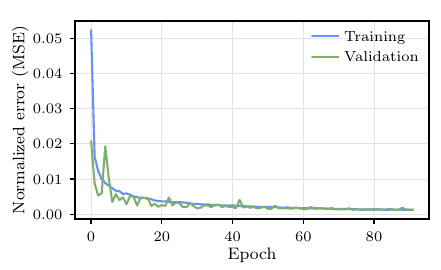}
    \caption{Order 0: total net capacitance.}
    \label{fig:rcp:L_rc_driver_m0}
  \end{subfigure}
  \hspace{0.04\linewidth}
  \begin{subfigure}[t]{0.42\linewidth}
    \centering
    \includegraphics[width=\linewidth]{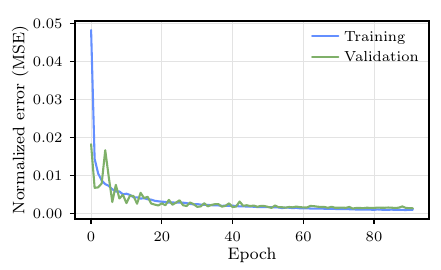}
    \caption{Order 1: resistive shielding.}
    \label{fig:rcp:L_rc_driver_m1}
  \end{subfigure}
  \par\medskip
  \begin{subfigure}[t]{0.42\linewidth}
    \centering
    \includegraphics[width=\linewidth]{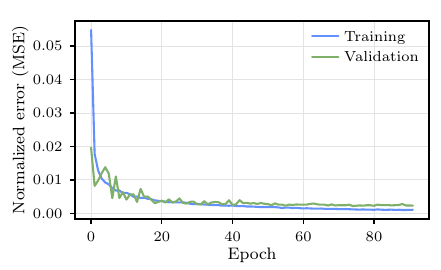}
    \caption{Order 2: higher-order transient moment.}
    \label{fig:rcp:L_rc_driver_m2}
  \end{subfigure}
  \hspace{0.04\linewidth}
  \begin{subfigure}[t]{0.42\linewidth}
    \centering
    \includegraphics[width=\linewidth]{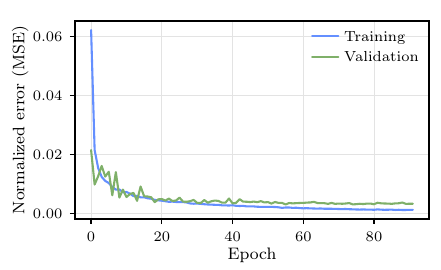}
    \caption{Order 3: higher-order transient moment.}
    \label{fig:rcp:L_rc_driver_m3}
  \end{subfigure}
  \caption{\texttt{net2vec} prediction of the driving-point moments of the RC
  tree, orders 0 to 3: normalized mean squared error (MSE) on training (blue) and
  held-out validation (green) nets.}
  \label{fig:rcp:driver_moments}
\end{figure}

\texttt{net2vec} converts the driver-rooted token sequence of an RC tree (Figure~\ref{fig:niles-overview}) into an electrical and structural summary for \texttt{netlist2vec}. We evaluate it on held-out post-route nets from the validation stages. Figure~\ref{fig:rcp:driver_moments} shows validation accuracy on the four driving-point moments ($m_0,\ldots,m_3$), which summarize the effective load that the net presents to the driver (Section~\ref{net2vec-learning-interconnects}). The validation error falls below a normalized MSE of $0.004$ for all four moments. Total net capacitance (order 0) and first-order resistive shielding (order 1) show almost no gap between training and validation, while the higher-order moments (orders 2 and 3) keep a small gap on unseen RC topologies.

\graphicspath{{figures/typeset/}}

\begin{figure}[!htbp]
  \centering
  \begin{subfigure}[t]{0.42\linewidth}
    \centering
    \includegraphics[width=\linewidth]{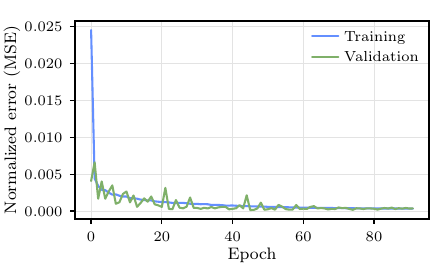}
    \caption{Maximum tree depth.}
    \label{fig:rcp:L_rc_max_depth}
  \end{subfigure}
  \hspace{0.04\linewidth}
  \begin{subfigure}[t]{0.42\linewidth}
    \centering
    \includegraphics[width=\linewidth]{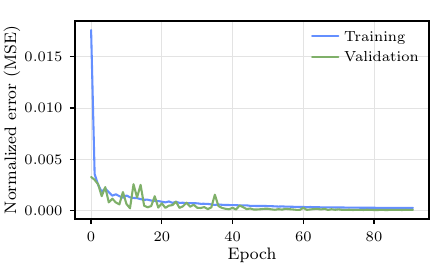}
    \caption{Branch count.}
    \label{fig:rcp:L_rc_branch_count}
  \end{subfigure}
  \caption{\texttt{net2vec} prediction of RC-tree structure from the whole-net
  state: normalized mean squared error (MSE) on training (blue) and held-out validation
  (green) nets.}
  \label{fig:rcp:structural}
\end{figure}

\texttt{net2vec} also predicts the branching structure of the tree. The validation error on maximum tree depth and branch count falls to near zero (normalized MSE below $0.0005$), with almost no gap between training and validation (Figure~\ref{fig:rcp:structural}). Together, these results show that \texttt{net2vec} captures both the shape of a routed net, with its shared trunk and separate branches, and its electrical behavior before passing driver-to-sink states to \texttt{netlist2vec}.

\subsubsection{Netlist2Vec: Compositional Subgraph Modeling}
\label{netlist2vec-modeling}

\paragraph{Stage timing is predicted directly, not as a sum of cell and wire delays.}
\texttt{netlist2vec} composes \texttt{cell2vec} and \texttt{net2vec} within a circuit subgraph (Section~\ref{netlist2vec-learning-circuit-subgraphs}) and is trained with the four-stage curriculum of Figure~\ref{fig:four-stage-netlist2vec-curriculum}. Instead of predicting cell and wire delays separately and adding them, it predicts the timing of each stage directly, from each driver-input transition through the net to every sink pin. This formulation preserves the interaction between the driver's output waveform and the wire load. The sizing method of Section~\ref{generative-and-differentiable-cell-sizing} uses this model for both its prior and its physical predictions.

\graphicspath{{figures/typeset/}}

\begin{figure}[!htbp]
  \centering
  \includegraphics[width=0.6625\linewidth]{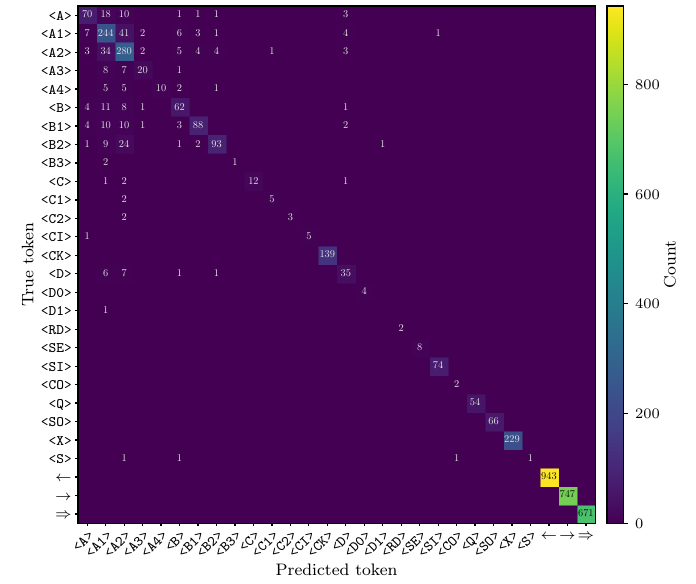}
  \caption{\texttt{netlist2vec} recovery of masked structural tokens over whole validation stages. Rows are the true tokens and columns are the predictions. Cell-arc tokens are labeled \cellarc{} and \cellarcrev, and net-arc tokens are labeled \netarc.}
  \label{fig:nst:mlm_token_id}
\end{figure}

\begin{figure}[!htbp]
  \centering
  \begin{subfigure}[t]{0.42\linewidth}
    \centering
    \includegraphics[width=\linewidth]{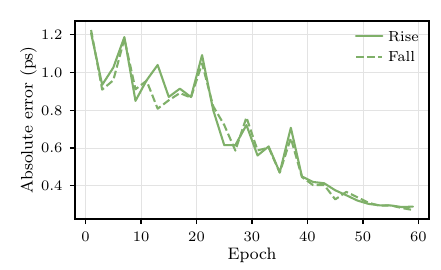}
    \caption{Sink arrival time, median.}
    \label{fig:nst:pin_arrival_p50}
  \end{subfigure}
  \hspace{0.04\linewidth}
  \begin{subfigure}[t]{0.42\linewidth}
    \centering
    \includegraphics[width=\linewidth]{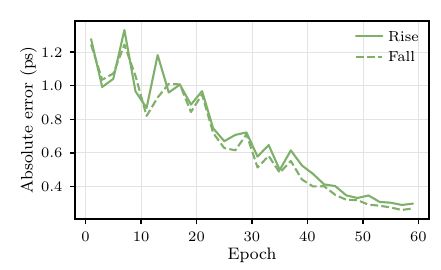}
    \caption{Sink slew, median.}
    \label{fig:nst:pin_slew_p50}
  \end{subfigure}
  \par\medskip
  \begin{subfigure}[t]{0.42\linewidth}
    \centering
    \includegraphics[width=\linewidth]{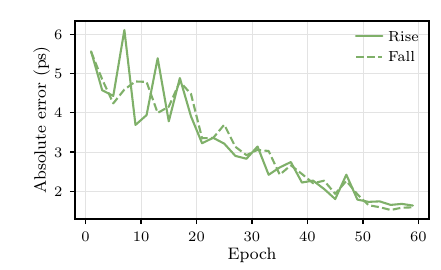}
    \caption{Sink arrival time, 95th percentile.}
    \label{fig:nst:pin_arrival_p95}
  \end{subfigure}
  \hspace{0.04\linewidth}
  \begin{subfigure}[t]{0.42\linewidth}
    \centering
    \includegraphics[width=\linewidth]{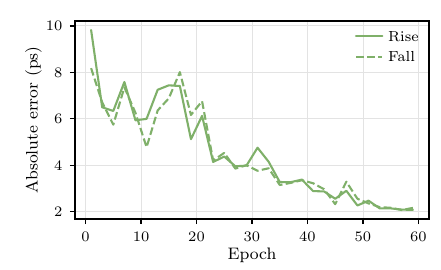}
    \caption{Sink slew, 95th percentile.}
    \label{fig:nst:pin_slew_p95}
  \end{subfigure}
  \caption{\texttt{netlist2vec} timing accuracy over training: absolute error of
  the predicted sink-pin arrival time and slew against the commercial timer on the
  validation stages, for rising (solid) and falling (dashed) transitions
  (2,881 sink pins per transition). A further 1,335 sink pins, driven by flip-flops, have one label
  for both edges and a median arrival error of 0.17\,ps. At the final epoch the median errors are
  0.29/0.27\,ps for arrival (rise/fall) and 0.30/0.27\,ps for slew. The
  95th-percentile errors are 1.64/1.59\,ps for arrival and 2.08/2.17\,ps for slew.}
  \label{fig:nst:native_timing}
\end{figure}

\begin{figure}[!htbp]
  \centering
  \begin{subfigure}[t]{0.42\linewidth}
    \centering
    \includegraphics[width=\linewidth]{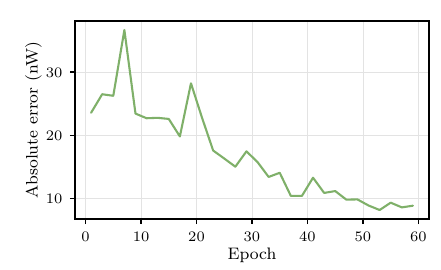}
    \caption{Driver internal power.}
    \label{fig:nst:driver_power_internal}
  \end{subfigure}
  \hspace{0.04\linewidth}
  \begin{subfigure}[t]{0.42\linewidth}
    \centering
    \includegraphics[width=\linewidth]{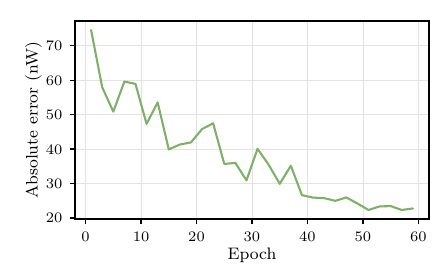}
    \caption{Driver switching power.}
    \label{fig:nst:driver_power_switching}
  \end{subfigure}
  \par\medskip
  \begin{subfigure}[t]{0.42\linewidth}
    \centering
    \includegraphics[width=\linewidth]{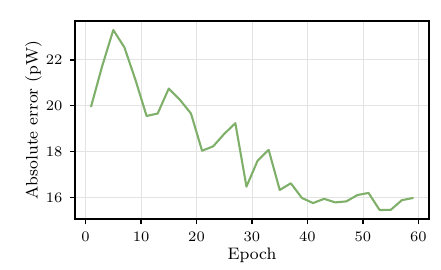}
    \caption{Cell leakage.}
    \label{fig:nst:cell_leakage}
  \end{subfigure}
  \hspace{0.04\linewidth}
  \begin{subfigure}[t]{0.42\linewidth}
    \centering
    \includegraphics[width=\linewidth]{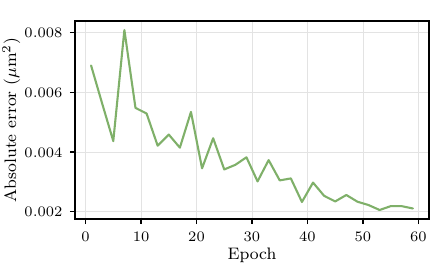}
    \caption{Cell area.}
    \label{fig:nst:cell_area}
  \end{subfigure}
  \caption{\texttt{netlist2vec} power, leakage, and area accuracy over training:
  median absolute error against the commercial tool on the validation stages (2,500 drivers for power
  and 6,714 cells for leakage and area). At the final epoch the medians are 8.8\,nW for
  internal power, 23\,nW for switching power, 16\,pW for leakage, and
  0.0021\,$\mu$m$^2$ for area.}
  \label{fig:nst:native_ppa}
\end{figure}

\paragraph{\texttt{netlist2vec} recovers every masked cell-arc and net-arc token.}
In masked-token prediction over whole validation stages, \texttt{netlist2vec} recovers 3,868 of 4,175 masked positions (92.6\%, Figure~\ref{fig:nst:mlm_token_id}), including all 2,361 cell-arc and net-arc tokens. Of the 307 remaining errors, 304 swap one input pin name for another, mostly \pin{A1} and \pin{A2}, and three occur on the output pin \pin{S}. Stage structures, unlike cell structures, are not a closed set: the $25{,}000$ stages have 3,654 distinct token sequences, and 10\% of the validation stages have a sequence that does not occur in any training stage.

\paragraph{Sub-picosecond timing accuracy with a median arrival error of 0.29\,ps.}
On the $2{,}500$ held-out validation stages, \texttt{netlist2vec} predicts sink arrival times with a median error of $0.29/0.27$\,ps for rising/falling transitions against the commercial tool's timing analysis, about 1\% of the median stage delay of 22\,ps (Figure~\ref{fig:nst:native_timing}). Figure~\ref{fig:nst:native_timing} also reports the slew and 95th-percentile errors, and Figure~\ref{fig:nst:native_ppa} reports the power, leakage, and area errors.

\paragraph{Training all three encoders together lowers the median arrival error from 1.42 to 0.54\,ps.}
The cell and interconnect encoders must adapt to each other, because driver loading, waveform shape, and wire parasitics interact nonlinearly. We measure the effect of this adaptation by comparing the validation error after successive stages of the training curriculum (Figure~\ref{fig:four-stage-netlist2vec-curriculum}). On a corpus of $10{,}000$ circuit stages, the median validation sink-arrival error is $1.59$\,ps with both encoders frozen, $1.42$\,ps once \texttt{net2vec} is unfrozen, and $0.54$\,ps once both are unfrozen. The largest gain, $2.6\times$, comes from unfreezing \texttt{cell2vec}, which lets its states adapt to the actual loads and neighboring cells. On the corpus of $25{,}000$ circuit stages, the last curriculum stage reaches $0.29$\,ps. The validation error is still falling at epoch 60, so longer training and larger, automatically generated datasets should improve accuracy further.

\subsection{Generative Subgraph Sizing}\label{generative-subgraph-sizing}
\graphicspath{{figures/typeset/}}
We evaluate the sizing procedure of Section~\ref{sec:guidance} with the trained \texttt{netlist2vec} model. We measure three quantities: how often it finds the global optimum of the sizing objective, the GPU runtime of a complete sizing call, and the timing obtained when the commercial timer, which also reports power and leakage, analyzes the selected cells (Section~\ref{sec:pnr-verification}). We also evaluate differentiable guidance, which uses gradients through NILESformer to select a short list of promising cell changes that NILESformer then evaluates. It is computationally more efficient than physics-guided generation, and its speedup grows with the size of the subgraph.

\paragraph{Experimental setup.}
We evaluate sizing on 300 of the $2{,}500$ validation stages, which were held out from NILESformer training. The 300 stages are divided at random into two groups. The first group contains 148 tuning stages, which we use to fix the settings of the search algorithm, such as the number of candidate changes that differentiable guidance evaluates per round, the number of rounds, and whether the prior is recomputed in each round. These settings are the same for every stage and are not adjusted for any particular stage or design. They were fixed before any test stage was run. We also use these tuning stages to measure runtime and to run the place-and-route tests. We report search quality only on the other 152 test stages, which form the second group. For sizing, each stage is taken at its most severe perturbation among those that scale the RC values by more than $1.5\times$, that is, the one with the largest relative increase of any sink arrival or slew. Besides the RC scaling, this perturbation can include swapped cells or a changed input slew. We set the arrival and slew limits at each sink to their values before this perturbation. Sizing must therefore first repair any degraded timing or slew and then reduce power, leakage, and area. Driver-only sizing may change only the driver, whereas joint sizing may change the driver and every eligible sink.

For smaller subgraphs, enumerating all cell variants is tractable, so we use NILESformer to compute the sizing objective for every combination and find the global optimum. We do this for driver-only sizing on all 152 test stages and for joint sizing on 130 of them. For the other 22 test stages, which have up to $4.9\times10^{10}$ combinations, the global optimum cannot be computed through enumeration. For these, we compare each method with the best solution found by conditioned sizing, physics-guided generation, driver-only enumeration, or two baseline searches (random sampling and greedy coordinate descent). The solutions of differentiable guidance are not part of this reference.

We compare the three sizing methods of Section~\ref{sec:guidance}. (1)~Conditioned sizing follows the learned legal-variant prior alone, without physical guidance ($\gamma=0$). (2)~Physics-guided generation tilts the prior with the physical energy of Eq.~\eqref{eq:intro-energy} (the sizing objective), using legal-cell guidance (Eq.~\eqref{eq:intro-tilt}), reevaluation of the top 12 completed variants, and two rounds over the driver and its sinks. (3)~Differentiable guidance runs in two settings: a fast setting in which NILESformer evaluates the $K=20$ candidates that the gradient selects in each round, and a slower, higher-effort setting that evaluates $K=32$ candidates and recomputes the prior every round. Both settings run at most three rounds. Table~\ref{tab:gsz:setup} lists all settings.

\begin{table}[htbp]
  \centering\footnotesize
  \renewcommand{\arraystretch}{1.15}
  \setlength{\tabcolsep}{4pt}
  \begin{tabularx}{\textwidth}{@{}l X@{}}
  \toprule
  \textbf{Item} & \textbf{Setting} \\
  \midrule
  Model & \texttt{netlist2vec}, average of the last three checkpoints, TensorFloat-32 (TF32) inference \\
  Stages & 300 held-out validation stages, each at its most severe perturbation with RC scale $>1.5$; arrival and slew limits are set to their values before the perturbation \\
  Split & random split (fixed hash): tuning (148 stages; algorithm settings, runtime, place-and-route tests) and test (152 stages; reported search quality) \\
  Enumeration & every joint driver-and-sink combination when the space has at most 4,096 combinations (130 test stages); every driver variant on all 152 test stages \\
  Energy & Eq.~\eqref{eq:intro-energy}: squared hinge penalty on sink arrival and slew ($w_a=w_s=1000$) plus normalized power, area, and leakage, with $\lambda_P=1$, $\lambda_A=1$, and $\lambda_{Lk}=0.1$ \\
  Ranking & feasible first, then the smallest timing/slew violation, then the physical objective \\
  Physics-guided generation & four unmasking steps, $\gamma_{\max}=20$, legal-cell guidance, top-12 completed-variant reevaluation, and two driver-then-sink rounds \\
  Differentiable guidance & joint driver-and-sink sizing only (driver-only sizing uses physics-guided generation); $K=20$ candidates per round with the prior from the first round (fast setting), or $K=32$ with the prior recomputed every round (higher-effort setting); at most three rounds \\
  Scopes & driver only (sinks fixed), and joint driver-and-sink sizing (every eligible sink) \\
  Baselines & random sampling (20 seeds) and greedy coordinate descent, reported as best-so-far curves through $4\times$ the number of complete solutions that physics-guided generation reevaluates on each stage \\
  \bottomrule
  \end{tabularx}
  \caption{Settings of the generative subgraph sizing experiment. Table~\ref{tab:gsz:optimality} reports only the held-out test split.}
  \label{tab:gsz:setup}
\end{table}

\begin{figure}[htbp]
  \centering
  \includegraphics[width=\textwidth]{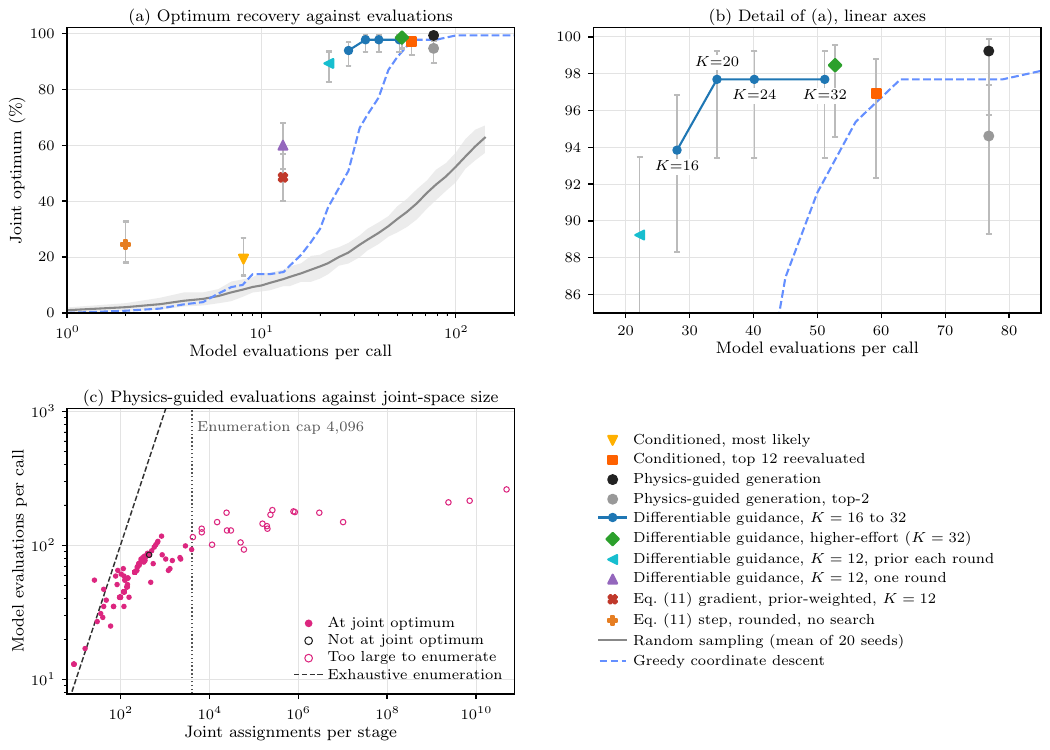}
  \caption{Search quality and cost of guided sizing on the 152-stage test set. (a)~Fraction of the 130 enumerable stages at the global optimum of the sizing objective against model evaluations per call, on a logarithmic axis. (b)~Detail of the region that contains the NILESformer methods. Points are NILESformer configurations with Wilson 95\% intervals. Physics-guided generation makes identical choices with the uniform and the learned prior and is shown as one point. The line connects the differentiable-guidance points with three rounds at $K=16$ to $32$, which use the first-round prior, and the point at $K=20$ is the fast setting. For the higher-effort setting and the $K=12$ three-round point, the prior is recomputed in every round. Physics-guided top-2 reevaluates only the two best complete solutions instead of 12 and reaches 94.6\%. Both physics-guided points are plotted at 76.8 because the axis counts the legal cells scored during guidance and not the final reevaluation. The prior-weighted Eq.~\eqref{eq:gradient-guidance} point uses the same one-round $K=12$ budget as the one-round differentiable-guidance point but multiplies the gradient by the prior, and it reaches 48.5\% compared with 60.0\%. Random sampling (mean and 95\% band over 20 seeds) and greedy coordinate descent on the same model energy are shown as curves of the best solution found so far. Each curve is drawn over the range in which at least 90\% of stages have data. (c)~Physics-guided evaluations against joint-space size on all 152 test stages. The dashed line is exhaustive enumeration. Above the 4,096-combination enumeration cap, with spaces of up to $4.9\times10^{10}$ combinations, physics-guided generation uses a median of 147 and at most 261 evaluations.}\label{fig:gsz:search_quality}
\end{figure}

\paragraph{Physics-guided generation finds the global optimum of the sizing objective on 99.2\% of enumerable stages.}
The learned prior is useful for proposing candidates, but it cannot find the optimum on its own. Without physical guidance, the highest-probability choice of the prior is the global optimum of the sizing objective on only 19.2\% of the enumerable stages, and on 56.2\% of them it is infeasible although a feasible solution exists. Reevaluating the prior's 12 most likely choices with NILESformer raises the share of stages at the global optimum to 96.9\%, with no infeasible choice on any stage that has a feasible solution. This reevaluation uses 59.2 model evaluations per call, fewer than the 76.8 of physics-guided generation. Physics-guided generation, in turn, finds the global optimum on 129 of 130 enumerable stages and the best driver on all 152 stages (Table~\ref{tab:gsz:optimality}). It also holds up on larger subgraphs: on the 22 larger stages whose global optimum cannot be computed through enumeration, it matches the best-known solution on 21. These stages have up to $4.9\times10^{10}$ possible combinations, yet it needs a median of only 147 model evaluations and never more than 261 (Figure~\ref{fig:gsz:search_quality}c).

In physics-guided generation, a uniform prior and the learned prior lead to identical choices, because every legal variant of each sized cell is scored. The learned prior therefore does not reduce the cost of physics-guided generation, and this experiment measures the effect of physical guidance alone. We also compare physics-guided generation with two baselines that are given the same number of model evaluations. Greedy coordinate descent, which changes one cell at a time and keeps the change whenever it improves the sizing objective, also reaches 99.2\% with 76.8 evaluations per call, whereas random sampling reaches only 35.5\% (Table~\ref{tab:gsz:optimality}). So when enough evaluations are available, greedy coordinate descent performs as well as physics-guided generation. The choice of method matters much more when fewer evaluations are available, which is where differentiable guidance helps (below).

\begin{table}[htbp]
  \centering\scriptsize
  \renewcommand{\arraystretch}{1.20}
  \setlength{\tabcolsep}{2.4pt}
  \begin{tabularx}{\textwidth}{@{}>{\raggedright\arraybackslash}X r r r r r r r@{}}
  \toprule
  \textbf{Method} & \makecell[r]{\textbf{Joint}\\\textbf{opt. (\%)}} & \makecell[r]{\textbf{Infeasible}\\\textbf{(\%)}} & \makecell[r]{\textbf{Regret}\\\textbf{(\%)}} & \makecell[r]{\textbf{Best}\\\textbf{known (\%)}} & \makecell[r]{\textbf{Driver}\\\textbf{opt. (\%)}} & \textbf{Evals} & \makecell[r]{\textbf{Grad.}\\\textbf{passes}} \\
  \midrule
  Conditioned sizing, most likely choice (prior only) & 19.2 [13.4, 26.8] & 56.2 & 16.34 & 36.4 [19.7, 57.0] & 11.8 [7.6, 17.9] & 8.1 & 0 \\
  Conditioned sizing, top 12 reevaluated by NILESformer & 96.9 [92.4, 98.8] & 0.0 & 0.29 & 95.5 [78.2, 99.2] & 97.4 [93.4, 99.0] & 59.2 & 0 \\
  Physics-guided generation (uniform or learned prior) & 99.2 [95.8, 99.9] & 0.0 & 0.05 & 95.5 [78.2, 99.2] & 100.0 [97.5, 100.0] & 76.8 & 0 \\
  Differentiable guidance, fast setting \mbox{($K=20$)} & 97.7 [93.4, 99.2] & 0.0 & 0.01 & 86.4 [66.7, 95.3] & 100.0 [97.5, 100.0] & 34.3 & 2.3 \\
  Differentiable guidance, higher-effort setting \mbox{($K=32$)} & 98.5 [94.6, 99.6] & 0.0 & 0.01 & 86.4 [66.7, 95.3] & 100.0 [97.5, 100.0] & 52.8 & 2.3 \\
  Eq.~\eqref{eq:gradient-guidance} step, rounded, no search & 24.6 [18.0, 32.7] & 43.1 & 10.69 & 18.2 [7.3, 38.5] & 15.1 [10.3, 21.7] & 2.0 & 1.0 \\
  \midrule
  Greedy coordinate descent, same evaluations as the fast setting & 70.8 [62.4, 77.9] & -- & -- & -- & -- & 34.3 & 0 \\
  Random sampling, same evaluations as the fast setting & 24.3 & -- & -- & -- & -- & 34.3 & 0 \\
  Greedy coordinate descent, same evaluations as physics-guided generation & 99.2 [95.8, 99.9] & -- & -- & -- & -- & 76.8 & 0 \\
  Random sampling, same evaluations as physics-guided generation & 35.5 & -- & -- & -- & -- & 76.8 & 0 \\
  \bottomrule
  \end{tabularx}
  \caption{Search quality on the 152-stage test set. Joint optimality is measured on the 130 stages whose complete driver-and-sink spaces can be enumerated. Best-known agreement is reported on the other 22 stages, against the best solution found by conditioned sizing, physics-guided generation, driver-only enumeration, or the two baseline searches. The solutions of differentiable guidance are not part of this reference. Driver optimality is measured on all 152 stages by evaluating every legal variant of the driver. Brackets give Wilson 95\% confidence intervals. ``Infeasible'' is the fraction of cases in which the selected solution is infeasible although at least one feasible solution exists in the comparison space. Regret is the objective of the selected solution minus that of the global optimum, as a percentage of the objective of the optimum, averaged over the stages on which both are feasible. Evals reports the mean number of model evaluations per call over the 152 test stages. For conditioned sizing, it counts the complete cell choices evaluated by NILESformer. For physics-guided generation, it counts the legal cells scored during guidance, and for differentiable guidance, it counts the candidates evaluated by NILESformer. Differentiable guidance also runs one batched gradient pass per round (Grad.\ passes), and its settings were chosen on the tuning stages. The sixth method takes one gradient step of Eq.~\eqref{eq:gradient-guidance} and rounds each cell to its most likely variant, in driver-only sizing as well as in joint sizing. The last four rows are baselines that search the same sizing objective with the same number of model evaluations on each stage as the method they name, and a dash marks a measure that was not computed for them. Runtime for physics-guided generation and differentiable guidance is reported in Table~\ref{tab:gsz:runtime}.}
  \label{tab:gsz:optimality}
\end{table}

\paragraph{Differentiable guidance finds the global optimum on 97.7\% of enumerable stages with less than half the evaluations.}
On the 130 test stages small enough for exhaustive enumeration, differentiable guidance finds the global optimum of the sizing objective in 127 cases (97.7\%), with no infeasible choice on any stage that has a feasible solution. It uses 34.3 model evaluations per call, averaged over all 152 test stages. Physics-guided generation reaches a slightly higher 99.2\% but needs 76.8 evaluations per call.

As Tables~\ref{tab:gsz:optimality} and~\ref{tab:gsz:runtime} show, differentiable guidance offers a good trade-off between runtime and search quality. Compared with physics-guided generation, its fast setting raises four-GPU throughput from 459 to 666 sizing calls per second while giving up only 1.5 percentage points of stages at the global optimum. The higher-effort setting narrows that gap, reaching 98.5\% at 581 calls per second.

The gradient is best used to select a short list of promising cell changes for NILESformer to evaluate, not to take gradient-descent steps toward the final cell choices. When a single cell is swapped for another variant, the gradient correctly predicts whether the sizing objective improves or worsens in 93\% of cases, but it is much less reliable at identifying the swap that improves the objective the most. As a result, taking a single gradient step and assigning each cell its most likely variant finds the optimum on only 24.6\% of stages. Repeating the search makes a large difference: with 12 candidates per round, the share of stages at the global optimum rises from 60.0\% after one round to 89.2\% after three. The quality of the candidates also depends on the gradient. With the evaluation budget of the fast setting ($K=20$), greedy coordinate descent finds the optimum on only 70.8\% of stages and random sampling on only 24.3\% (Figure~\ref{fig:gsz:search_quality}), compared with 97.7\% for differentiable guidance.

\paragraph{NILESformer sizes a stage's driver and sinks in 96\,ms on average and completes 666 sizing calls per second on four GPUs.}
We time NILESformer sizing on the 148 tuning stages using one host with four A100 GPUs. Each stage is sized six times, three times with only the driver and three times with the driver and sinks together, for 888 sizing calls. The three calls of each kind solve different sizing problems: the first gives priority to timing, the second starts from its result and also limits power, leakage, and area to their values after the first call, and the third sizes the stage in one step with the weights of Table~\ref{tab:gsz:setup}. Differentiable guidance applies only when the driver and sinks are sized together, so the driver-only calls use physics-guided generation for both methods. Each call is timed from reading the stage to returning the chosen cells, which excludes one-time setup, such as loading the model, and the commercial timer's analysis of the final cells. Four design choices keep each call fast: (1)~computations shared by many candidates are done once and reused, (2)~the GPU never waits for the CPU during a call, (3)~the model runs compiled and in TF32 precision for subgraphs of any size, and (4)~workers send their calls to shared services, four per GPU, and each service batches the calls it receives.

Without batching (one call at a time), fast differentiable guidance sizes the driver and sinks of a stage in 96\,ms on average, compared with 129\,ms (1.35$\times$) for physics-guided generation (Table~\ref{tab:gsz:runtime}). On four GPUs with batching, over all 888 calls, it completes 666 sizing calls per second, compared with 459 (1.45$\times$). The higher-effort setting of differentiable guidance gains less, 1.21$\times$ without batching and 1.27$\times$ with batching. Differentiable guidance is computationally more efficient because NILESformer evaluates fewer candidates (Table~\ref{tab:gsz:optimality}), and its one gradient pass per round stays cheap because each shared service batches the gradient passes of many calls together.

\begin{table}[htbp]
  \centering\footnotesize
  \renewcommand{\arraystretch}{1.15}
  \setlength{\tabcolsep}{4pt}
  \begin{tabularx}{\textwidth}{@{}X r r r r r r@{}}
  \toprule
  & \multicolumn{4}{c}{\textbf{Latency, no batching}} & \multicolumn{2}{c}{\textbf{Throughput, four GPUs}} \\
  \cmidrule(lr){2-5}\cmidrule(l){6-7}
  \textbf{Method} & \makecell[r]{\textbf{Mean}\\\textbf{(ms)}} & \makecell[r]{\textbf{Median}\\\textbf{(ms)}} & \makecell[r]{\textbf{90th percentile}\\\textbf{(ms)}} & \textbf{Speedup} & \textbf{Calls/s} & \textbf{Speedup} \\
  \midrule
  Physics-guided generation & 129 & 112 & 211 & 1.0$\times$ & 459 & 1.0$\times$ \\
  Differentiable guidance, fast setting \mbox{($K=20$)} & 96 & 97 & 128 & 1.35$\times$ & 666 & 1.45$\times$ \\
  Differentiable guidance, higher-effort setting \mbox{($K=32$)} & 107 & 111 & 153 & 1.21$\times$ & 581 & 1.27$\times$ \\
  \bottomrule
  \end{tabularx}
  \caption{NILESformer sizing runtime on the 148 tuning stages, on one host with four A100 80\,GB GPUs. Latency is measured without batching over the 444 calls that size the driver and sinks together. Throughput is sizing calls completed per second on four GPUs over all 888 calls, averaged over five timed repeats within one run. Times are measured from the input stage to the final cell choice and exclude one-time setup and the commercial timer.}
  \label{tab:gsz:runtime}
\end{table}

\begin{figure}[htbp]
  \centering
  \includegraphics[width=\textwidth]{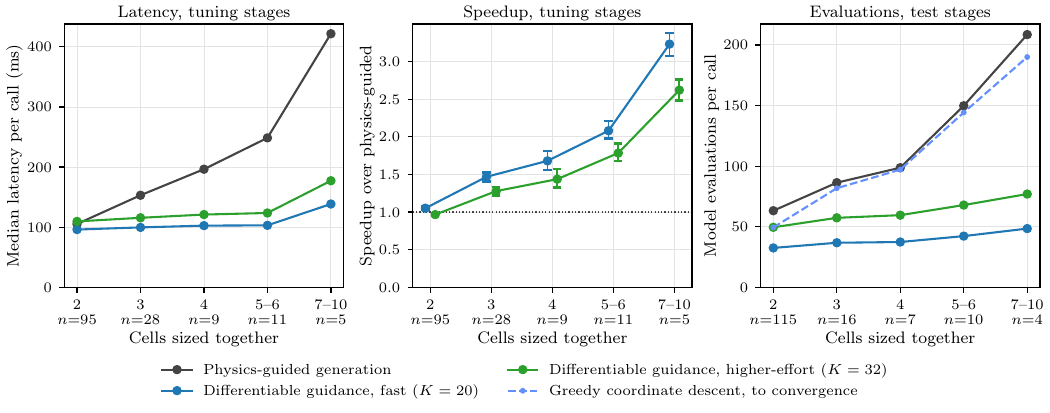}
  \caption{Cost by the number of cells sized together. The $n$ under each bin is its number of stages. Left: median latency of one joint call (888-call benchmark on the 148 tuning stages, compiled inference). Middle: speedup of differentiable guidance over physics-guided generation in total joint time, with 95\% intervals from resampling stages. Right: model evaluations per joint call on the 152 test stages, with greedy coordinate descent run to convergence.}
  \label{fig:gsz:fo-scaling}
\end{figure}

\paragraph{Differentiable guidance scales better as subgraphs grow, reaching a 3.23$\times$ speedup with seven or more cells.}
Physics-guided generation scores every variant of every cell it sizes, so its cost grows quickly with subgraph size (Figure~\ref{fig:gsz:fo-scaling}). From two cells to seven or more, the evaluations per call grow from 63 to 208 for physics-guided generation and from 33 to 48 for differentiable guidance in its fast setting, which this comparison uses. With two cells, the two methods run at about the same speed. The speedup of differentiable guidance in total time then grows with the number of cells, from $1.47\times$ with three cells to $3.23\times$ with seven or more. With seven or more cells, its median call takes 139\,ms, compared with 422\,ms for physics-guided generation. On the 22 stages whose global optimum cannot be computed through enumeration, it matches the best-known solution on 19, compared with 21 for physics-guided generation. Differentiable guidance is therefore the more efficient method for larger subgraphs, while physics-guided generation remains the reference for search quality on small subgraphs. Section~\ref{sec:discussion-representation-scaling} discusses extending sizing to larger multi-stage regions.

\subsection{Verification in the Place-and-Route Tool}\label{sec:pnr-verification}
In this test, NILESformer runs inside the tool session. The tool extracts each stage from the routed design, NILESformer sizes it, and the commercial timer then analyzes the sized stage with the arrivals and slews at the driver's inputs held fixed.

\paragraph{NILESformer repairs 67--71\% of violating stages in the tool.}
We test the final driver selected by the model inside the commercial place-and-route tool, using driver-only sizing with timing-first weights (the power, area, and leakage weights of the energy are set to the negligible value of 0.001). In this configuration, the guidance step scores each candidate value of an axis with the cell's other masked axes held at their current probabilities, whereas Eq.~\eqref{eq:intro-tilt} takes the best compatible cell. In this test, the commercial timer analyzes only the final cell choice. The stages are taken as they are in the design, without the RC scaling used above. Arrival and slew limits are tightened to $0.9\times$ their baseline values, making all 148 tuning stages initially infeasible. NILESformer changes the driver on 142 stages, and the commercial timer confirms that 105 stages, or 70.9\%, satisfy both limits after sizing, with no tool failures. The median model-to-tool timing error is 2.3\%, and the 95th percentile is 8.7\%.

\begin{table}[htbp]
  \centering\footnotesize
  \renewcommand{\arraystretch}{1.15}
  \setlength{\tabcolsep}{4pt}
  \begin{tabularx}{0.90\textwidth}{@{}X r@{}}
  \toprule
  \textbf{Measure} & \textbf{Value} \\
  \midrule
  Stages sized / driver changed & 148 / 142 \\
  Predicted feasible by the model after sizing & 77.7\% \\
  Feasible in commercial timer, baseline $\to$ sized & 0.0\% $\to$ 70.9\% \\
  Stages repaired / tool failures & 105 / 0 \\
  Model-to-tool timing relative error, median / 95th percentile & 2.3\% / 8.7\% \\
  Model sizing time for all stages, first run in a session / later run (s) & 37.6 / 8.6 \\
  \bottomrule
  \end{tabularx}
  \caption{Validation of the final model-selected driver inside the place-and-route tool on 148 tuning stages, using the driver-only configuration described in the text. The commercial timer analyzes the final cell choice only.}
  \label{tab:gsz:livefc}
\end{table}

We repeat this test with the driver and its sinks sized together, using the same timing-first weights and limits, and compare the two methods evaluated above: physics-guided generation and fast differentiable guidance. Running each method a second time gives identical results. Physics-guided generation repairs 101 of the 148 stages (68.2\%), compared with 99 (66.9\%) for fast differentiable guidance. After initialization, NILESformer sizes all 148 stages in 12.3\,s with physics-guided generation and in 10.4\,s with fast differentiable guidance, and the two methods select the same cells on 95.3\% of stages.

On the 99 stages repaired by both methods, fast differentiable guidance uses 0.7\% more area, 0.3\% more power, and 2.0\% more leakage. The two extra repairs from physics-guided generation are borderline cases: fast differentiable guidance selects cells that NILESformer predicts will meet the limits, but the commercial timer finds that they miss the arrival limit by only 0.5--0.9\,ps. Searching more does not recover them. The slower, higher-effort setting of differentiable guidance, which evaluates 32 candidates per round instead of 20, selects the same cells as physics-guided generation on 98.0\% of stages, with the same area, power, and leakage, yet still repairs the same 99 stages. The gap therefore comes from small prediction errors near the timing limit, not from the search.

\paragraph{Stages that are not repaired.}
In this test, the arrival and slew limits at every sink are 10\% tighter than the timing of the optimized design. NILESformer can change only the cells of the stage. The routed wire and the arrivals and slews at the driver's inputs, which the previous stage sets, are fixed. When they account for most of the arrival time at a sink, a 10\% reduction may be out of reach for every cell choice. In the driver-only test, NILESformer predicts that its selected driver meets both limits on 77.7\% of the stages (Table~\ref{tab:gsz:livefc}). On the other stages, it selects the driver with the smallest predicted violation. The commercial timer confirms that 70.9\% of the stages meet both limits. The difference between the two values is prediction error at the limits, for which the search applies no margin. The 2.3\% model-to-tool error and the 1\% of Section~\ref{training-and-prediction-results} are defined differently: the first is a relative error per sink, over arrivals and slews, after NILESformer has changed cells, and the second is the median arrival error on validation stages as implemented, divided by the median stage delay.

\section{Future Directions}\label{discussion-and-future-directions}

This paper demonstrates NILESformer on one generative use case, post-route cell sizing, with experiments on single-stage subgraphs. All training and evaluation data come from one 7\,nm block, one cell library, and one setup corner, and the evaluation is on unseen subgraphs of this block, held out from training. Accuracy is validated against the commercial timer on these subgraphs. Unseen designs, interactions across the fan-in and fan-out cones of a stage, and design-level timing are not evaluated. The NILES language extends naturally beyond this scope, but each extension also requires new inputs, new training data, or new ways to change a design. Section~\ref{sec:discussion-representation-scaling} discusses how the representation could be extended to larger subgraphs, to nets written directly as metal layers and vias, and to a full netlist. Section~\ref{beyond-cell-sizing} outlines how it could be applied to other generative use cases such as net buffering and standard-cell placement.

\subsection{Scaling the Representation}\label{sec:discussion-representation-scaling}

\paragraph{Direct training on larger subgraphs for graph- and path-based optimization.}
The NILES language can already encode any connected subgraph, such as a timing cone, a $k$-hop neighborhood around a cell, or a combination of the two (Section~\ref{sec:sizing-scaling}). Training NILESformer on such regions would require longer sequences, more training data, and more compute. Full designs and very large subgraphs would require the hierarchical approach described below because of the compute cost at that size, not because of any limit of the language. Trained on larger subgraphs, the same models could learn timing targets that are much more expensive to compute, such as path-based analysis (PBA), which recomputes each near-critical path with its own slews~\cite{kahng2018pba,liu2026pbargat}. A model that predicts PBA timing at a small fraction of its cost could support both graph-based and path-based optimization (GBO and PBO) within the same generative sizing methods.

\paragraph{Physical interconnect modeling in \texttt{net2vec}.}
\texttt{net2vec} models each routed net as a driver-rooted RC tree from detailed extraction (Section~\ref{net2vec-learning-interconnects}). The same net can also be written as the metal segments and vias it is built from:
\[
\text{\textcolor{nilesNet}{
\nilestok{PIN}\;\nilestok{M2}\;\nilestok{VIA23}\;\nilestok{M3}\;\nilestok{VIA34}\;\nilestok{M4}\;\nilestok{VIA34}\;
(\,\nilestok{M3}\,)\;
\nilestok{M3}\;\nilestok{VIA23}\;\nilestok{M2}\;\nilestok{PIN}}}
\]
Apart from the pins at each end, each token would be a metal segment on one layer or a via between two layers, and parentheses would mark branch splits as in the RC tree. The coordinate tracks would encode the same tree structure, and the characterization tracks would contain the length and routing direction of each segment in place of resistance and capacitance. All of this information is available directly from the router. \texttt{net2vec} would be trained the same way, with extraction used only to compute its prediction targets, such as moments and load sensitivities. It could then produce its driver-to-sink states directly from the route, without the extraction step.

\paragraph{Hierarchical full-graph encoding via overlapping local subgraphs.}
Flat self-attention over every token of a million-gate design would be too expensive. Instead, \texttt{netlist2vec} could encode a full netlist in pieces. The design would be split into overlapping local subgraphs, such as timing cones of limited logic depth and $k$-hop neighborhoods around target cells. The pieces would be encoded in parallel on GPUs, and the states of cells and nets that appear in several pieces would be combined. A second, coarser model over the piece summaries could then propagate slack, congestion, and power effects across the whole chip, while each piece keeps its detailed electrical model.

\subsection{Beyond Cell Sizing: Buffering and Placement}\label{beyond-cell-sizing}

\paragraph{Net buffering as constrained language generation.}
Buffering changes the netlist, not only the cell choices, so it would be formulated in the NILES language as a translation task. The input would be the NILES sequence of a single-stage subgraph, and the output would be the NILES sequence of the same net after buffering. The output would extend the driver-rooted tree grammar of \texttt{net2vec}, with each inserted buffer written as a cell with its variant tokens at the point where it splits the net. Because the number of buffers can change, the output could be generated token by token, with the grammar ensuring that every branch closes, every sink appears once, and every buffer is a legal library cell. The existing physics-guided generation could then size the driver, the sinks, and the new buffers together, and \texttt{netlist2vec}, trained on buffered nets, could rank the candidates by timing, power, leakage, and area. Learned methods for buffering already exist. BufFormer and MLBuf build buffer trees step by step~\cite{liang2023bufformer,kahng2025mlbuf}, BUFFALO generates a buffered tree from a net sequence~\cite{hsiao2025buffalo}, and differentiable optimization sizes gates and inserts buffers together~\cite{du2025dpo}. What NILES and NILESformer would add is one language and one model family for both buffer insertion and sizing. The same encoders, trained on buffered nets, would generate the buffer tree, and the sizing prior and physical predictor would size the new buffers.

\paragraph{Standard-cell placement with continuous diffusion.}
Placement needs one main new input, the location of each cell. The coordinate tracks describe graph connections, not physical locations, so each cell's location, size, and pin offsets would be added to the characterization tracks. Trained on optimized placements, NILESformer could learn a prior over cell locations, just as it learns a prior over legal cell choices for sizing. It could also learn how power, performance, and area (PPA) change as cells move, just as it already learns how PPA changes with each cell variant choice (Section~\ref{sec:sizing-data}). Continuous diffusion could then sample new cell locations from this prior, guided by these predictions and by the wirelength and density terms of analytical placers. Diffusion placers exist for macros and clusters of standard cells~\cite{lee2025chipdiffusion}, and flow-matching placers exist for macros~\cite{xie2026flowplace}. Learned placers and placement surrogates already handle standard cells directly~\cite{hou2025transplace,chen2026ppaplace}. NILESformer would combine a learned prior on cell locations with predictions of post-route PPA, which could lead to better placements computed in parallel on GPUs.

\section{Conclusion}\label{conclusion}
We have presented NILES, a circuit language for physical design, and NILESformer, a foundation model for circuits built on it. The language writes an implemented circuit as aligned token sequences, with one grammar for the inside of a cell, a routed net, and a connected subgraph. Three composed encoders process these sequences and together form one model of timing, power, leakage, and area that closely tracks the commercial tool. NILESformer is generative by design: when a cell's variant tokens are masked, retrieval superposition blends the characterization of the legal cells that are still possible, so the model can generate cell choices without access to the hidden choice. Its learned prior and physical predictor share one representation.

This paper demonstrates NILESformer on post-route cell sizing, in which two methods, physics-guided generation and differentiable guidance, search the legal cell choices in parallel on GPUs. On unseen 7\,nm stages, NILESformer predicts arrival times with a median error of 0.29\,ps against the commercial timer. With differentiable guidance, it finds the global optimum of its sizing objective on 98\% of enumerable subgraphs and processes 666 sizing calls per second on four A100 GPUs. The speed advantage of differentiable guidance over physics-guided generation grows with subgraph size. Inside a commercial place-and-route tool, NILESformer repairs 67--71\% of stages whose timing limits are tightened by 10\%.

As a foundation model, NILESformer can be extended to other generative use cases in place-and-route, such as net buffering and standard-cell placement. SMILES gave chemistry a language that models can learn, and amino-acid sequences did the same for biology. In the same way, NILES gives the physical design of semiconductor circuits a language of its own, from which models can learn how circuits behave and generate better implementations.

\bibliographystyle{plain}
\bibliography{references}

\end{document}